\documentclass[10pt]{article}
\usepackage{vectaix_report}

\hypersetup{
  pdftitle={Vectaix C1: Bilingual and Multimodal Chemistry Reasoning, Calibrated Verification, and Budget-Optimal Multi-Model Fusion},
  pdfauthor={Shuai Wu, Zhijun Wang},
  pdfsubject={Bilingual and Multimodal Chemistry Reasoning LLMs, Calibrated Verification, and Budget-Optimal Multi-Model Fusion},
  pdfkeywords={chemistry reasoning, multimodal mixture-of-experts, verifiable reinforcement learning, calibrated verification, multi-model fusion, budget-optimal routing}
}

\begin{document}

\thispagestyle{plain}
\vspace*{-20pt}
\noindent\rule{\linewidth}{1.8pt}\par
\vspace{7pt}
{\centering\Large\bfseries\scshape Vectaix C1: Bilingual and Multimodal Chemistry Reasoning,\\[3pt]
Calibrated Verification, and Budget-Optimal Multi-Model Fusion\par}
\vspace{7pt}
\noindent\rule{\linewidth}{1.8pt}\par
\vspace{10pt}

{\centering
  \begin{tabular}{@{}c@{\hspace{4.5em}}c@{}}
    \textbf{Shuai Wu}$^{*}$ & \textbf{Zhijun Wang} \\[2pt]
    University of Colorado Boulder & University of North Dakota
  \end{tabular}
  \par\vspace{6pt}
  December 2026\par}

\begingroup
\renewcommand\thefootnote{}%
\makeatletter
\long\def\@makefntext#1{\noindent #1}%
\makeatother
\footnote{%
  $^{*}$Corresponding author: \href{mailto:shuai.wu@colorado.edu}{shuai.wu@colorado.edu}; co-author: \href{mailto:zhijun.wang@und.edu}{zhijun.wang@und.edu}.\\
  ORCID: Shuai Wu: \href{https://orcid.org/0009-0007-7657-6208}{0009-0007-7657-6208}; Zhijun Wang: \href{https://orcid.org/0009-0000-0742-6985}{0009-0000-0742-6985}.\\
  Code and weights: \url{https://github.com/Asher-S-Wu/Vectaix-LLM}; \url{https://huggingface.co/Asher-Wu}.%
}%
\addtocounter{footnote}{-1}%
\endgroup

\vspace{8pt}
{\centering\small\bfseries\textsc{Abstract}\par}
\vspace{4pt}
\begin{list}{}{\leftmargin=0.35in\rightmargin=0.35in\topsep=0pt\partopsep=0pt\parsep=0pt\itemsep=0pt}
\item\relax\small
\noindent
Deploying frontier cloud language models into chemical research faces strict intellectual-property barriers, while compact models at or below 10B parameters struggle with quantitative derivations and unmodified reasoning models truncate 96.8\%--98.4\% of responses under a 1,536-token cap. We introduce \textbf{Vectaix C1}, an open-weight family of seven English and Chinese chemistry models spanning 0.75B dense weights to a 35B-A3B Hybrid-MoE architecture with 3.0B active parameters: multimodal \textbf{Vectaix C1 Ultra} and multimodal verifier \textbf{Vectaix C1 Decision Pro} at 35B-A3B, compact solvers \textbf{Vectaix C1 Pro} at 8.95B, \textbf{Vectaix C1} at 4.21B, and \textbf{Vectaix C1 Lite} at 0.75B, compact verifier \textbf{Vectaix C1 Decision} at 4.21B, and the 1.01B from-scratch Dense Llama control \textbf{Vectaix C1 Exp}. Under bilingual Aho--Corasick contamination auditing, four-stage full-parameter specialization across 337.98M-token Chemistry CPT, 18,008-example Hybrid-Thinking SFT, and 21-generator verifiable GRPO compresses compact reasoning chains by $4.3\times$--$4.7\times$ down to 324--352 mean tokens with under 0.5\% truncation, enabling five-member OpenMined ScreamingFace committees with zero extra VRAM.

\hspace{1.25em}Across all 2,785 items of official \texttt{ChemBench 2.0.9}, compact \textbf{Vectaix C1 Fusion Adjudicator} reaches \textbf{0.5867}, beating \texttt{Qwen3.5-9B nothink} by $+10.88$\,pp at $p = 1.79 \times 10^{-28}$ and reaching \textbf{69.14\%} on open-numeric items, while on 1,132-item OOD MMLU-Pro Chemistry compact \textbf{Fusion Vote} reaches \textbf{0.7420}, ahead of the 9B base control by $+8.30$\,pp at $p = 6.00 \times 10^{-10}$. Scaling to single-GPU 96\,GB Blackwell Hybrid-MoE training via CPU-pinned N-gram embeddings, Gurobi~14.0.0 MILP packing at 94.0\%--94.6\% efficiency, Gurobi heterogeneous LoRA at 99.93\% budget utilization, native \texttt{reasoning\_content} supervision, and Modality-Decoupled WiSE-FT, standalone 3B-active \textbf{Vectaix C1 Ultra} reaches \textbf{0.6582} on official \texttt{ChemBench}---surpassing \texttt{Claude Opus 4.5}, \texttt{DeepSeek-V3.2}, and \texttt{DeepSeek-R1}---while beating stock \texttt{Qwen4-35B-A3B} on ChemVision-120 at \textbf{0.9583} and MMLU-Pro Chemistry at \textbf{0.8657}. \textbf{Ultra Cross-Scale Fusion} reaches \textbf{0.6948} on \texttt{ChemBench}, outperforming \texttt{Claude Opus 4.8} and \texttt{Kimi K2.5} with 95.97\% in General Chemistry, lifts \texttt{mol2d} stereochemistry to \textbf{0.9595} with a 100\% Panel Oracle, and attains \textbf{0.8825} on MMLU-Pro at $p=3.55\times 10^{-4}$ with a \textbf{0.9408} Family Oracle. Scaling verification to the same 35B-A3B backbone, \textbf{Vectaix C1 Decision Pro} achieves \textbf{92.13\%} three-way unseen-stem accuracy, \textbf{0.9598} AUROC, \textbf{0.0087} calibrated ECE at $T^*=1.1850$, \textbf{0.9503} six-panel visual AUROC, and \textbf{6/6} bilingual critique diagnostics. Its single-forward weighted voting lifts compact committees past 60\% on full \texttt{ChemBench} to \textbf{0.6018}, exceeding 4.21B Decision by $+3.20$\,pp at $p=2.23\times 10^{-7}$, and to \textbf{0.7898} on OOD MMLU-Pro, a $+5.66$\,pp gain at $p=6.04\times 10^{-10}$. Exact five-fold OOF \textbf{Gurobi 14.0.0} MILP routing unlocks $2.9\times$ speedups, $+4.33$\,pp budget-matched OOD cascade gains, \textbf{95.58\%} accuracy at 50\% OOD coverage with $\text{AURC}=0.0682$, and \textbf{83.48\%} accuracy at 50\% frontier \texttt{ChemBench} coverage with $\text{AURC}=0.1550$.
\end{list}

\vspace{7pt}
\noindent{\small\textbf{\textit{Keywords}}\quad chemistry reasoning $\cdot$ multimodal mixture-of-experts $\cdot$ verifiable reinforcement learning $\cdot$ calibrated verification $\cdot$ multi-model fusion $\cdot$ budget-optimal routing\par}
\vspace{6pt}

\section{Introduction}
\label{sec:intro}

Reasoning-capable large language models have achieved rapid progress across mathematics, software engineering, and general scientific question answering~\cite{deepseek2025r1,kimi2025k15}. Yet deploying frontier models into practical chemistry and molecular science workflows remains constrained by three structural bottlenecks that standard scaling alone does not resolve.

\begin{figure}[!htbp]
    \centering
    \includegraphics[width=\textwidth]{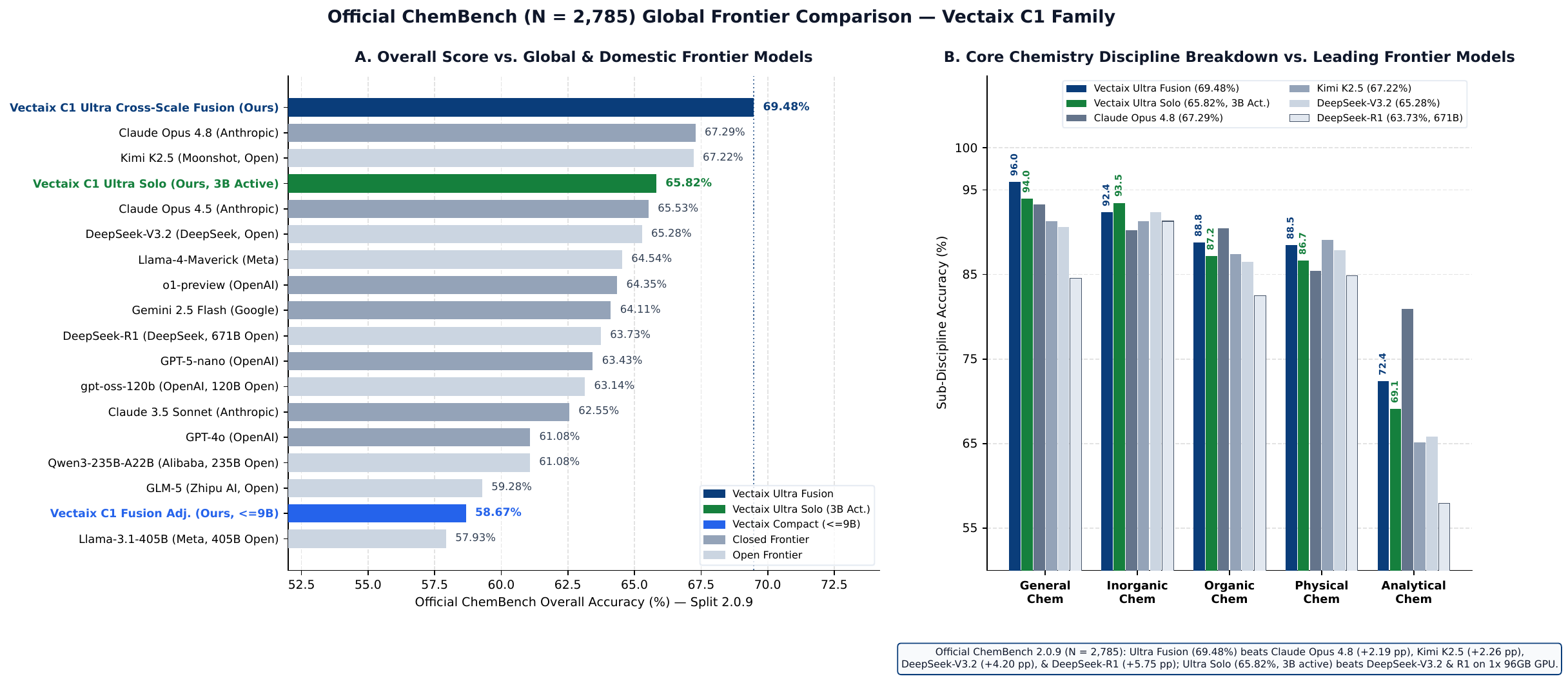}
    \caption{Headline comparison of the Vectaix C1 family against major international and domestic frontier models on official 2,785-item \texttt{ChemBench} from \texttt{jablonkagroup/ChemBench-Results} split \texttt{2.0.9}. Panel~A compares overall accuracy across 18 systems, showing \textsc{Vectaix C1 Ultra Cross-Scale Fusion} at $69.48\%$ ahead of \texttt{Claude Opus 4.8}, \texttt{Kimi K2.5}, \texttt{DeepSeek-V3.2}, \texttt{o1-preview}, \texttt{Gemini 2.5 Flash}, \texttt{DeepSeek-R1}, \texttt{Qwen3-235B-A22B}, and \texttt{GLM-5}, while standalone 3B-active \textsc{Vectaix C1 Ultra} at $65.82\%$ already surpasses \texttt{Claude Opus 4.5}, \texttt{DeepSeek-V3.2}, and \texttt{DeepSeek-R1}. Panel~B breaks down the five core chemistry disciplines against leading frontier peers.}
    \label{fig:chembench_global}
\end{figure}

First, \emph{intellectual-property and data-governance barriers} prohibit pharmaceutical, catalysis, battery, and specialty-materials laboratories from transmitting proprietary molecular structures, reaction yields, spectroscopic traces, or formulation recipes to third-party cloud APIs. Practical adoption in chemical R\&D requires open-weight models that execute entirely on local workstations or on-premise single-GPU servers without external network egress.

Second, \emph{existing compact chemistry language models struggle on multi-step quantitative and analytical reasoning}. Domain-adapted open models such as \texttt{ChemDFM-v1.5-8B}~\cite{zhao2024chemdfm} absorb chemical nomenclature and factual recall during pretraining, yet lack structured multi-step derivation and self-verification. Across the 2,785 items of the official deterministic \texttt{inspect-chembench} benchmark~\cite{mirza2024chembench} and the 1,132 ten-option problems of external out-of-distribution MMLU-Pro Chemistry~\cite{wang2024mmlupro}, \texttt{ChemDFM-v1.5-8B} emits short bare guesses averaging 15.7 tokens on MMLU-Pro and scores only $0.0987$ and $0.1926$, respectively.

Third, \emph{unmodified general reasoning models suffer catastrophic token-budget truncation collapse under realistic inference constraints}. Under a practical 1,536-token generation cap on MMLU-Pro Chemistry, unmodified \texttt{Qwen3.5-4B} and \texttt{Qwen3.5-9B}~\cite{qwen2026qwen35} in thinking mode exhaust the budget on \textbf{96.8\%} and \textbf{98.4\%} of questions with mean output lengths of 1,526 to 1,531 tokens, failing to close their reasoning traces and collapsing to $0.2058$ and $0.1899$ accuracy; on \texttt{inspect-chembench}, the same failure mode reduces them to $0.1907$ and $0.1817$. Even in non-thinking mode, these base checkpoints average 1,125 to 1,151 tokens with 34.2\% to 36.4\% truncation. Verbose, unconstrained chains of thought negate the latency advantage of compact weights and render multi-sample test-time scaling prohibitively expensive.

To address all three bottlenecks simultaneously and extend local chemistry intelligence to visual molecular structures, spectra, and experimental plots, we introduce the \textbf{Vectaix C1} family: seven open-weight English and Chinese models spanning $0.75$B dense weights to a $35$B-A3B multimodal Hybrid-MoE architecture, engineered end-to-end for domain reasoning, calibrated verification, and budget-optimal multi-model test-time fusion. As previewed on the official \texttt{ChemBench 2.0.9} leaderboard in Figure~\ref{fig:chembench_global}, standalone 3B-active \textsc{Vectaix C1 Ultra} reaches \textbf{0.6582} on a single 96\,GB Blackwell GPU, and \textsc{Vectaix C1 Ultra Cross-Scale Fusion} reaches \textbf{0.6948} overall:
\begin{itemize}
    \item \textbf{\textsc{Vectaix C1 Ultra}}: A flagship $35$B-A3B multimodal Hybrid-MoE chemistry specialist built from \texttt{Qwen4-35B-A3B}~\cite{qwen2026qwen4} with $3.0$B active parameters per token ($56.8$B stored weights including the CPU-pinned $20.5$B N-gram table), trained on a single 96\,GB Blackwell GPU via Gurobi~14.0.0 MILP sequence packing, heterogeneous LoRA knapsack optimization, targeted multimodal GRPO, and Modality-Decoupled WiSE-FT merging.
    \item \textbf{\textsc{Vectaix C1 Decision Pro}}: A frontier multimodal and bilingual calibrated chemistry verifier matched to the same $35$B-A3B ($3.0$B active) \texttt{Qwen4-35B-A3B} architecture as \textsc{C1 Ultra}, trained with Gurobi~14.0.0 heterogeneous LoRA and dual-mode single-forward + native \texttt{reasoning\_content} supervision to calibrate text and six-panel visual verification at $T^* = 1.1850$ and $\text{ECE} = 0.0087$.
    \item \textbf{\textsc{Vectaix C1 Pro}}, \textbf{\textsc{Vectaix C1}}, and \textbf{\textsc{Vectaix C1 Lite}}: Three full-parameter chemistry reasoning models at $8.95$B, $4.21$B, and $0.75$B parameters, specialized from Qwen3.5 hybrid Gated DeltaNet--Attention backbones across curated bilingual chemistry continued pretraining, hybrid-thinking supervised fine-tuning, and verifiable chemistry reinforcement learning.
    \item \textbf{\textsc{Vectaix C1 Decision}}: A compact $4.21$B dual-mode bilingual chemistry verifier and selective abstention gate trained on stem-disjoint on-policy trajectories and post-hoc temperature-calibrated to $T^* = 3.4327$.
    \item \textbf{\textsc{Vectaix C1 Exp}}: A $1.01$B randomly initialized Dense Llama control pretrained from scratch on 5.244B tokens and passed through the identical supervised fine-tuning and reinforcement learning pipeline to establish a controlled paradigm baseline at roughly $1$B scale.
\end{itemize}

\paragraph{Summary of Contributions}
All seven final BF16 checkpoints are SHA-256 verified across 246/246 artifact files and evaluated with zero execution failures across matched protocols using exact two-sided McNemar tests~\cite{mcnemar1947note} and 10,000-resample bootstrap confidence intervals. Our core technical and empirical contributions are fivefold:
\begin{enumerate}
    \item \textbf{Four-Stage Zero-Leakage Chemistry Specialization.} Guided by experimental organic synthesis, materials characterization, and electrochemistry expertise from co-author Zhijun Wang's laboratory~\cite{manjahi2026photocycloaddition,li2026acsnano,nissen2025maleic}, we build an Aho--Corasick contamination-guarded~\cite{aho1975efficient} full-parameter pipeline combining 337.98M tokens of chemistry continued pretraining with 12\% bilingual STEM replay, 18,008 hybrid-thinking SFT examples, and hard-mined GRPO~\cite{shao2024deepseekmath} over 21 deterministic bilingual chemistry generators using Pass@4 boundary mining and unbiased Schulman KL regularization with $\text{KL} \in [3,6]\times 10^{-4}$. Compact reasoning chains compress by $4.3\times$ to $4.7\times$ down to 324--352 mean tokens with under $0.5\%$ truncation at 1,536 tokens. On full \texttt{inspect-chembench}, \textsc{Vectaix C1 Pro} reaches $0.5512$, exceeding \texttt{Qwen3.5-9B nothink} by $7.32$\,pp at $p=2.84\times 10^{-14}$ and \texttt{Qwen3.5-9B think} by $36.95$\,pp, while reaching $30.8\%$ on ChemBench Analytical Generation, $98.5\%$ on \texttt{quant\_130}, and $87.3\%$--$90.5\%$ on bilingual C-Eval Chemistry CoT~\cite{huang2023ceval} with $94.45\%$ retention on ARC-Challenge~\cite{clark2018arc}.
    \item \textbf{Single-GPU 35B-A3B Multimodal Hybrid-MoE Scaling and Global ChemBench Frontier.} Training \texttt{Qwen4-35B-A3B} on a single 96\,GB Blackwell GPU via CPU-pinned N-gram tables, Gurobi~14.0.0 MILP sequence packing at $94.0\%$ efficiency, and Gurobi heterogeneous LoRA knapsack allocation at $99.93\%$ parameter-budget utilization uncovers two mechanistic levers: native \texttt{reasoning\_content} supervision recovers $+11.05$\,pp on MMLU-Pro Chemistry, and Modality-Decoupled WiSE-FT at $\lambda_{\text{lang}}=0.35$ and $\lambda_{\text{vis}}=0.0$ lifts ChemVision-120 by $+11.66$\,pp to \textbf{0.9583} and MMLU-Pro Chemistry to \textbf{0.8657}. On full official 2,785-item \texttt{ChemBench 2.0.9}, standalone 3B-active \textsc{Vectaix C1 Ultra} achieves \textbf{0.6582}---surpassing \texttt{Claude Opus 4.5}, \texttt{DeepSeek-V3.2}, and \texttt{DeepSeek-R1}---while \textsc{Vectaix C1 Ultra Cross-Scale Fusion} reaches \textbf{0.6948}, outperforming \texttt{Claude Opus 4.8} and \texttt{Kimi K2.5} with $95.97\%$ in General Chemistry and a $0.8259$ Family Oracle.
    \item \textbf{Calibrated Bilingual and Multimodal Verification Scaling Ladder.} Both 4.21B \textsc{Vectaix C1 Decision} and 35B-A3B (3.0B-active) \textsc{Vectaix C1 Decision Pro} operate in single-forward calibrated scoring mode with zero 248K-vocabulary overhead and full Critique-Then-Decide mode. Across 1,169 untouched unseen-stem trajectories, scaling from $0.75$B to $4.21$B to $35$B-A3B ($3.0$B active) raises three-way accuracy from $89.63\%$ to $90.76\%$ to \textbf{92.13\%}, Macro-F1 to \textbf{0.9341} with \textbf{1.0000} \texttt{ABSTAIN} F1, and AUROC to \textbf{0.9598}, while reducing calibrated ECE~\cite{guo2017calibration} by $2.9\times$ from $0.0251$ to \textbf{0.0087} and adding \textbf{0.9503} six-panel visual verification AUROC alongside \textbf{6/6} EN/ZH critique diagnostics. On downstream compact $\le 9$B committees, \textsc{Decision Pro} eliminates earlier format domain shift, lifting full 2,785-item official \texttt{ChemBench} weighted voting to \textbf{0.6018}---ahead of 4.21B Decision by $+3.20$\,pp at $p=2.23\times 10^{-7}$ and surpassing compact Adjudicator at $0.5867$---and lifting full 1,132-item OOD MMLU-Pro Chemistry to \textbf{0.7898}, a $+5.66$\,pp gain over 4.21B Decision at $p=6.04\times 10^{-10}$. Coupled with panel consensus, selective prediction~\cite{geifman2017selective} lowers AURC to \textbf{0.0682} on OOD MMLU-Pro with $95.58\%$ accuracy at 50\% coverage and to \textbf{0.1550} on frontier 2,785-item \texttt{ChemBench} with $83.48\%$ accuracy at 50\% coverage.
    \item \textbf{Local OpenMined ScreamingFace Heterogeneous Fusion.} Concise 324--352 token compact derivations allow a five-member heterogeneous committee of three Pro and two C1 rollouts to finish in 1,688 combined tokens, roughly $1.47\times$ a single verbose \texttt{Qwen3.5-9B nothink} pass. We engineer a local OpenMined ScreamingFace \texttt{0.1.19}~\cite{openmined2025screamingface} runtime with zero-extra-VRAM virtual route aliases, single-forward judging, GPU micro-batching, and SHA-256 SQLite WAL caching across 114,043 hits and zero failures. At compact $\le 9$B scale, \textsc{Fusion-Adjudicator} reaches $0.5867$ on \texttt{inspect-chembench}, exceeding \texttt{Qwen3.5-9B nothink} by $10.88$\,pp at $p=1.79\times 10^{-28}$ and reaching $69.14\%$ on open-numeric items, while \textsc{Fusion-Vote} reaches $0.7420$ on MMLU-Pro Chemistry at $p=6.00\times 10^{-10}$. Extending to cross-scale MoE+dense panels lifts ChemVision \texttt{mol2d} stereochemistry to \textbf{0.9595} with a $100.0\%$ Panel Oracle and MMLU-Pro Chemistry to \textbf{0.8825} at $p=3.55\times 10^{-4}$ with a $0.9408$ Family Oracle.
    \item \textbf{Gurobi 14.0.0 MILP Causal Cascade and Cross-Benchmark Agreement Law.} Whenever the 4.21B \textsc{C1} and 8.95B \textsc{Pro} independently agree---55.8\% of \texttt{inspect-chembench} and 61.7\% of OOD MMLU-Pro Chemistry---accuracy is already $70.64\%$ and $88.40\%$, whereas disagreement isolates the hard subset where Fusion adds $+8.85$\,pp and $+17.74$\,pp at $p=7.41\times 10^{-13}$. Exact five-fold out-of-fold \textbf{Gurobi 14.0.0}~\cite{gurobi2024} MILP routing attains $0.5752$ on \texttt{inspect-chembench} at $1.97\times$ C1 cost, $7.5\%$ cheaper than standalone Pro-9B, and $0.5835$ at $3.82\times$, $2.9\times$ cheaper than full Adjudicator; on OOD MMLU-Pro Chemistry, a zero-training disagreement exit rule cuts compact Fusion compute by $38.7\%$ at $0.7394$ accuracy, while a four-tier cascade spanning \textsc{C1}, \textsc{Pro}, \textsc{Decision}, and \textsc{Ultra} attains \textbf{0.8781} at $81.6\%$ of full cross-scale compute.
\end{enumerate}

The remainder of the report is organized as follows. Section~\ref{sec:arch_data} details the seven-model Vectaix C1 architecture, experimental chemistry curation, and zero-leakage bilingual data governance. Section~\ref{sec:training} presents both the four-stage compact specialization pipeline and single-GPU 35B-A3B multimodal training with Gurobi MILP optimization. Section~\ref{sec:fusion_gurobi} describes the local ScreamingFace Fusion runtime and exact Gurobi causal cascade formulation. Section~\ref{sec:experiments} unifies our empirical results across official \texttt{ChemBench 2.0.9}, ChemVision-120, external OOD MMLU-Pro Chemistry, and compact matched baselines. Section~\ref{sec:ablations} isolates the mechanistic drivers behind reasoning encoding, Modality-Decoupled WiSE-FT, token-budget compression, MILP routing, and selective abstention. Sections~\ref{sec:applications} and~\ref{sec:opensource_conclusion} cover laboratory workflows, open-source artifacts, limitations, and our Vectaix C2 roadmap, with extended corpus tables, convergence panels, verifier metrics, and frozen baseline comparisons provided in Appendices~\ref{app:corpus_cpt}--\ref{app:extended_eval}.

\section{Model Family Architecture and Zero-Leakage Bilingual Data Governance}
\label{sec:arch_data}

\subsection{The Vectaix C1 Seven-Model Family}
\label{subsec:model_family}

\begin{figure}[t]
    \centering
    \includegraphics[width=\textwidth]{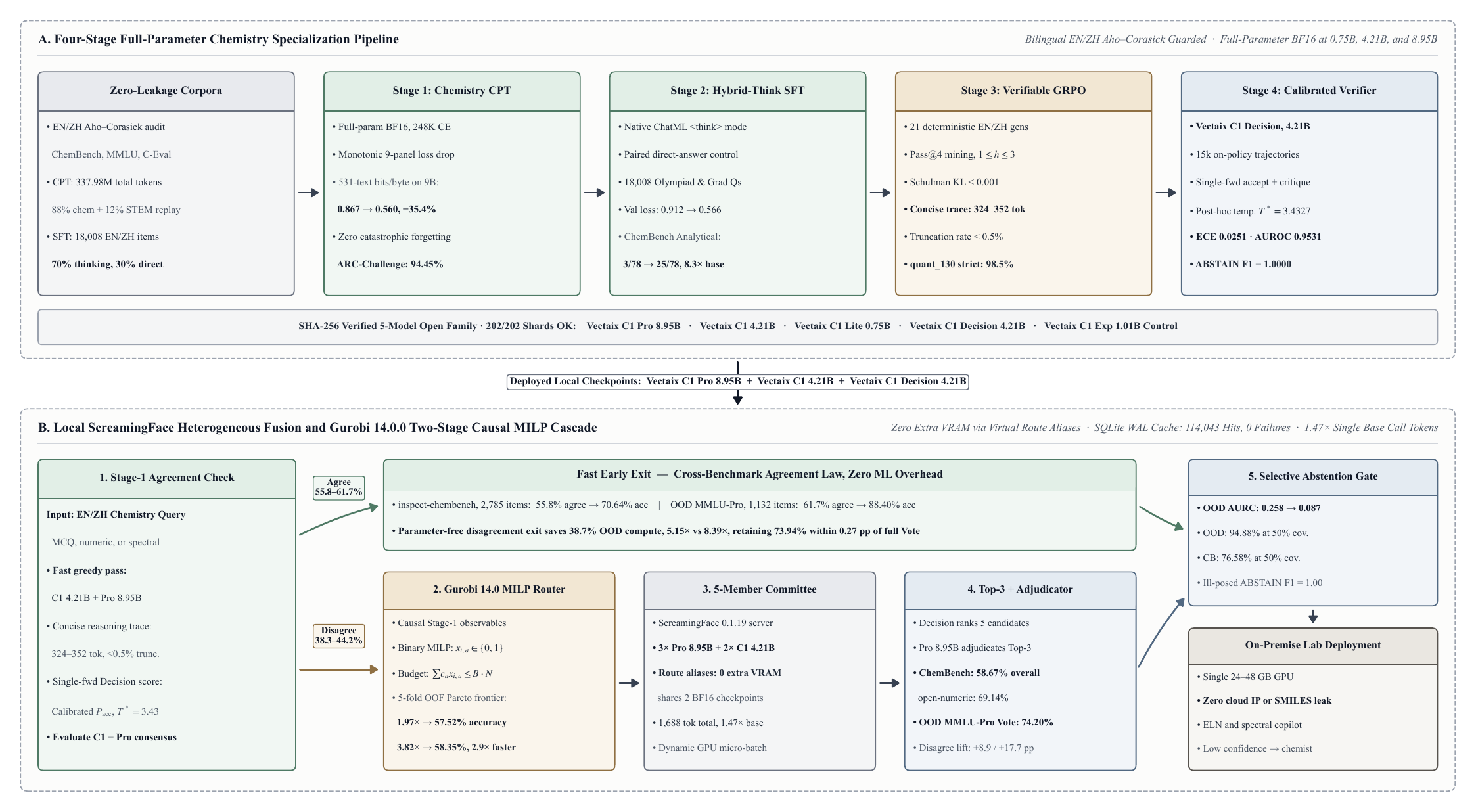}
    \caption{Overview of the Vectaix C1 specialization and inference ecosystem. Panel~A traces the zero-leakage bilingual chemistry pipeline from Aho--Corasick contamination-guarded corpora through Stage~1 full-parameter chemistry continued pretraining on 337.98M tokens across nine panels, Stage~2 native ChatML hybrid-thinking SFT on 18,008 English and Chinese problems, Stage~3 hard-mined verifiable chemistry GRPO over 21 deterministic generators with Pass@4 boundary mining, and Stage~4 calibrated verification via \textsc{Vectaix C1 Decision} at $T^*=3.4327$ and $\text{ECE}=0.0251$, alongside the compact five-model SHA-256-verified suite that combines with 35B-A3B \textsc{Vectaix C1 Ultra}. Panel~B illustrates the local OpenMined ScreamingFace heterogeneous Fusion engine with zero-extra-VRAM virtual route aliases and the Gurobi~14.0.0 causal MILP cascade router with Agreement Law early exit and selective abstention gating.}
    \label{fig:architecture}
\end{figure}

The Vectaix C1 release comprises seven standalone BF16 models engineered to cover edge inference, balanced single-GPU reasoning, compact flagship problem solving, compact and frontier multimodal calibrated verification, controlled from-scratch scaling analysis, and frontier multimodal Hybrid-MoE chemistry. Figure~\ref{fig:architecture} summarizes the end-to-end specialization and ScreamingFace--Gurobi inference architecture, and Table~\ref{tab:model_family} reports exact parameter counts, backbone architectures, functional roles, and cryptographic integrity verification across all seven releases.

\begin{table}[t]
\centering
\caption{Complete specification of the Vectaix C1 seven-model family hosted at \url{https://huggingface.co/Asher-Wu}. Compact dense models span 0.75B to 8.95B parameters, while \textsc{Vectaix C1 Ultra} and \textsc{Vectaix C1 Decision Pro} share the 35B-A3B multimodal Hybrid-MoE architecture with 3.0B active parameters per token ($^{\dagger}$56.8B total stored weights on disk including the 1.3B vision tower and CPU-pinned 20.5B N-gram embedding table). All seven final releases are exported as BF16 sharded \texttt{safetensors} archives and verified file-by-file via SHA-256 with 246/246 verified files, zero missing files, and zero checksum mismatches.}
\label{tab:model_family}
\footnotesize
\setlength{\tabcolsep}{4pt}
\resizebox{\textwidth}{!}{%
\begin{tabular}{@{}llrrllr@{}}
\toprule
\textbf{Model Name} & \textbf{Model ID} & \textbf{Exact / Active Params} & \textbf{BF16} & \textbf{Backbone} & \textbf{Primary Role} & \textbf{SHA-256} \\
\midrule
\textbf{Vectaix C1 Ultra} & \texttt{vectaix-c1-ultra} & 35B / 3.0B act.$^{\dagger}$ & 105.0\,GB & \texttt{Qwen4-35B-A3B} & Multimodal flagship \& cross-scale apex & 22/22 \\
\textbf{Vectaix C1 Decision Pro} & \texttt{vectaix-c1-decision-pro} & 35B / 3.0B act.$^{\dagger}$ & 105.0\,GB & \texttt{Qwen4-35B-A3B} & Frontier multimodal verifier, $T^*=1.1850$ & 22/22 \\
\textbf{Vectaix C1 Pro} & \texttt{vectaix-c1-pro} & 8,953,803,264 & 18.2\,GB & \texttt{Qwen3.5-9B-Base} & Compact flagship solver \& Adjudicator & 73/73 \\
\textbf{Vectaix C1} & \texttt{vectaix-c1} & 4,205,751,296 & 8.6\,GB & \texttt{Qwen3.5-4B-Base} & Balanced solver \& Stage-1 anchor & 41/41 \\
\textbf{Vectaix C1 Lite} & \texttt{vectaix-c1-lite} & 752,393,024 & 1.6\,GB & \texttt{Qwen3.5-0.8B-Base} & Edge solver \& sub-1B boundary & 14/14 \\
\textbf{Vectaix C1 Decision} & \texttt{vectaix-c1-decision} & 4,205,751,296 & 8.6\,GB & \texttt{Vectaix C1} & Compact calibrated verifier, $T^*=3.4327$ & 41/41 \\
\textbf{Vectaix C1 Exp} & \texttt{vectaix-c1-exp} & 1,007,514,368 & 2.1\,GB & Dense Llama, 16K BPE & From-scratch paradigm control & 33/33 \\
\bottomrule
\end{tabular}%
}
\end{table}

\paragraph{Hybrid Gated DeltaNet--Attention, Sparse Multimodal MoE, and Dense Control}
The four compact production models---\textsc{Vectaix C1 Lite} at 0.75B, \textsc{Vectaix C1} at 4.21B, \textsc{Vectaix C1 Pro} at 8.95B, and \textsc{Vectaix C1 Decision} at 4.21B---are specialized via full-parameter updates from Apache~2.0 \texttt{Qwen3.5} base text backbones using the \texttt{Qwen3\_5ForCausalLM} architecture~\cite{qwen2026qwen35}. These checkpoints interleave linear-time Gated DeltaNet recurrent layers~\cite{yang2024gateddeltanet} with full soft-attention layers over a 248K-token bilingual byte-level BPE vocabulary with \texttt{eos\_token\_id} $= 248044$ and native ChatML control tokens \texttt{<|im\_start|>}, \texttt{<|im\_end|>}, \texttt{<think>}, and \texttt{</think>}. For chemistry reasoning and multi-sample test-time fusion, hybrid recurrence preserves a compact KV-cache footprint during parallel batch rollouts while retaining exact token-to-token attention for stoichiometric bookkeeping, SMILES parsing, and multi-equation algebraic derivations. All four compact production models occupy only $\sim 37.0$\,GB in native BF16, fitting simultaneously on a single 48--96\,GB workstation GPU.

At the multimodal apex, both \textsc{Vectaix C1 Ultra} and \textsc{Vectaix C1 Decision Pro} build on \texttt{Qwen4-35B-A3B}~\cite{qwen2026qwen4}, combining a 40-layer 3:1 Gated DeltaNet--Attention Mixture-of-Experts language backbone and a $1.3$B native vision encoder with a $20.5$B per-layer N-gram embedding table. Although total storage spans $56.8$B parameters, only $3.0$B parameters activate per token, enabling both single-GPU 96\,GB Blackwell training via host-RAM N-gram pinning and lower active-FLOP inference than dense 8.95B weights. In parallel, the 1,007,514,368-parameter \textsc{Vectaix C1 Exp} model is a 100\% randomly initialized Dense Llama architecture~\cite{grattafiori2024llama3} paired with a custom 16K bilingual BPE tokenizer, pretrained from scratch on 5.244B tokens before receiving the identical SFT and GRPO stages to provide a rigorous transfer-versus-from-scratch control at $\sim 1$B scale.

\paragraph{Cryptographic Release Integrity}
Every exported checkpoint directory is written atomically into BF16 \texttt{safetensors} shards alongside its tokenizer, chat template, metadata, and a \texttt{SHA256SUMS} manifest. All seven final archives---202 compact shards plus 22 lossless BF16 shards for \textsc{Vectaix C1 Ultra} and 22 lossless BF16 shards for \textsc{Vectaix C1 Decision Pro}---passed remote hash auditing with \texttt{246/246 OK}, \texttt{MISSING=0}, and \texttt{MISMATCH=0}.

\subsection{Zero-Leakage Bilingual Data Governance and Domain Curation}
\label{subsec:data_governance}

Scientific benchmarks are unusually vulnerable to inadvertent n-gram leakage because canonical textbooks, problem sets, and competition questions recur across web crawls and curated corpora. We enforce a mandatory bilingual contamination firewall across \emph{every} training stage---continued pretraining, supervised fine-tuning, reinforcement learning prompt pools, multimodal long-chain traces, and verifier trajectories---prior to tokenization.

\paragraph{Exact EN/ZH Aho--Corasick Contamination Guard}
Before any document or question--answer pair enters training, we compile two deterministic multi-pattern Aho--Corasick automata~\cite{aho1975efficient} covering the full evaluation stems of ChemBench~\cite{mirza2024chembench}, MMLU~\cite{hendrycks2021mmlu}, C-Eval~\cite{huang2023ceval}, CMMLU~\cite{li2024cmmlu}, and ARC-Challenge~\cite{clark2018arc}, supplemented by exact fingerprint auditing against all 1,909 normalized MMLU-Pro Chemistry stems~\cite{wang2024mmlupro} for \textsc{Vectaix C1 Ultra}. The English automaton operates over lowercased, punctuation-normalized, whitespace-padded strings, and the Chinese automaton operates over Unicode NFKC-normalized, whitespace-stripped CJK strings. Every candidate record is additionally SHA-256 deduplicated after normalization, and any record triggering an English or Chinese hit is discarded outright.

\paragraph{Experimental Chemistry Guidance and Domain Curation}
To ensure that corpus composition, quantitative reinforcement learning generators, and verification rubrics reflect real bench chemistry rather than generic textbook trivia, domain curation throughout Vectaix C1 was guided by experimental organic synthesis, materials characterization, and electrochemistry expertise from co-author Zhijun Wang's research program at the University of North Dakota. Specifically, experimental work on UV-driven $[2+2]$ photocycloaddition of maleimides into stereochemically defined cyclobutane bisimides and tetraamides with $^1$H-NMR and single-crystal X-ray structural verification~\cite{manjahi2026photocycloaddition,nissen2025maleic} directly informed our organic mechanism, stereochemical \texttt{mol2d} chirality, and spectroscopic elucidation suites. Likewise, peer-reviewed research on carboxyl-engineered organic cathodes for aqueous iron-ion batteries governed by dual $\text{Fe}^{2+}/\text{H}^+$ coordination and interfacial FeOOH activation~\cite{li2026acsnano} shaped our electrochemical potential, coordination chemistry, and materials-science problem curation, as well as the physically grounded missing-parameter templates used to train \textsc{Vectaix C1 Decision}'s \texttt{ABSTAIN} gate.

\paragraph{Stage 1 Chemistry Continued Pretraining Corpus}
We pack nine contamination-audited token pools into little-endian \texttt{uint32} memory-mapped shards as \texttt{c1-chem-cpt-v1}, totaling \textbf{337,977,472 training tokens} and \textbf{5,421,848 validation tokens}; the full nine-pool breakdown is reported in Table~\ref{tab:cpt_corpora} in Appendix~\ref{app:corpus_cpt}. Eight chemistry-dedicated pools comprising 219.67M tokens and 88\% of sampling weight span structured bilingual textbooks---starting from 7,881 authored chapters and retaining 7,863 chapters or 23.76M tokens after removing 18 English n-gram overlaps, zero Chinese overlaps, and zero duplicates---alongside computational chemistry arXiv preprints, extended chemistry educational texts, specialist monographs, curriculum exercises, and transition-metal complex property narratives derived from tmQMg~\cite{kneiding2023tmqmg}. The remaining 12\% sampling weight draws from a 118.31M-token bilingual STEM replay pool named \texttt{bilingual\_replay} to prevent catastrophic forgetting.

\paragraph{Stage 2 Hybrid-Thinking and Multimodal SFT Corpora}
To teach concise, disciplined reasoning without sacrificing direct-answer usability, compact specialization combines two contamination-audited bilingual datasets:
\begin{itemize}
    \item \texttt{c1-chem-thinking-sft-v1}: Auditing 12,009 bilingual question--answer pairs removes 3 evaluation overlaps and zero duplicates to yield \textbf{12,006 examples}, partitioned into \textbf{8,410 thinking-mode} derivations at 70.0\% with concise \texttt{<think>} chains and \textbf{3,596 direct-mode} answers at 30.0\%, split into 11,646 training and 360 validation items.
    \item \texttt{c1-chem-hard-v2}: \textbf{6,002} graduate- and olympiad-level bilingual problems covering physical chemistry thermodynamics and kinetics, organic mechanisms, coordination and crystal-field inorganic chemistry, and spectroscopic or crystallographic elucidation across NMR, IR, XRD, and MS.
\end{itemize}
For \textsc{Vectaix C1 Pro}, combining both corpora under the Aho--Corasick firewall and a 2,048-token cap yields \textbf{14,007 training} and \textbf{433 validation} examples. For \textsc{Vectaix C1 Ultra}, we construct a dedicated multimodal and long-chain reasoning mixture combining \textbf{1,497 programmatic six-panel visual chemistry problems} spanning 2D stereochemistry, reaction schemes, NMR/IR/MS spectra, and physical-chemistry plots with \textbf{2,563 deep graduate and olympiad derivations} packed via Gurobi MILP at zero overlap against MMLU-Pro Chemistry.

\paragraph{Stage 4 On-Policy Verifier Corpus}
To train a calibrated verifier free of train-to-test stem memorization, we assemble \texttt{c1-decision-trajectories-v2} by sampling stochastic on-policy rollouts at $T=0.8$ and $p=0.95$ from \textsc{Vectaix C1} and \textsc{Vectaix C1 Pro} across our 21 deterministic quantitative generators and audited multiple-choice pools. Each rollout is deterministically graded into \texttt{ACCEPT} when it yields the correct answer with valid \texttt{</think>} and \texttt{\textbackslash boxed\{\}} formatting, or \texttt{REJECT} otherwise. To cover subtle scientific errors under-represented in strong-model rollouts, we augment accepted trajectories with programmatic hard negatives: sign inversions in $\Delta G^\circ$, $\Delta H^\circ$, and $E_{\text{cell}}$; order-of-magnitude unit drift by $\times 10$, $\times 0.1$, or $\times 1000$ emulating $\text{J}\leftrightarrow\text{kJ}$ and $\text{mL}\leftrightarrow\text{L}$ slips; and $\pm 18\%$ to $\pm 28\%$ arithmetic drift, premature truncation, or final-option contradictions. Finally, 12 realistic ill-posed templates---such as Gibbs $\Delta G^\circ$ without temperature $T$, buffer pH without $\text{p}K_a$, Bragg angle without X-ray wavelength $\lambda$, Nernst potential without electron count $n$, and unmeasured proprietary $^1$H-NMR shifts---paired with plausible guesses teach reliable abstention. Grouping strictly by normalized question stem across \textbf{4,404 unique bilingual stems} produces a zero-stem-leakage split of \textbf{13,829 training} and \textbf{1,169 validation} trajectories. To train \textsc{Vectaix C1 Decision Pro} without format or modality shift while keeping the original 1,169-item \texttt{val\_v2} benchmark strictly untouched for matched scaling comparison, we construct \texttt{c1-decision-pro-v3} from three disjoint sources. First, we retain all 13,829 matched \texttt{v2} training trajectories. Second, we add \textbf{4,800 frontier long-CoT multi-format trajectories} spanning \verb|\boxed{}|, \answertag\texttt{...[/ANSWER]}, and \texttt{Answer: X} wrappers paired with hard numeric, MCQ, and truncation negatives alongside 300 held-out \texttt{val\_frontier} items, after removing 12 contaminated stems against 1,909 ChemBench and MMLU-Pro fingerprints. Third, we add \textbf{2,879 native six-panel multimodal visual verification trajectories} covering \texttt{ACCEPT}, stereochemical, formula, and numeric \texttt{REJECT} negatives, and ill-posed visual \texttt{ABSTAIN} queries, split strictly by image from 252 held-out \texttt{val\_mm} trajectories and 100\% disjoint from ChemVision-120.

\section{Specialization Pipelines: Compact Full-Parameter and Single-GPU 35B-A3B Hybrid-MoE}
\label{sec:training}

Compact Vectaix C1 models from 0.75B to 8.95B are specialized with \emph{full-parameter BF16 updates}---without LoRA or frozen adapters---so low-level chemical token representations, recurrent Gated DeltaNet state dynamics, and upper-layer algebraic reasoning co-adapt end-to-end. At the 35B-A3B multimodal Hybrid-MoE scale, \textsc{Vectaix C1 Ultra} combines CPU-pinned N-gram tables with exact Gurobi~14.0.0 MILP sequence packing, gradient-guided heterogeneous LoRA allocation, targeted multimodal GRPO, and Modality-Decoupled WiSE-FT to train cleanly on a single 96\,GB Blackwell GPU.

\subsection{Stage 1: Full-Parameter Chemistry Continued Pretraining}
\label{subsec:stage1_cpt}

\paragraph{Chunked 248K-Vocabulary Cross-Entropy}
With a 248,320-token vocabulary, naively casting $[B, L, V]$ logits to FP32 at sequence length $L=2{,}048$ consumes over $8$\,GB of activation memory for a batch of four sequences alone. Following \texttt{CHM/c1/config.py}, we compute exact cross-entropy by extracting final hidden states $\mathbf{H} \in \mathbb{R}^{N_{\text{valid}} \times d}$ at valid target positions and projecting \texttt{lm\_head} in checkpointed chunks of $C=1{,}024$ tokens in FP32:
\begin{equation}
\mathcal{L}_{\text{CPT}}(\theta) = \frac{1}{N_{\text{valid}}} \sum_{m=1}^{\lceil N_{\text{valid}}/C \rceil} \sum_{t \in \mathcal{I}_m} -\log \frac{\exp\!\left(\mathbf{w}_{y_t}^\top \mathbf{h}_t\right)}{\sum_{v=1}^{V} \exp\!\left(\mathbf{w}_v^\top \mathbf{h}_t\right)},
\label{eq:chunked_ce}
\end{equation}
where activation checkpointing recomputes each 1,024-token projection during backpropagation, reducing peak logit memory by $>16\times$ while preserving bit-exact gradients.

\paragraph{Optimization and Nine-Panel Monotonic Convergence}
We sample contiguous 2,048-token blocks from \texttt{c1-chem-cpt-v1} at a fixed global batch size of 262,144 tokens per step under a cosine learning-rate schedule with 5\% linear warmup to peak $\eta$ and decay to $0.1\eta$, using AdamW with $\beta_1=0.9$, $\beta_2=0.95$, weight decay $0.1$ on 2D+ weights, gradient norm clipping at $1.0$, and 8-bit optimizer states via \texttt{adamw8bit} for 4.21B and 8.95B. Continued pretraining exposure scales inversely with backbone capacity to avoid overfitting: 420.2M tokens across 1,603 steps at $\eta=3\times 10^{-5}$ for \textsc{C1 Lite}, 262.1M tokens across 1,000 steps at $\eta=1.5\times 10^{-5}$ for \textsc{C1}, and 157.3M tokens across 600 steps at $\eta=1\times 10^{-5}$ for \textsc{C1 Pro}. As detailed across all nine held-out panels in Table~\ref{tab:cpt_panels} in Appendix~\ref{app:corpus_cpt}, every validation panel---including \texttt{bilingual\_replay}---decreases monotonically at all three scales. On our frozen 531-passage chemistry text panel covering 225,187 UTF-8 bytes, compression improves by $-0.343$, $-0.344$, and $-0.307$ \texttt{bits/byte} for Lite, C1, and Pro, respectively, while \textsc{C1 Pro} lifts tmQMg transition-metal gap ranking from $50.00\%$ to $66.80\%$ and raises zero-shot ARC-Challenge from $93.94\%$ to $94.11\%$ after CPT and $94.45\%$ after final GRPO.

\subsection{Stage 2: Native ChatML Hybrid-Thinking SFT}
\label{subsec:stage2_sft}

Starting from Stage~1 CPT checkpoints, we perform full-parameter Hybrid-Thinking supervised fine-tuning aligned strictly to Qwen3.5's native \texttt{chat\_template.jinja} control structure. Each thinking-mode sample follows
\[\begin{aligned}
&\texttt{<|im\_start|>user}\backslash\texttt{n}\; x \;\texttt{<|im\_end|>}\backslash\texttt{n} \\
&\texttt{<|im\_start|>assistant}\backslash\texttt{n}\texttt{<think>}\backslash\texttt{n}\; c \;\texttt{</think>}\backslash\texttt{n}\backslash\texttt{n}\; y \;\texttt{<|im\_end|>},
\end{aligned}\]
whereas direct-mode samples emit an empty thinking block \texttt{<think>\textbackslash n\textbackslash n</think>\textbackslash n\textbackslash n} immediately before the concise answer $y$. Loss is masked with \texttt{-100} over prompt tokens and computed solely over assistant completion tokens via Eq.~\eqref{eq:chunked_ce}.

Both \textsc{C1 Lite} and \textsc{C1} train for 3 epochs on \texttt{c1-chem-thinking-sft-v1} at $\eta=2\times 10^{-5}$ and $\eta=1.2\times 10^{-5}$, respectively. \textsc{C1 Pro} trains on the union of \texttt{c1-chem-thinking-sft-v1} and \texttt{c1-chem-hard-v2} across 14,007 training and 433 validation examples for 2 epochs over 876 steps with global batch size 32, $\eta=6\times 10^{-6}$, weight decay $0.05$, and 8\% warmup. Validation cross-entropy on \textsc{C1 Pro} drops from \textbf{0.9118} to \textbf{0.5656}, immediately raising quantitative calculation accuracy on \texttt{quant\_130} to $98.5\%$, MMLU College Chemistry CoT to $69.0\%$, and ChemBench Analytical Generation to $25/78$ after SFT and $24/78$ or $30.8\%$ on the final GRPO release, versus $3/78$ for unmodified \texttt{Qwen3.5-9B}. Training on focused 300--400 token scientific derivations instills high reasoning density rather than wandering verification loops, preventing the truncation collapse observed in unmodified reasoning backbones.

\subsection{Stage 3: Hard-Mined Verifiable Chemistry Reinforcement Learning}
\label{subsec:stage3_grpo}

Supervised imitation alone cannot penalize subtle arithmetic slips, unit mismatches, or sign reversals in quantitative chemistry. We therefore apply Group Relative Policy Optimization, or GRPO~\cite{shao2024deepseekmath,deepseek2025r1}, paired with deterministic verifiable chemistry rewards.

\paragraph{21 Deterministic Bilingual Chemistry Generators}
We implement 21 programmatic problem generators in \texttt{CHM/c1/train\_grpo.py} and \texttt{CHM/c1/hard\_generators.py} that instantiate fresh numerical parameters on every training step, making exact answer memorization impossible. Thirteen foundational English and Chinese generators cover Henderson--Hasselbalch buffer pH, the ideal gas law, Gibbs free energy $\Delta G^\circ = \Delta H^\circ - T\Delta S^\circ$, first-order kinetic half-life, galvanic standard cell potential $E^\circ_{\text{cell}}$, Nernst potential, organic index of hydrogen deficiency, Bragg's law diffraction spacing, $\text{CaCO}_3$ gas stoichiometry at STP, Beer--Lambert absorbance, and freezing-point depression. Eight graduate- and olympiad-level generators extend \textsc{C1 Pro} to Arrhenius activation energy $E_a$, Clausius--Clapeyron vapor pressure, van~'t~Hoff equilibrium shift $K_2$, octahedral crystal field stabilization energy, Faraday electrolysis mass deposition, polymer osmotic pressure molar mass, and cubic powder XRD indexing linking lattice constant $a$ and $2\theta$ across $(hkl)$ reflections. Programmatic generators supply 65\% of training prompts, paired with 35\% contamination-audited bilingual MCQ and binary chemistry problems.

\paragraph{Pass@4 Golden-Zone Hard Mining and Unbiased Schulman KL Objective}
Because GRPO yields zero policy gradient whenever all $G$ sampled completions receive identical rewards, we pre-screen 900 candidate prompts for \textsc{C1 Pro} with $K=4$ rollouts at $T=0.8$ and $p=0.95$, retaining strictly the \emph{golden-difficulty zone}:
\begin{equation}
\mathcal{D}_{\text{gold}} = \left\{ x \in \mathcal{D}_{\text{cand}} \;\middle|\; 1 \le \sum_{k=1}^{4} \mathbb{I}\!\left[\text{correct}\!\left(y_k, x\right)\right] \le 3 \right\},
\label{eq:pass4_mining}
\end{equation}
which removes trivial $4/4$ and unsolvable $0/4$ prompts and sustains an active-group fraction between $0.50$ and $1.00$. For each rollout $y_i$ over $G=8$ completions per prompt and 4 prompts per step, a balanced-brace \texttt{\textbackslash boxed\{\}} parser assigns the rule-based reward:
\begin{equation}
r_i = 0.15\,\mathbb{I}\!\left[\text{fmt}(y_i)\right] + 0.85\,\mathbb{I}\!\left[\text{correct}(y_i, x)\right],
\label{eq:rlvr_reward}
\end{equation}
where $\text{fmt}(y_i)$ verifies a closed \texttt{</think>} block of 20--8,000 characters preceding \texttt{\textbackslash boxed\{\}}, and $\text{correct}(y_i, x)$ checks exact option match or numeric tolerance $|v - v^*| \le \max(\tau_{\text{abs}}, |v^*|\tau_{\text{rel}})$. Within each non-degenerate group satisfying $\sigma_r > 10^{-6}$, we compute $\hat{A}_i = (r_i - \bar{r}) / (\sigma_r + 10^{-6})$ and minimize the token-normalized GRPO loss with the non-negative unbiased Schulman KL estimator~\cite{schulman2020kl}:
\begin{equation}
\mathcal{L}_{\text{GRPO}}(\theta) = \frac{1}{\sum_{i=1}^{G}|y_i|} \sum_{i=1}^{G}\sum_{t=1}^{|y_i|} \left[ -\exp\!\left(\log \pi_\theta(y_{i,t} \mid x, y_{i,<t}) - \text{sg}[\log \pi_\theta(y_{i,t} \mid x, y_{i,<t})]\right)\hat{A}_i + \beta \, d_{\text{KL}}^{(i,t)} \right],
\label{eq:grpo_loss}
\end{equation}
\begin{equation}
d_{\text{KL}}^{(i,t)} = \exp\!\left(\Delta_{i,t}\right) - \Delta_{i,t} - 1, \qquad \Delta_{i,t} = \text{clip}\!\left(\log \pi_{\text{ref}}(y_{i,t} \mid x, y_{i,<t}) - \log \pi_\theta(y_{i,t} \mid x, y_{i,<t}),\, -20,\, 20\right),
\label{eq:schulman_kl}
\end{equation}
with $\beta = 0.02$. Pairing 512-token chunked \texttt{sequence\_logprobs} with \texttt{--ref-cpu-offload} streams $\pi_{\text{ref}}$ onto GPU solely during the no-gradient reference pass, allowing full-parameter 8.95B GRPO on one GPU. \textsc{C1 Pro} runs 350 steps with \texttt{max\_new\_tokens} $= 1{,}280$ at $\eta = 6\times 10^{-7}$, while \textsc{C1} and \textsc{C1 Lite} run 400 steps with \texttt{max\_new\_tokens} $= 640$ at $\eta = 1\times 10^{-6}$ and $1.5\times 10^{-6}$. Throughout training, format compliance stays near $100\%$ and KL divergence stays within $[0.0003, 0.0006]$, lifting \textsc{C1 Pro}'s C-Eval High School Chemistry CoT by $10.5$\,pp from $68.4\%$ to $78.9\%$ and overall C-Eval CoT to $87.3\%$. For controlled paradigm comparison at $\sim 1$B scale, we also pretrain the 1.01B Dense Llama control \textsc{Vectaix C1 Exp} from random weights on 5.244B tokens before running the identical SFT and GRPO stages; full training details and contrast diagnostics are documented in Appendix~\ref{app:from_scratch}.

\subsection{Stage 4: Calibrated Bilingual Verification with \textsc{Vectaix C1 Decision}}
\label{subsec:stage4_decision}

Reliable laboratory inference requires a calibrated verifier~\cite{cobbe2021verifiers} that separates sound derivations from subtle unit or sign errors and abstains on ill-posed queries. We initialize the 4.21B \textsc{Vectaix C1 Decision} model from \textsc{Vectaix C1} and run full-parameter BF16 dual-mode SFT with \texttt{adamw8bit}, $\eta=1\times 10^{-5}$, 2 epochs totaling $1{,}428$ optimizer steps, and $\max L = 1{,}536$ on \texttt{c1-decision-trajectories-v2}:
\begin{itemize}
    \item \textbf{Mode A: Single-Forward Calibrated Scoring.} Applied to 100\% of trajectories under \texttt{<think>\textbackslash n\textbackslash n</think>\textbackslash n\textbackslash nVerdict:\textbackslash n}, supervision sits solely on the verdict token and \texttt{<|im\_end|>}. Because \texttt{ACCEPT} at ID~93997, \texttt{REJECT} at ID~762, and \texttt{ABSTAIN} at ID~1803 occupy distinct first-token IDs in Qwen3.5's tokenizer, inference right-pads batches for exact Gated DeltaNet state alignment, indexes the last non-pad hidden state $\mathbf{h}_{\text{last}}$, and projects \emph{only those three rows} of \texttt{lm\_head} in FP32---returning calibrated probabilities in a single prefill pass with zero 248K-vocabulary overhead.
    \item \textbf{Mode B: Bilingual Critique-Then-Decide.} Applied to 60\% of \texttt{ACCEPT} and \texttt{REJECT} trajectories and 100\% of \texttt{ABSTAIN} trajectories under an open \texttt{<think>\textbackslash n} block, the model audits dimensional consistency, stoichiometry, sign conventions, and parameter completeness in English or Chinese before emitting \texttt{Verdict:\textbackslash n\{V\}}.
\end{itemize}

Holding model weights fixed, we fit a single post-hoc temperature scalar $T^* > 0$~\cite{guo2017calibration} on the 1,169 unseen-stem validation trajectories by minimizing three-class negative log-likelihood:
\begin{equation}
p_c(x, y; T) = \frac{\exp(z_c(x, y) / T)}{\sum_{c' \in \mathcal{V}} \exp(z_{c'}(x, y) / T)}, \qquad
T^* = \arg\min_{T > 0} \left[ -\frac{1}{N_{\text{val}}} \sum_{i=1}^{N_{\text{val}}} \log p_{c_i^*}(x_i, y_i; T) \right],
\label{eq:temp_scaling}
\end{equation}
yielding \textbf{$T^* = 3.4327$}. On the unseen-stem validation split---tabulated alongside our earlier 0.75B v1 ablation in Table~\ref{tab:verifier_val} in Appendix~\ref{app:verifier_sf}---\textsc{Vectaix C1 Decision} achieves \textbf{90.76\%} three-way accuracy, \textbf{0.9242} Macro-F1, \textbf{1.0000} \texttt{ABSTAIN} F1, \textbf{0.9531} binary verifier AUROC, and \textbf{0.0251} ten-bin ECE. On our 6-case bilingual Critique-Then-Decide diagnostic suite, it scores \textbf{6/6}, catching a subtle Chinese sign-inversion error on \texttt{zh\_reject\_sign\_error} with $P(\texttt{REJECT}) = 0.8632$ that the earlier 0.75B ablation missed.

\subsection{Single-GPU 35B-A3B Multimodal Hybrid-MoE Specialization: \textsc{Vectaix C1 Ultra}}
\label{subsec:ultra_training}

Standard distributed fine-tuning of a 35B-A3B multimodal Mixture-of-Experts checkpoint (56.8B stored weights including the 20.5B N-gram table) typically requires multi-node H100 or H200 clusters. By pinning \texttt{Qwen4-35B-A3B}'s cold $20.5$B N-gram embedding table in host RAM while loading the active MoE and $1.3$B vision layers in 4-bit NF4 with FP32 trainable adapters, we execute both multimodal supervised fine-tuning and verifiable GRPO cleanly on a single 96\,GB NVIDIA RTX PRO 6000 Blackwell GPU on CURC Alpine at $71.64$\,GB peak VRAM with zero out-of-memory failures.

Rather than relying on heuristic sequence padding and uniform adapter ranks, we embed \textbf{Gurobi Optimizer 14.0.0}~\cite{gurobi2024} directly inside training across two exact mixed-integer linear programs:
\begin{enumerate}
    \item \textbf{MILP Sequence Packing.} On our contamination-audited bilingual long-reasoning chemistry corpus, we solve an exact bin-packing MILP over 1,787 derivation traces under a 4,096-token bin ceiling. Gurobi packs all 1,963,625 tokens into exactly 510 bins at \textbf{94.0\% packing efficiency} with only $6.0\%$ padding waste, yielding a $3.5\times$ training throughput speedup.
    \item \textbf{Heterogeneous Layer-Wise LoRA Knapsack.} After estimating gradient sensitivity across all 42 module groups covering the vision tower, cross-modal vision merger, and all 40 Hybrid-MoE language layers, we solve an exact multiple-choice knapsack MILP choosing rank $r_g \in \{8, 16, 32, 64\}$ per group~\cite{hu2022lora} under a strict $48.0$M trainable-parameter budget. Gurobi converges to proven optimality at \texttt{status=2}, allocating \textbf{47,966,208 of 48,000,000 parameters} at \textbf{99.93\% budget utilization}: 14 groups at $r=64$, 18 groups at $r=32$, 9 groups at $r=16$, and 1 group at $r=8$. As shown in Figure~\ref{fig:ultra_multimodal}B, the optimizer autonomously concentrates $r=64$ capacity on the periodic full soft-attention layers \texttt{L11}, \texttt{L15}, \texttt{L19}, \texttt{L23}, and \texttt{L39} alongside \texttt{vision\_merger}, while assigning minimal rank $r=8$ to \texttt{vision\_top}.
\end{enumerate}

Stage~2 multimodal supervised fine-tuning combines 1,497 programmatic six-panel visual chemistry problems with 2,563 deep olympiad and graduate long-chain traces encoded in Qwen4's native \texttt{reasoning\_content} field over 247 optimizer steps in 37.4 minutes, lowering training loss smoothly from $0.7778$ to $0.4978$ with gradient norms in $[0.41, 0.57]$. Stage~3 targeted multimodal GRPO then executes 24 verifiable RL steps in 28.3 minutes, focusing 17 boundary updates on 2D stereochemical and molecular-formula perception under tight unbiased KL control in $[0.118, 0.221]$. Finally, as analyzed mechanistically in Section~\ref{subsec:ultra_mechanistic}, we merge the trained adapters into lossless 105\,GB BF16 \texttt{safetensors} shards via \textbf{Modality-Decoupled WiSE-FT}~\cite{wortsman2022wiseft} at $\lambda_{\text{lang}} = 0.35$ and $\lambda_{\text{vis}} = 0.0$, preserving sub-pixel wedge--dash stereochemical geometry while retaining specialized chemical reasoning.

\paragraph{Single-GPU Multimodal Verifier Specialization: \textsc{Vectaix C1 Decision Pro}}
To scale calibrated verification to the identical 35B-A3B (3.0B active) \texttt{Qwen4-35B-A3B} architecture, \textsc{Vectaix C1 Decision Pro} executes pure-BF16 single-GPU training on a 96\,GB Blackwell node via CPU-pinned N-gram loading and Gurobi~14.0.0 optimization while introducing three verifier-specific mechanisms. First, \texttt{Qwen4-35B-A3B} preserves the exact three distinct first-token verdict IDs \texttt{[ACCEPT=93997, REJECT=762, ABSTAIN=1803]} under \texttt{reasoning\_effort="off"} followed by \texttt{"Verdict:\textbackslash n"}, enabling exact three-row FP32 \texttt{lm\_head} projection with zero 248K-vocabulary overhead alongside native \texttt{reasoning\_content} Mode~B critique supervision at \texttt{reasoning\_effort="high"}. Second, Mode~A verification examples are strictly length-bucketed without cross-example concatenation to eliminate recurrent Gated DeltaNet state bleed and are supervised with a joint calibrated objective $\mathcal{L} = 0.55\,\mathcal{L}_{\text{3-class}} + 0.45\,\mathcal{L}_{\text{LM}}$, while 5,432 Mode~B critique traces are packed by Gurobi~14.0.0 MILP into 1,057 bins at \textbf{94.61\%} efficiency for a $5.14\times$ speedup. Third, empirical gradient probing followed by exact Gurobi~14.0.0 heterogeneous LoRA knapsack optimization allocates \textbf{47,966,208 of 48,000,000} trainable parameters at \textbf{99.93\%} budget utilization across 5 groups at $r=8$, 7 at $r=16$, 14 at $r=32$, and 16 at $r=64$, concentrating $r=64$ on periodic full soft-attention layers, mid-network semantic reasoning layers, the final verdict projection layer \texttt{L39}, and \texttt{vision\_merger}. Training converges over 1,145 steps in 164.9 minutes at a constant 85.8\,GB VRAM ceiling as loss falls from $1.1483$ to $0.0162$. A held-out Modality-Decoupled WiSE-FT sweep over $(\lambda_{\text{lang}}, \lambda_{\text{vis}}) \in \{(1.0,1.0), (1.0,0.35), (0.80,0.0)\}$ selects $(1.0, 1.0)$ with optimal post-hoc temperature $T^* = 1.1850$, cutting $\text{ECE}$ from $0.0187$ to \textbf{0.0087} and confirming that Gurobi's rank allocation prevents vision--language interference during verification before lossless export to 22 SHA-256-verified BF16 shards.

\section{ScreamingFace Heterogeneous Fusion and Gurobi MILP Causal Cascade}
\label{sec:fusion_gurobi}

Even well-specialized single models exhibit substantial variance across chemical subfields: across all 2,785 items of full \texttt{inspect-chembench}, the 8.95B \textsc{Vectaix C1 Pro} at $0.5512$ and the 4.21B \textsc{Vectaix C1} at $0.5454$ solve $365$ and $349$ \emph{mutually unique} problems, yielding a two-model union Oracle of $0.6765$ covering $1{,}884$ items, a compact seven-recipe Oracle of $0.7350$ covering $2{,}047$ items, and a full-family Oracle including \textsc{Vectaix C1 Ultra} of $0.8259$ covering $2{,}300$ items. Capturing this cross-scale complementarity without cloud API fees or runaway latency requires both a high-throughput local multi-model runtime and an exact mathematical routing policy.

\subsection{Local OpenMined ScreamingFace Multi-Model Fusion Architecture}
\label{subsec:sf_fusion}

We integrate the Vectaix C1 family directly into the official OpenMined \path{screamingface[runtime]==0.1.19} orchestration engine~\cite{openmined2025screamingface,aisi2024inspect} through a dedicated local OpenAI-compatible multi-model server in \path{CHM/c1/sf_local_server.py} and declarative runners in \path{CHM/c1/run_sf_chembench.py} and \path{CHM/c1/eval_ultra_sf_fusion.py}. Extending self-consistency and test-time compute scaling~\cite{wang2023selfconsistency,snell2024testtime} across heterogeneous compact and sparse-MoE weights, five engineering mechanisms make local multi-model Fusion practical on a single GPU:

\begin{enumerate}
    \item \textbf{Greedy-Anchored Heterogeneous and Cross-Scale Committees.} At compact $\le 9$B scale, every Fusion recipe fans out over a fixed five-member panel of three Pro and two C1 rollouts:
    \[
    \mathcal{P}_5 = \bigl[\,\texttt{pro-greedy},\; \texttt{pro-t06-s1},\; \texttt{pro-t06-s2},\; \texttt{c1-greedy},\; \texttt{c1-t06-s1}\,\bigr],
    \]
    combining two reusable deterministic greedy anchors at $T=0.0$ with three stochastic trajectories at $T=0.6$ and $p=0.95$. Because compact derivations average only 324--352 tokens, all five members complete within $\sim 1{,}688$ combined tokens. At the cross-scale apex, \textbf{Cross-Scale SF Fusion} combines three \textsc{Vectaix C1 Ultra} MoE rollouts with \textsc{Vectaix C1 Pro} and \textsc{Vectaix C1}, while \textbf{Multimodal Adjudicator} re-grounds three stochastic visual trajectories directly against the input molecular or spectral image.

    \item \textbf{Zero-Extra-VRAM Virtual Route Aliases.} Rather than loading duplicate model copies into VRAM, our server registers lightweight virtual route aliases under \texttt{ROUTE\_ALIASES} that share the exact same BF16 weights in GPU memory at zero additional VRAM while binding distinct $(T, p, \text{seed})$ decoding profiles and isolated cache keys. On 48--96\,GB GPUs all four compact models remain simultaneously GPU-resident at $37.0$\,GB total; on 24\,GB GPUs an LRU \texttt{ModelResidencyManager} pins weights in host RAM and swaps over PCIe under a global \texttt{CUDA\_LOCK}, with optional NF4 quantization below 20\,GB.

    \item \textbf{Single-Forward Calibrated Verifier Protocol.} When ScreamingFace invokes \texttt{sf.Judge} targeting \path{local/vectaix-c1-decision}, the server routes all candidates through \texttt{DecisionJudgeEngine} using batch size 8, right-padding, 3-row FP32 \texttt{lm\_head} projection, and post-hoc temperature $T^* = 3.4327$, returning calibrated $P(\texttt{ACCEPT})$ scores for all five candidates in a single prefill pass at roughly $0.10\times$ the cost of a generative C1 pass per candidate.

    \item \textbf{Four Controlled Fusion Topologies and First-Principles Adjudication.} Using ScreamingFace's composable \texttt{>>} pipeline algebra over the cached panel---with tier cost weights detailed in Table~\ref{tab:fusion_recipes} in Appendix~\ref{app:verifier_sf}---\textsc{Fusion-Vote} applies majority voting over RE2-extracted \answertag{} tags, \textsc{Decision-BoN} selects the verifier argmax, \textsc{Decision-WVote} performs verifier-weighted voting, and \textbf{\textsc{Fusion-Adjudicator}} filters to the top 3 candidates by calibrated \textsc{C1 Decision} score via \texttt{sf.Rank(3, by="score:judge")} before invoking \textsc{Pro} or \textsc{Ultra} via \texttt{sf.Synthesize} to verify equations, units, stereochemistry, and option letters from first principles.

    \item \textbf{Dynamic GPU Micro-Batching and Deterministic SQLite WAL Caching.} Each physical model runs an asynchronous worker thread that coalesces concurrent HTTP requests over a 45\,ms window, partitions batches by identical $(\texttt{do\_sample}, T, p)$ tuples, and memoizes completions and verifier scores in a thread-safe SQLite WAL database keyed by the SHA-256 digest of $(\text{route}, \text{messages}, \text{max\_tokens}, T, p)$. Across the full 19,495-case compact \texttt{inspect-chembench} ablation, this cache stored 22,398 unique records, served \textbf{114,043 exact hits}, and recorded \textbf{0 execution failures}.
\end{enumerate}

\subsection{Gurobi 14.0.0 Exact Two-Stage Causal MILP Cascade Router}
\label{subsec:gurobi_milp}

Running full \textsc{Fusion-Adjudicator} at $11.01\times$ C1 cost on every query wastes compute on straightforward chemistry questions that a single compact pass already solves with high certainty~\cite{chen2023frugalgpt,ong2024routellm}. We formalize adaptive test-time compute allocation under an explicit global budget $B$ using exact Mixed-Integer Linear Programming solved to global optimality via \textbf{Gurobi Optimizer 14.0.0}~\cite{gurobi2024}. Every routing policy is evaluated under \emph{strict five-fold stratified out-of-fold cross-validation} using only \emph{strictly causal} signals observable at each stage of execution, with zero future leakage from unexecuted models.

\paragraph{Strictly Causal Observable Strata}
In our compact cascade on \path{inspect-chembench} in \path{CHM/c1/optimize_gurobi_routing.py}, every query $i$ enters at Tier~0, running \textsc{C1-4B} greedy plus one \textsc{Decision} score at cost $c_0 = 1.10$. Stage-1 observables map query $i$ to one of 12 discrete Stage-1 strata $g_1(i) \in \mathcal{G}_1$ defined by the Cartesian product of three question types---\texttt{single\_mcq}, \texttt{multi\_mcq}, and \texttt{open\_numeric}---and four confidence bins: a missing \answertag{} tag, or $s_{\text{C1}}$ in training-fold tertiles $< q_{0.33}$, $[q_{0.33}, q_{0.67})$, and $\ge q_{0.67}$. If Stage~1 escalates, the system executes \textsc{C1 Pro} greedy plus one \textsc{Decision} score at cumulative cost $c_1 = 3.33$, revealing one of 18 discrete Stage-2 strata $g_2(i) \in \mathcal{G}_2$ combining question type, the cross-scale agreement indicator $\mathbb{I}[\hat{a}_{\text{C1}}(i) = \hat{a}_{\text{Pro}}(i)]$, and training-fold tertiles of $\max(s_{\text{C1}}(i), s_{\text{Pro}}(i))$, before terminating at Tier~1 \textsc{Pro-Solo}, Tier~2 \textsc{Fusion-Vote} at $c_2=8.88$, or Tier~3 \textsc{Fusion-Adjudicator} at $c_3=11.01$. Extending the same causal state space to include \textsc{Vectaix C1 Ultra} and Cross-Scale SF Fusion in \path{CHM/c1/optimize_gurobi_4tier.py} defines our four-tier active-FLOP cascade.

\paragraph{Exact Bilinear-Free Linearized Two-Stage MILP}
Coupling a Stage-1 stop indicator $z_{g_1} \in \{0,1\}$ with a conditional Stage-2 policy $\pi_k(g_1, g_2)$ naively creates bilinear terms $(1 - z_{g_1})\pi_k(g_1, g_2)$. Introducing joint Stage-2 terminal indicators $w_{g_1, g_2, k} \in \{0, 1\}$ for $k \in \{1, 2, 3\}$ eliminates all bilinearity and yields a single exact MILP over training fold $\mathcal{D}_{\text{tr}}$ of size $N_{\text{tr}}$:
\begin{align}
\max_{z,\, w} \quad & \sum_{g_1 \in \mathcal{G}_1} A_0(g_1)\, z_{g_1} \;+\; \sum_{(g_1, g_2) \in \mathcal{E}} \sum_{k \in \{1,2,3\}} A_k(g_1, g_2)\, w_{g_1, g_2, k} \label{eq:milp_obj} \\
\text{subject to} \quad & \sum_{k \in \{1,2,3\}} w_{g_1, g_2, k} = 1 - z_{g_1}, \qquad \forall (g_1, g_2) \in \mathcal{E}, \label{eq:milp_causal} \\
& \sum_{g_1 \in \mathcal{G}_1} C_0(g_1)\, z_{g_1} \;+\; \sum_{(g_1, g_2) \in \mathcal{E}} \sum_{k \in \{1,2,3\}} C_k(g_1, g_2)\, w_{g_1, g_2, k} \;\le\; B \cdot N_{\text{tr}}, \label{eq:milp_budget} \\
& z_{g_1} \in \{0,1\},\qquad w_{g_1, g_2, k} \in \{0,1\}, \label{eq:milp_binary}
\end{align}
where $A_0(g_1)$, $C_0(g_1)$, $A_k(g_1, g_2)$, and $C_k(g_1, g_2)$ denote exact training-fold solved counts and compute costs, and $\mathcal{E}$ is the set of observed $(g_1, g_2)$ pairs. Constraint~\eqref{eq:milp_causal} enforces strict causality: when $z_{g_1}=1$, all downstream variables $w_{g_1,g_2,k}$ are forced to $0$; when $z_{g_1}=0$, exactly one downstream tier $k \in \{1,2,3\}$ is selected as a function of $g_2$. All quantile boundaries and optimal policies $(z^*, w^*)$ are fit strictly on four training folds and applied out-of-fold to the held-out fold.

\paragraph{Item-Level OOF MILP and Zero-ML Agreement Exit Rule}
For continuous Stage-1 feature vectors $\boldsymbol{\phi}_i = [\mathbb{I}[\hat{a}_{\text{C1}}=\hat{a}_{\text{Pro}}],\, L_{\text{C1}},\, L_{\text{Pro}},\, \text{trunc}_{\text{C1}},\, \text{trunc}_{\text{Pro}},\, \text{tag}_{\text{C1}},\, \text{tag}_{\text{Pro}},\, s_{\text{C1}},\, s_{\text{Pro}},\, |s_{\text{Pro}}-s_{\text{C1}}|]$ on external OOD MMLU-Pro Chemistry, five-fold out-of-fold regularized logistic models predict $\hat{p}_{i,a} = \Pr(Y_{i,a}=1 \mid \boldsymbol{\phi}_i)$ and Gurobi~14.0.0 solves the exact item-level binary assignment program:
\begin{equation}
\max_{x_{i,a} \in \{0,1\}} \sum_{i=1}^{N} \sum_{a \in \mathcal{A}} \hat{p}_{i,a}\, x_{i,a}
\quad \text{s.t.} \quad
\sum_{a \in \mathcal{A}} x_{i,a} = 1 \;\;\forall i, \qquad
\sum_{i=1}^{N} \sum_{a \in \mathcal{A}} c_a\, x_{i,a} \le B \cdot N.
\label{eq:item_milp}
\end{equation}
Inspecting these exact solutions further yields a parameter-free deployment rule grounded in our cross-benchmark \emph{Agreement Law}:
\begin{equation}
\hat{y}_{\text{agree-exit}}(x_i) =
\begin{cases}
\hat{a}_{\text{Pro}}(x_i), & \text{if } \hat{a}_{\text{C1}}(x_i) = \hat{a}_{\text{Pro}}(x_i) \neq \varnothing, \quad \text{cost } 3.13\times, \\
\hat{y}_{\text{Fusion}}(x_i), & \text{otherwise}, \quad \text{cost } 8.39\times \text{ or } 11.01\times,
\end{cases}
\label{eq:agreement_exit}
\end{equation}
which requires zero training data, generalizes immediately to unseen benchmarks, and cuts OOD MMLU-Pro compact Fusion compute by \textbf{38.7\%} while preserving $0.7394$ accuracy within $0.27$\,pp of full five-member Fusion.

\section{Comprehensive Empirical Evaluation}
\label{sec:experiments}

We evaluate the complete seven-model Vectaix C1 family across five unified tiers of empirical evidence: global official 2,785-item \texttt{ChemBench 2.0.9} benchmarking against leading international and domestic frontier models in Section~\ref{subsec:ultra_chembench_global}; multimodal visual chemistry on ChemVision-120, out-of-distribution MMLU-Pro Chemistry, and the four-tier cross-scale frontier for \textsc{Vectaix C1 Ultra} in Section~\ref{subsec:ultra_fusion_cascade}; frontier multimodal and cross-scale verification scaling for \textsc{Vectaix C1 Decision Pro} in Section~\ref{subsec:decision_pro_eval}; head-to-head compact $\le 9$B evaluations on full \texttt{inspect-chembench} and OOD MMLU-Pro Chemistry under matched 1,536-token caps in Sections~\ref{subsec:exp_chembench}--\ref{subsec:exp_mmlupro}; and our frozen bilingual chemistry, analytical generation, anti-forgetting, and from-scratch scaling suite in Section~\ref{subsec:exp_frozen}.

\subsection{Compute Infrastructure and Reproducible Evaluation Protocols}
\label{subsec:protocols}

\paragraph{Compute Provenance}
All training and evaluation runs executed on academic and consumer-accessible accelerators without proprietary cluster infrastructure: the University of Colorado Boulder Research Computing CURC Alpine HPC cluster on \texttt{artxpro6000} NVIDIA RTX PRO 6000 Blackwell 96\,GB nodes, alongside Google Colab Pro+ using RTX PRO 6000 Blackwell, A100-40GB, L4-24GB, and H100 80\,GB GPUs. Exact mixed-integer linear programming optimization and statistical verification ran locally using Gurobi Optimizer 14.0.0~\cite{gurobi2024} under an Academic License.

\paragraph{Frozen Evaluation Contracts and Statistical Rigor}
Every comparison enforces identical prompts, tokenization paths, token budgets, and deterministic scoring code:
\begin{enumerate}
    \item \textbf{Official \texttt{ChemBench} across $N=2{,}785$ items.} All compact runs execute via \path{screamingface[runtime]==0.1.19}~\cite{openmined2025screamingface} against pinned revision \texttt{a36d91b7eb601253} of Inspect AI ChemBench~\cite{aisi2024inspect,mirza2024chembench} with deterministic \answertag\texttt{...[/ANSWER]} regex scoring, unified 2-shot prompting, and a 1,536-token cap across 33,420 item evaluations with 0 failures. Complete family runs including \textsc{Vectaix C1 Ultra} and \textsc{Ultra Cross-Scale Fusion} align by exact UUID across all 2,785 official items and are publicly archived on \texttt{jablonkagroup/ChemBench-Results} split \texttt{2.0.9}.
    \item \textbf{ChemVision-120 and External OOD \texttt{MMLU-Pro Chemistry}.} ChemVision-120 evaluates 120 unseen six-panel chemistry images including 74 stereochemical 2D structure items in \texttt{mol2d} under identical single-GPU Blackwell \texttt{vLLM-Qwen4} serving with NVFP4 KV-cache quantization and \texttt{TORCH\_SDPA} vision attention. External out-of-distribution \texttt{TIGER-Lab/MMLU-Pro Chemistry}~\cite{wang2024mmlupro} covers all 1,132 ten-option problems strictly excluded from training.
    \item \textbf{Frozen $\le 10$B Bilingual Chemistry and Anti-Forgetting Suite.} Public peers are benchmarked on identical Blackwell hardware across 531 held-out chemistry passages in \texttt{bits/byte}, ChemBench-SC, 78-item ChemBench Analytical Generation, MMLU Chemistry~\cite{hendrycks2021mmlu}, C-Eval Chemistry~\cite{huang2023ceval}, CMMLU Chemistry~\cite{li2024cmmlu}, ARC-Challenge~\cite{clark2018arc}, QM9~\cite{ramakrishnan2014qm9}, tmQMg~\cite{kneiding2023tmqmg}, and \texttt{quant\_130}. Two older checkpoints could not load under the unified runtime and are disclosed rather than omitted: \path{OpenDFM/ChemDFM-13B-v1.0} failed under \texttt{protobuf 6.33}, and \path{AI4Chem/ChemLLM-7B-Chat-1_5-DPO} lacked \path{rope_parameters['factor']} under \texttt{transformers v5}; the newer \texttt{ChemDFM-v1.5-8B}~\cite{zhao2024chemdfm} is fully evaluated across every suite.
\end{enumerate}
Every headline score reports a 10,000-resample percentile bootstrap 95\% confidence interval, and every paired comparison reports an exact two-sided McNemar test~\cite{mcnemar1947note}.

\subsection{Official Global \texttt{ChemBench 2.0.9} Evaluation Across the Complete Family}
\label{subsec:ultra_chembench_global}

Table~\ref{tab:chembench_global} and Figure~\ref{fig:chembench_global} in Section~\ref{sec:intro} position all seven submitted Vectaix C1 entries directly alongside major international and domestic frontier models published on \texttt{jablonkagroup/ChemBench-Results} split \texttt{2.0.9}.

\begin{table}[t]
\centering
\caption{Official 2,785-item \texttt{ChemBench} results from \texttt{jablonkagroup/ChemBench-Results} split \texttt{2.0.9}, reporting overall accuracy and the five core chemistry sub-disciplines across the Vectaix C1 family and major global and domestic frontier models. All Vectaix C1 scores are publicly archived on the official leaderboard.}
\label{tab:chembench_global}
\footnotesize
\setlength{\tabcolsep}{3.5pt}
\begin{adjustbox}{max width=\linewidth}
\begin{tabular}{@{}lrrrrrr@{}}
\toprule
\textbf{Model / System} & \textbf{Overall} & \textbf{General} & \textbf{Inorganic} & \textbf{Organic} & \textbf{Physical} & \textbf{Analytical} \\
\midrule
\textbf{Vectaix C1 Ultra Cross-Scale Fusion}, Ours & \textbf{0.6948} & \textbf{0.9597} & 0.9239 & 0.8881 & 0.8848 & 0.7237 \\
Claude Opus 4.8, Anthropic & 0.6729 & 0.9329 & 0.9022 & \textbf{0.9044} & 0.8545 & \textbf{0.8092} \\
Kimi K2.5, Moonshot Open & 0.6722 & 0.9128 & 0.9130 & 0.8741 & \textbf{0.8909} & 0.6513 \\
\textbf{Vectaix C1 Ultra Solo}, Ours, 3B Active & \textbf{0.6582} & 0.9396 & \textbf{0.9348} & 0.8718 & 0.8667 & 0.6908 \\
Claude Opus 4.5, Anthropic & 0.6553 & 0.9262 & 0.8913 & 0.8811 & 0.8364 & 0.6908 \\
DeepSeek-V3.2, DeepSeek Open & 0.6528 & 0.9195 & 0.8696 & 0.8535 & 0.8485 & 0.6250 \\
Llama-4-Maverick, Meta & 0.6454 & 0.8926 & 0.8913 & 0.8415 & 0.8364 & 0.6513 \\
o1-preview, OpenAI & 0.6435 & 0.8993 & 0.8913 & 0.8695 & 0.8424 & 0.6579 \\
Gemini 2.5 Flash, Google & 0.6411 & 0.9060 & 0.9022 & 0.8601 & 0.8424 & 0.6447 \\
DeepSeek-R1, DeepSeek 671B Open & 0.6373 & 0.8456 & 0.9130 & 0.8252 & 0.8485 & 0.5789 \\
GPT-5-nano, OpenAI & 0.6343 & 0.9060 & 0.9022 & 0.8298 & 0.8303 & 0.6513 \\
Qwen3-235B-A22B, Alibaba 235B Open & 0.6108 & 0.8725 & 0.8696 & 0.8089 & 0.8242 & 0.5592 \\
GLM-5, Zhipu AI Open & 0.5928 & 0.7785 & 0.7609 & 0.7855 & 0.6848 & 0.5263 \\
\textbf{Vectaix C1 Fusion Adjudicator}, Ours, $\le 9$B & \textbf{0.5867} & 0.8188 & 0.8370 & 0.7483 & 0.7939 & 0.5724 \\
Llama-3.1-405B-Instruct, Meta 405B Open & 0.5793 & 0.7919 & 0.7717 & 0.7558 & 0.7091 & 0.4868 \\
\midrule
\textbf{Vectaix C1 Pro}, Ours, 8.95B Solo & 0.5512 & 0.7584 & 0.7717 & 0.7086 & 0.7455 & 0.4868 \\
\textbf{Vectaix C1}, Ours, 4.21B Solo & 0.5454 & 0.7785 & 0.7826 & 0.6550 & 0.7091 & 0.4803 \\
\textit{Vectaix C1 Full-Family Panel Oracle} & \textit{0.8259} & --- & --- & --- & --- & --- \\
\bottomrule
\end{tabular}
\end{adjustbox}
\end{table}

Two core findings emerge immediately from Table~\ref{tab:chembench_global}:
\begin{itemize}
    \item \textbf{Single-GPU 3B-Active Solo Surpasses 671B Open and Proprietary Frontiers.} Executing on a single 96\,GB Blackwell GPU with $3.0$B active parameters per token, standalone \textsc{Vectaix C1 Ultra} achieves \textbf{0.6582} across $1{,}833$ of $2{,}785$ items---surpassing \texttt{Claude Opus 4.5} at $0.6553$, \texttt{DeepSeek-V3.2} at $0.6528$, \texttt{Llama-4-Maverick} at $0.6454$, \texttt{o1-preview} at $0.6435$, \texttt{Gemini 2.5 Flash} at $0.6411$, \texttt{DeepSeek-R1} at $0.6373$, \texttt{GPT-5-nano} at $0.6343$, \texttt{Qwen3-235B-A22B} at $0.6108$, and \texttt{GLM-5} at $0.5928$. It reaches $93.96\%$ in General Chemistry, $93.48\%$ in Inorganic Chemistry, $87.18\%$ in Organic Chemistry, $86.67\%$ in Physical Chemistry, and $69.08\%$ in Analytical Chemistry.
    \item \textbf{Cross-Scale ScreamingFace Fusion Reaches 0.6948 Overall.} Combining three \textsc{Vectaix C1 Ultra} rollouts with compact \textsc{Vectaix C1 Pro} and \textsc{Vectaix C1} lifts full official ChemBench accuracy by $+3.66$\,pp over \textsc{Ultra Solo} to \textbf{0.6948}, solving $1{,}935$ of $2{,}785$ problems. This exceeds \texttt{Claude Opus 4.8} by $+2.19$\,pp, \texttt{Kimi K2.5} by $+2.26$\,pp, \texttt{DeepSeek-V3.2} by $+4.20$\,pp, and \texttt{DeepSeek-R1} by $+5.75$\,pp, while attaining \textbf{95.97\%} in General Chemistry, \textbf{88.81\%} in Organic Chemistry, \textbf{88.48\%} in Physical Chemistry, \textbf{78.31\%} in Materials Science, and \textbf{72.37\%} in Analytical Chemistry. Even our compact $\le 9$B \textsc{Vectaix C1 Fusion Adjudicator} at \textbf{0.5867} outperforms \texttt{Llama-3.1-405B-Instruct} at $0.5793$. Notably, this breadth across organic synthesis, spectroscopic elucidation, and electrochemistry directly reflects the experimental domain guidance from co-author Zhijun Wang's peer-reviewed work on photochemical cyclobutane synthesis and aqueous battery cathode coordination~\cite{manjahi2026photocycloaddition,li2026acsnano}. Across all family members, the full-family panel oracle reaches \textbf{0.8259}, solving $2{,}300$ of $2{,}785$ tasks.
\end{itemize}

\subsection{Multimodal ChemVision-120, Ultra MMLU-Pro, and Four-Tier Cross-Scale Frontier}
\label{subsec:ultra_fusion_cascade}

\begin{figure}[t]
    \centering
    \includegraphics[width=\textwidth]{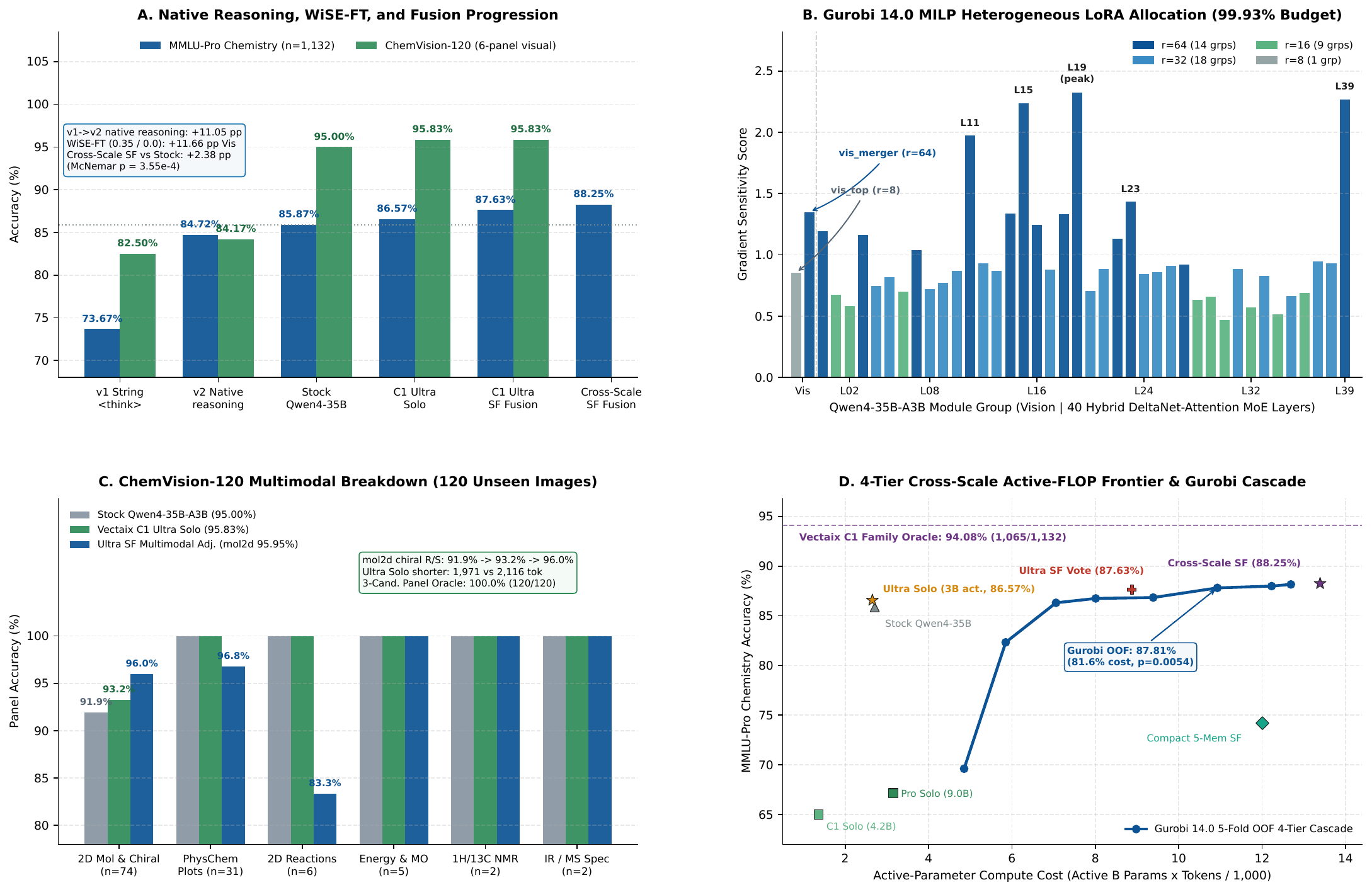}
    \caption{\textsc{Vectaix C1 Ultra} multimodal specialization, Gurobi~14.0.0 training optimization, and four-tier cross-scale frontier. Panel~A tracks the $+11.05$\,pp MMLU-Pro recovery from native \texttt{reasoning\_content} supervision, the $+11.66$\,pp ChemVision-120 surge from Modality-Decoupled WiSE-FT at $\lambda_{\text{lang}}=0.35$ and $\lambda_{\text{vis}}=0.0$, and statistically significant ScreamingFace Fusion gains over stock \texttt{Qwen4-35B-A3B}. Panel~B plots Gurobi~14.0.0 gradient-guided heterogeneous LoRA rank allocation across all 42 module groups at $99.93\%$ parameter-budget utilization, showing autonomous $r=64$ peaks on periodic full soft-attention layers and \texttt{vision\_merger} alongside $r=8$ on \texttt{vision\_top}. Panel~C details six-panel ChemVision-120 accuracy, highlighting \texttt{mol2d} stereochemistry reaching $95.95\%$ under Multimodal Adjudicator and $100\%$ Panel Oracle. Panel~D maps the five-fold strictly causal out-of-fold Gurobi~14.0.0 four-tier cascade across active-parameter FLOP budgets, reaching $88.25\%$ under Cross-Scale Fusion and a $94.08\%$ family oracle.}
    \label{fig:ultra_multimodal}
\end{figure}

Table~\ref{tab:ultra_benchmarks} and Figure~\ref{fig:ultra_multimodal} evaluate \textsc{Vectaix C1 Ultra} head-to-head against stock \texttt{Qwen4-35B-A3B} across visual stereochemistry and external out-of-distribution ten-option chemistry reasoning:
\begin{itemize}
    \item \textbf{Multimodal Stereochemistry on ChemVision-120.} Standalone \textsc{Vectaix C1 Ultra} beats stock \texttt{Qwen4-35B-A3B} on ChemVision-120 at \textbf{0.9583} vs.\ $0.9500$ while emitting shorter chains and completing faster: $1{,}970.8$ vs.\ $2{,}116.3$ mean tokens in $353.0$\,s vs.\ $377.3$\,s. On the hardest visual subset---\texttt{mol2d} across 74 unseen 2D skeletal structures testing Cahn--Ingold--Prelog $R$/$S$ chirality, stereocenter counts, and molecular formulas---re-grounding three stochastic rollouts against the original image via \textbf{Ultra SF Multimodal Adjudicator} lifts accuracy from stock $0.9189$ and solo $0.9324$ to \textbf{0.9595}, solving $71$ of $74$ structures for a $+4.06$\,pp gain over stock while attaining a perfect \textbf{1.0000 Panel Oracle} across all 120 images.
    \item \textbf{Cross-Scale Heterogeneous Fusion on MMLU-Pro Chemistry.} On all 1,132 out-of-distribution MMLU-Pro Chemistry problems, standalone \textsc{Vectaix C1 Ultra} beats stock at \textbf{0.8657} vs.\ $0.8587$ with fewer tokens and lower latency at $884.1$ vs.\ $902.8$ tokens and $1{,}034.4$\,s vs.\ $1{,}055.8$\,s. Three-member \textbf{Ultra SF Vote} reaches \textbf{0.8763}, solving $992$ items and beating stock by $+1.76$\,pp at exact McNemar $p = 5.52\times 10^{-3}$ with 34 wins to 14 losses. Combining three \textsc{Ultra} MoE rollouts with one dense \textsc{Pro} and one dense \textsc{C1} rollout in \textbf{Cross-Scale SF Fusion} reaches \textbf{0.8825}, solving $999$ of $1{,}132$ items---exceeding stock by \textbf{+2.38\,pp} at $p = 3.55\times 10^{-4}$ with 41 wins to 14 losses, exceeding \textsc{Ultra Solo} by $+1.68$\,pp at $p = 3.11\times 10^{-4}$, and establishing a \textbf{0.9408 Family Oracle} across $1{,}065$ problems.
    \item \textbf{Active-FLOP Efficiency and Four-Tier Gurobi 14.0.0 OOF Cascade.} Measuring active compute as $\text{Active B Params}\times\text{Tokens}/1000$ in Figure~\ref{fig:ultra_multimodal}D reveals a sharp sparse-MoE efficiency advantage: 3B-active \textsc{Ultra Solo} consumes $2.652$ active-FLOP units, which is \textbf{15.9\% cheaper} than dense 8.95B \textsc{Pro Solo} at $3.152$ units while gaining $+19.43$\,pp accuracy; three-member \textsc{Ultra SF Vote} consumes $8.874$ units, $26.1\%$ cheaper than the five-member dense committee at $12.007$ units while gaining $+13.43$\,pp. Extending our strictly causal five-fold OOF Gurobi~14.0.0 MILP router across all four tiers---\textsc{C1}, \textsc{Pro}, \textsc{Decision}, and \textsc{Ultra}---retains $94.54\%$ compact accuracy on the $16.2\%$ high-confidence agreement state \texttt{agree\_hi}, while escalating the hardest $30.2\%$ \texttt{disagree\_lo} state adds $+50.87$\,pp from $27.78\%$ to $78.65\%$. Overall, the causal four-tier cascade reaches $0.8631$ at $52.7\%$ cost, \textbf{0.8781} at $81.6\%$ cost at $p = 5.35\times 10^{-3}$ vs.\ stock, and \textbf{0.8816} at $94.8\%$ cost at $p = 5.35\times 10^{-4}$.
\end{itemize}

\begin{table}[t]
\centering
\caption{Head-to-head evaluation of \textsc{Vectaix C1 Ultra} and its mechanistic ablations against stock \texttt{Qwen4-35B-A3B} under identical single-GPU Blackwell \texttt{vLLM-Qwen4} serving. ChemVision-120 evaluates 120 unseen six-panel chemistry images including 74 \texttt{mol2d} stereochemistry items; MMLU-Pro Chemistry evaluates all 1,132 ten-option OOD problems. Two-sided exact McNemar $p$-values are measured against stock \texttt{Qwen4-35B-A3B}.}
\label{tab:ultra_benchmarks}
\footnotesize
\setlength{\tabcolsep}{3.5pt}
\begin{adjustbox}{max width=\linewidth}
\begin{tabular}{@{}lrrrrrr@{}}
\toprule
\textbf{Model / Fusion Recipe} & \textbf{ChemVision-120} & \textbf{mol2d, $n=74$} & \textbf{MMLU-Pro, $n=1{,}132$} & \textbf{MMLU 95\% CI} & \textbf{Mean Tok.} & \textbf{McNemar $p$} \\
\midrule
Ablation v1, string \texttt{<think>} & 0.8250 & 0.7297 & 0.7367 & --- & 293.3 & --- \\
Ablation v2, native \texttt{reasoning\_content} & 0.8417 & 0.7568 & 0.8472 & --- & 667.4 & --- \\
Stock \texttt{Qwen4-35B-A3B}, baseline & 0.9500 & 0.9189 & 0.8587 & $[0.8392, 0.8781]$ & 902.8 & --- \\
\midrule
\textbf{Vectaix C1 Ultra Solo}, WiSE-FT & \textbf{0.9583} & 0.9324 & \textbf{0.8657} & $[0.8463, 0.8852]$ & \textbf{884.1} & $0.358$ \\
\textbf{Ultra SF Multimodal Adjudicator} & \textbf{0.9583} & \textbf{0.9595} & 0.8648 & $[0.8454, 0.8834]$ & 2,958.0 & $0.401$ \\
\textbf{Ultra SF Vote}, 3-member & --- & --- & \textbf{0.8763} & $[0.8587, 0.8949]$ & 2,958.0 & $\mathbf{5.52\times 10^{-3}}$ \\
\textbf{Cross-Scale SF Fusion}, $3\times$Ultra+Pro+C1 & --- & --- & \textbf{0.8825} & $[0.8648, 0.9011]$ & --- & $\mathbf{3.55\times 10^{-4}}$ \\
\midrule
\textit{Ultra / Family Panel Oracle} & \textit{1.0000} & \textit{1.0000} & \textit{0.9002 / 0.9408} & --- & --- & --- \\
\bottomrule
\end{tabular}
\end{adjustbox}
\end{table}

\subsection{\textsc{Vectaix C1 Decision Pro}: Verifier Scaling, Multimodal Auditing, and Frontier Selective Risk}
\label{subsec:decision_pro_eval}

\begin{figure}[t]
    \centering
    \includegraphics[width=\textwidth]{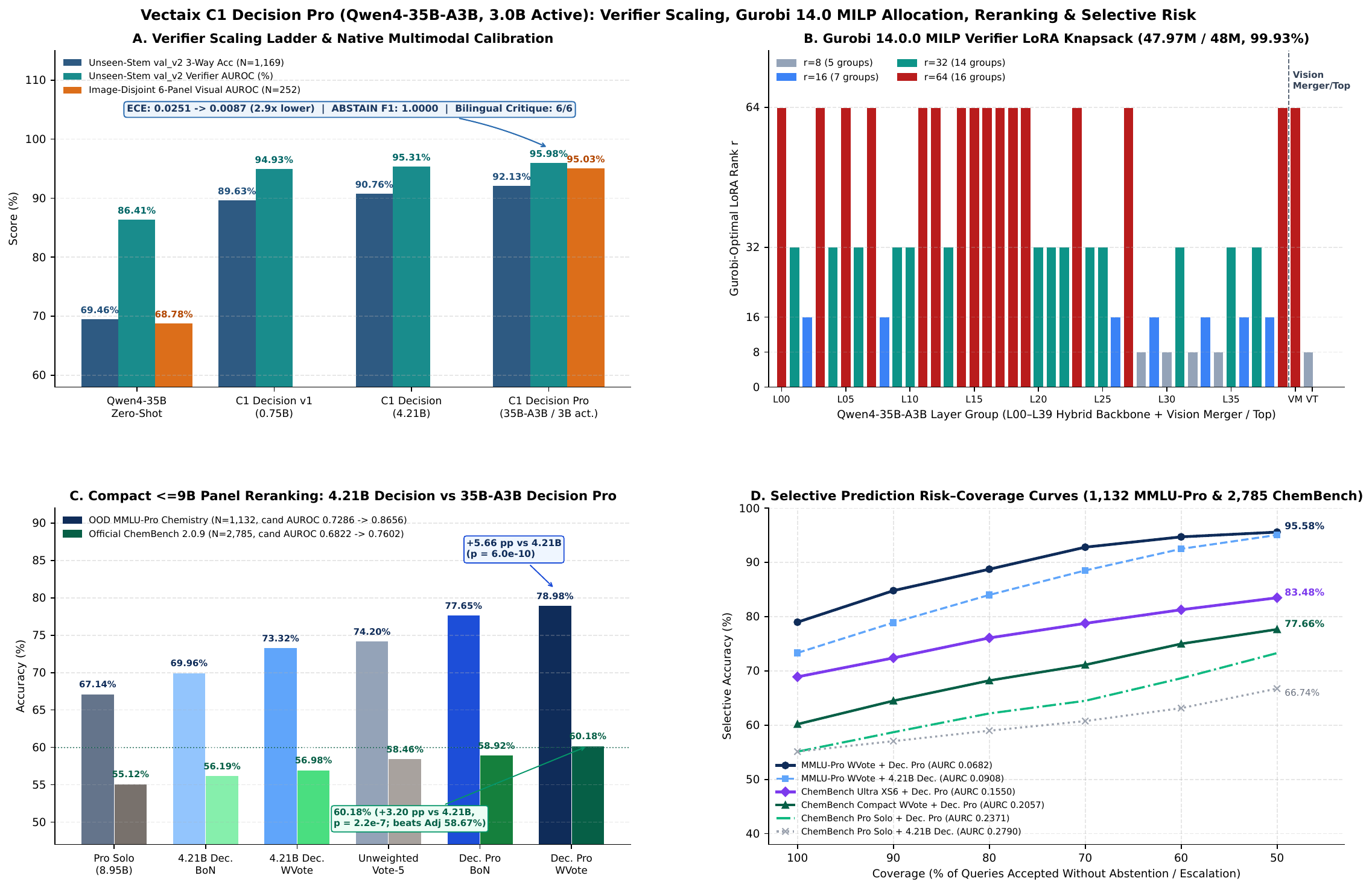}
    \caption{Verifier scaling, Gurobi~14.0.0 MILP parameter allocation, downstream reranking, and selective risk--coverage curves for 35B-A3B (3.0B-active) \textsc{Vectaix C1 Decision Pro}. Panel~A traces monotonic verifier scaling across unseen-stem \texttt{val\_v2} with $N=1{,}169$ alongside native six-panel visual verification on \texttt{val\_mm} with $N=252$ at $0.9503$ AUROC and $2.9\times$ lower ECE at $0.0087$. Panel~B displays Gurobi~14.0.0 heterogeneous LoRA rank assignment across all 42 \texttt{Qwen4-35B-A3B} module groups at $99.93\%$ budget utilization. Panel~C shows single-forward \textsc{Decision Pro} weighted voting surpassing both 4.21B \textsc{Decision} and unweighted Vote-5 to reach $78.98\%$ on OOD MMLU-Pro Chemistry at $p=6.04\times 10^{-10}$ and $60.18\%$ on full official \texttt{ChemBench 2.0.9} at $p=2.23\times 10^{-7}$. Panel~D compares risk--coverage trajectories from 100\% down to 50\% coverage across both benchmarks, reaching $95.58\%$ at 50\% OOD coverage with $\text{AURC}=0.0682$ and $83.48\%$ at 50\% frontier \texttt{ChemBench} coverage with $\text{AURC}=0.1550$.}
    \label{fig:decision_pro}
\end{figure}

To quantify the impact of scaling calibrated verification to the identical 35B-A3B (3.0B active) \texttt{Qwen4-35B-A3B} Hybrid-MoE architecture as \textsc{C1 Ultra}, Table~\ref{tab:decision_pro_eval} and Figure~\ref{fig:decision_pro} evaluate the final merged BF16 \textsc{Vectaix C1 Decision Pro} checkpoint across more than 40,000 candidate scorings spanning five independent suites:
\begin{itemize}
    \item \textbf{Matched Unseen-Stem and Multimodal Verification Scaling.} On the untouched 1,169-item unseen-stem \texttt{val\_v2} benchmark, \textsc{Decision Pro} lifts three-way accuracy from $69.46\%$ for zero-shot \texttt{Qwen4-35B-A3B}, $89.63\%$ for 0.75B \textsc{Decision v1}, and $90.76\%$ for 4.21B \textsc{Decision} to \textbf{92.13\%}, raises Macro-F1 to \textbf{0.9341} with \textbf{1.0000} \texttt{ABSTAIN} F1, and lifts verifier AUROC to \textbf{0.9598}, while cutting calibrated ECE by $2.9\times$ from $0.0251$ to \textbf{0.0087} at $T^*=1.1850$. On 300 unseen frontier long-CoT multi-format traces in \texttt{val\_frontier}, AUROC rises from $0.8141$ to \textbf{0.9635} at $\text{ECE}=0.0130$. On 252 image-disjoint six-panel visual verification items in \texttt{val\_mm}, three-way accuracy climbs from $62.30\%$ to \textbf{91.67\%} and visual AUROC jumps by $+0.2625$ from $0.6878$ to \textbf{0.9503} alongside $1.0000$ visual \texttt{ABSTAIN} F1. On the six bilingual EN/ZH Critique-Then-Decide diagnostics, \textsc{Decision Pro} scores \textbf{6/6} in both Mode~A and Mode~B, sharpening confidence on the Chinese Henderson--Hasselbalch sign-inversion case \texttt{zh\_reject\_sign\_error} from $P(\texttt{REJECT}) = 0.8632$ under 4.21B \textsc{Decision} to \textbf{0.9856} with an explicit logarithmic derivation. On 120 unseen ChemVision-120 images, \textsc{Ultra Solo} already sits at a $95.83\%$ accuracy ceiling across $115$ solved items with only 5 errors over truncated response previews, yielding $\text{AURC}=0.0416$ and $96.67\%$ accuracy at 50\% coverage; balanced visual discrimination is therefore measured cleanly by the 252-item image-disjoint \texttt{val\_mm} suite.
    \item \textbf{Eliminating Compact Verifier Domain Shift on Full \texttt{ChemBench} and OOD \texttt{MMLU-Pro}.} Across 5,660 compact candidate traces on all 1,132 items of external OOD MMLU-Pro Chemistry, \textsc{Decision Pro} raises candidate-level verifier AUROC by $+0.1370$ from $0.7286$ to \textbf{0.8656}. Single-forward Best-of-5 climbs by $+7.69$\,pp from $0.6996$ to \textbf{0.7765} at $p=8.28\times 10^{-13}$, and Weighted Voting surges to \textbf{0.7898}---exceeding 4.21B Decision by $+5.66$\,pp at $p=6.04\times 10^{-10}$, unweighted Vote-5 by $+4.78$\,pp at $p=6.42\times 10^{-10}$, and Pro Solo by $+11.84$\,pp at $p=1.01\times 10^{-25}$. On all 2,785 items of official \texttt{ChemBench 2.0.9} spanning 16,710 compact traces, where 4.21B \textsc{Decision} previously trailed unweighted Vote at $0.5698$ vs.\ $0.5846$ under \answertag{} and conceptual domain shift, \textsc{Decision Pro} elevates candidate AUROC by $+0.0780$ from $0.6822$ to \textbf{0.7602}. Best-of-5 rises by $+2.73$\,pp to \textbf{0.5892} at $p=6.64\times 10^{-5}$, and single-forward Weighted Voting crosses the 60\% barrier at \textbf{0.6018} across $1{,}676$ solved items, outperforming 4.21B WVote by $+3.20$\,pp at $p=2.23\times 10^{-7}$, unweighted Vote-5 by $+1.72$\,pp at $p=2.64\times 10^{-4}$, and the full compact LLM Adjudicator at $0.5867$ by $+1.51$\,pp at $p=0.0178$.
    \item \textbf{Frontier Selective Prediction and Gurobi~14.0.0 Cascade Shift.} Scoring 16,710 frontier \textsc{Ultra} cross-scale traces on full 2,785-item \texttt{ChemBench 2.0.9} lifts \textsc{Ultra Solo} from $0.6582$ to \textbf{0.6776} via 3-sample \textsc{Decision Pro} WVote at $p=4.94\times 10^{-6}$, to \textbf{0.6822} across the 5-member cross-scale committee without any LLM adjudicator at $p=1.91\times 10^{-7}$, and to \textbf{0.6890} across all 6 traces at $p=3.88\times 10^{-12}$, while setting a family-best frontier selective risk of $\text{AURC} = \mathbf{0.1550}$ with \textbf{76.08\%} accuracy at 80\%, \textbf{78.76\%} at 70\%, and \textbf{83.48\%} at 50\% coverage. On OOD MMLU-Pro Chemistry, \textsc{Decision Pro} reduces WVote AURC by $24.9\%$ from $0.0908$ to \textbf{0.0682}, reaching \textbf{95.58\%} accuracy at 50\% coverage. Across five-fold OOF Gurobi~14.0.0 four-tier cascades, replacing 4.21B gating with \textsc{Decision Pro} lifts OOD accuracy by $+4.33$\,pp at $B=1.5\times$ from $0.7332$ to $0.7765$ at $p=5.10\times 10^{-5}$, by $+3.09$\,pp at $B=2.0\times$ from $0.7924$ to $0.8233$ at $p=9.23\times 10^{-4}$, and by $+1.33$\,pp at $B=2.5\times$ from $0.8392$ to $0.8525$ at $p=1.49\times 10^{-3}$; on compact 2-tier \texttt{ChemBench} routing, it attains \textbf{0.6011} at $1.72\times$ compute, outperforming 4.21B-gated routing by $+2.16$\,pp at $p=4.65\times 10^{-4}$ while matching full $2.5\times$ WVote at $31\%$ lower compute.
\end{itemize}

\begin{table}[t]
\centering
\caption{Head-to-head evaluation of 35B-A3B (3.0B-active) \textsc{Vectaix C1 Decision Pro} at $T^*=1.1850$ against zero-shot \texttt{Qwen4-35B-A3B} and 4.21B \textsc{Vectaix C1 Decision} at $T^*=3.4327$ across held-out unseen-stem verification, image-disjoint multimodal auditing, full 1,132-item OOD MMLU-Pro Chemistry, and full 2,785-item official \texttt{ChemBench 2.0.9}. All $p$-values are exact two-sided McNemar tests against 4.21B \textsc{C1 Decision}, or against \textsc{Ultra Solo} on frontier cross-scale traces.}
\label{tab:decision_pro_eval}
\footnotesize
\setlength{\tabcolsep}{3.5pt}
\begin{adjustbox}{max width=\linewidth}
\begin{tabular}{@{}lrrrrl@{}}
\toprule
\textbf{Benchmark / Evaluation Metric} & \textbf{Qwen4-35B 0-Shot} & \textbf{4.21B Decision} & \textbf{Decision Pro, Ours} & \textbf{Gain vs.\ 4.21B} & \textbf{Significance / Notes} \\
\midrule
Unseen-Stem \texttt{val\_v2}, $N=1{,}169$, 3-Way Acc / AUROC & 69.46\% / 0.8641 & 90.76\% / 0.9531 & \textbf{92.13\% / 0.9598} & $+1.37$\,pp / $+0.0067$ & Macro-F1 \textbf{0.9341}; ABSTAIN \textbf{1.0000} \\
Unseen-Stem \texttt{val\_v2} Calibrated ECE $\downarrow$ & 0.0568 & 0.0251 & \textbf{0.0087} & \textbf{$-2.9\times$ error} & $T^*=1.1850$; Brier $0.1433 \to 0.1181$ \\
Frontier Multi-Format \texttt{val\_frontier}, $N=300$, AUROC & 0.8141 & --- & \textbf{0.9635} & $+0.1494$ vs.\ 0-shot & ECE \textbf{0.0130}; \texttt{[ANSWER]} + \texttt{\textbackslash boxed} \\
Image-Disjoint 6-Panel \texttt{val\_mm}, $N=252$, Acc / AUROC & 62.30\% / 0.6878 & Text-only & \textbf{91.67\% / 0.9503} & $+29.37$\,pp / $+0.2625$ & Visual ABSTAIN F1 \textbf{1.0000} \\
Bilingual EN/ZH Critique, Mode A / Mode B & --- & 6/6 / 6/6 & \textbf{6/6 / 6/6} & ZH sign $0.86 \to \mathbf{0.99}$ & Explicit Henderson--Hasselbalch audit \\
\midrule
MMLU-Pro Chem, $N=1{,}132$, Cand.\ AUROC & --- & 0.7286 & \textbf{0.8656} & \textbf{+0.1370} & 5,660 compact OOD traces \\
MMLU-Pro Chem Compact BoN / WVote Acc & --- & 69.96\% / 73.32\% & \textbf{77.65\% / 78.98\%} & \textbf{+7.69 / +5.66\,pp} & $p=8.28{\times}10^{-13}$ / $\mathbf{6.04{\times}10^{-10}}$ \\
MMLU-Pro Chem WVote AURC $\downarrow$ / 50\% Cov. & --- & 0.0908 / 95.05\% & \textbf{0.0682 / 95.58\%} & \textbf{$-24.9\%$ risk} & 80\% Cov.: $84.00\% \to \mathbf{88.74\%}$ \\
MMLU-Pro Chem Gurobi 4-Tier, $B=1.5\times$ / $2.0\times$ & --- & 73.32\% / 79.24\% & \textbf{77.65\% / 82.33\%} & \textbf{+4.33 / +3.09\,pp} & $p=5.10{\times}10^{-5}$ / $9.23{\times}10^{-4}$ \\
\midrule
ChemBench 2.0.9, $N=2{,}785$, Cand.\ AUROC & --- & 0.6822 & \textbf{0.7602} & \textbf{+0.0780} & 16,710 traces; cures \texttt{[ANSWER]} shift \\
ChemBench 2.0.9 Compact BoN / WVote Acc & --- & 56.19\% / 56.98\% & \textbf{58.92\% / 60.18\%} & \textbf{+2.73 / +3.20\,pp} & $p=6.64{\times}10^{-5}$ / $\mathbf{2.23{\times}10^{-7}}$ \\
ChemBench 2.0.9 Pro Solo / WVote AURC $\downarrow$ & --- & 0.2790, Pro & \textbf{0.2371 / 0.2057} & \textbf{$-15.0\%$ risk, Pro} & 50\% Cov.: $66.74\% \to \mathbf{77.66\%}$ \\
ChemBench 2.0.9 Ultra XS5 / XS6 + DP WVote & --- & --- & \textbf{68.22\% / 68.90\%} & $+2.40$ / $+3.08$\,pp vs.\ Ultra & $p=1.91{\times}10^{-7}$ / $\mathbf{3.88{\times}10^{-12}}$ \\
ChemBench 2.0.9 Frontier AURC $\downarrow$ / 50\% Cov. & --- & --- & \textbf{0.1550 / 83.48\%} & Family-best risk & 80\% Cov.: \textbf{76.08\%}; 70\%: \textbf{78.76\%} \\
\bottomrule
\end{tabular}
\end{adjustbox}
\end{table}

\subsection{Compact \texorpdfstring{$\le 9$B}{<=9B} Matched Evaluation on \texttt{inspect-chembench}}
\label{subsec:exp_chembench}

\begin{figure}[t]
    \centering
    \includegraphics[width=\linewidth]{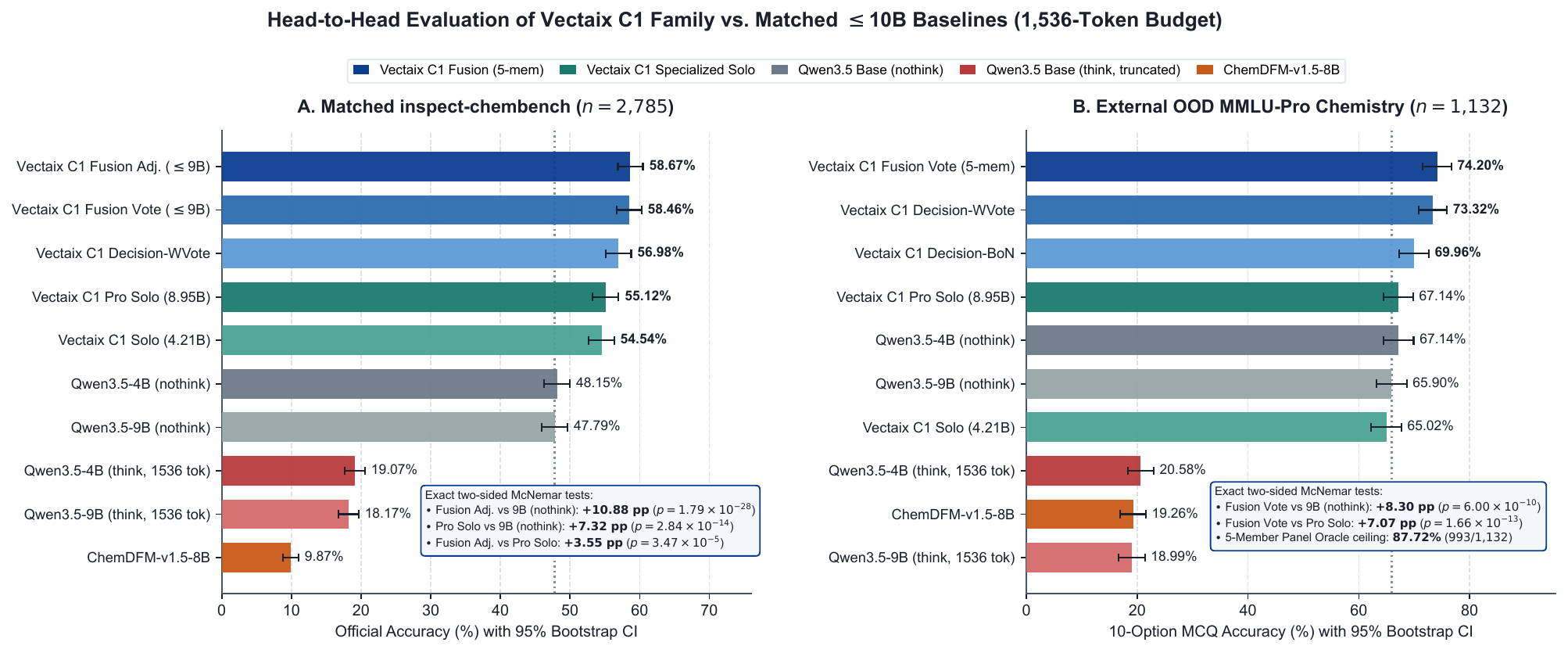}
    \caption{Head-to-head compact evaluation against matched $\le 10$B public baselines under an identical 1,536-token budget. Panel~A reports the full 2,785-item official \texttt{inspect-chembench} suite at revision \texttt{a36d91b7eb601253} with 0 failures, where Vectaix C1 Fusion Adjudicator reaches 0.5867, improving by $+10.88$\,pp over \texttt{Qwen3.5-9B nothink} at $p=1.79\times 10^{-28}$, alongside a 7-recipe Oracle of 0.7350. Panel~B reports external out-of-distribution \texttt{TIGER-Lab/MMLU-Pro Chemistry} across 1,132 ten-option problems, where Vectaix C1 Fusion Vote reaches 0.7420, beating Pro Solo by $+7.07$\,pp at $p=1.66\times 10^{-13}$ and \texttt{Qwen3.5-9B nothink} by $+8.30$\,pp at $p=6.00\times 10^{-10}$, with a 5-member panel Oracle of 0.8772. Error bars indicate 10,000-resample bootstrap 95\% confidence intervals.}
    \label{fig:baselines_main}
\end{figure}

For workstation and sub-10B deployments, Table~\ref{tab:chembench_2785} and Figure~\ref{fig:baselines_main}A present the complete 14-system matrix across all 2,785 items of \path{inspect-chembench} under a strict 1,536-token budget. Four-stage full-parameter specialization yields decisive single-model gains: 8.95B \textsc{Vectaix C1 Pro Solo} reaches \textbf{0.5512} across 1,535 solved items with 99.82\% \answertag{} compliance, beating \texttt{Qwen3.5-9B nothink} at $0.4779$ by $+7.32$\,pp at $p = 2.84 \times 10^{-14}$ and beating \texttt{Qwen3.5-9B think} at $0.1817$ by $+36.95$\,pp at $p = 5.46 \times 10^{-259}$. Likewise, 4.21B \textsc{Vectaix C1 Solo} reaches \textbf{0.5454}, beating \texttt{Qwen3.5-4B nothink} by $+6.39$\,pp at $p = 1.57 \times 10^{-10}$ and surpassing even the unmodified 9B base model with less than half as many parameters.

All four ScreamingFace Fusion recipes over the cached five-member committee of $3\times\text{Pro} + 2\times\text{C1}$ compound these solo gains. \textsc{Fusion Vote} attains $0.5846$ with 100.00\% tag compliance, while \textbf{\textsc{Vectaix C1 Fusion Adjudicator}}---combining Decision Top-3 filtering with Pro first-principles synthesis---reaches \textbf{0.5867} across 1,634 solved items, outperforming \texttt{Qwen3.5-9B nothink} by $+10.88$\,pp at $p = 1.79 \times 10^{-28}$, \textsc{Pro Solo} by $+3.55$\,pp at $p = 3.47 \times 10^{-5}$, and \texttt{ChemDFM-v1.5-8B} at $0.0987$ by $+48.80$\,pp at $p < 10^{-300}$. Across all seven compact Vectaix recipes, the Oracle upper bound already reaches $0.7350$ across 2,047 solved items.

\begin{table}[t]
\centering
\caption{Matched full 2,785-case official \texttt{inspect-chembench} evaluation at revision \texttt{a36d91b7eb601253} under a 1,536-token budget and deterministic \answertag{} scoring. All 14 models and recipes completed with 0 execution failures. Confidence intervals use 10,000 bootstrap resamples, and $p$-values are exact two-sided McNemar tests.}
\label{tab:chembench_2785}
\footnotesize
\setlength{\tabcolsep}{3.6pt}
\begin{adjustbox}{max width=\linewidth}
\begin{tabular}{@{}lrrrrl@{}}
\toprule
\textbf{Model / Recipe} & \textbf{Score $\uparrow$} & \textbf{Solved} & \textbf{95\% CI} & \textbf{\answertag{}} & \textbf{Paired McNemar Comparison / Notes} \\
\midrule
\multicolumn{6}{@{}l}{\textit{Panel A: Vectaix C1 compact local models and heterogeneous Fusion recipes}} \\
\midrule
\textbf{Vectaix C1 Fusion Decision-Pro WVote} & \textbf{0.6018} & \textbf{1,676} & $[0.5835, 0.6194]$ & \textbf{100.00\%} & $+3.20$\,pp vs.\ 4B-WVote, $p=2.23{\times}10^{-7}$; $+1.51$\,pp vs.\ Adj \\
\textbf{Vectaix C1 Fusion Decision-Pro BoN} & \textbf{0.5892} & \textbf{1,641} & $[0.5706, 0.6072]$ & 99.68\% & $+2.73$\,pp vs.\ 4B-BoN, $p=6.64{\times}10^{-5}$; single-fwd rerank \\
\textbf{Vectaix C1 Fusion Adjudicator} & \textbf{0.5867} & \textbf{1,634} & $[0.5688, 0.6047]$ & 99.57\% & $+10.88$\,pp vs.\ 9B-nt, $p=1.79{\times}10^{-28}$; $+3.55$\,pp vs.\ Pro \\
\textbf{Vectaix C1 Fusion Vote} & \textbf{0.5846} & \textbf{1,628} & $[0.5666, 0.6025]$ & \textbf{100.00\%} & $+10.66$\,pp vs.\ 9B-nt, $p=6.80{\times}10^{-29}$; $+3.34$\,pp vs.\ Pro \\
Vectaix C1 Fusion Decision-WVote & 0.5698 & 1,587 & $[0.5515, 0.5878]$ & \textbf{100.00\%} & $+1.87$\,pp vs.\ Pro Solo, $p=3.20{\times}10^{-2}$ \\
Vectaix C1 Fusion Decision-BoN & 0.5619 & 1,565 & $[0.5436, 0.5799]$ & 98.78\% & $+1.08$\,pp vs.\ Pro Solo, $p=0.253$ \\
\textbf{Vectaix C1 Pro Solo}, 8.95B & \textbf{0.5512} & \textbf{1,535} & $[0.5325, 0.5698]$ & 99.82\% & $+7.32$\,pp vs.\ 9B-nt, $p=2.84{\times}10^{-14}$; $+45.24$\,pp vs.\ ChemDFM \\
\textbf{Vectaix C1 Solo}, 4.21B & \textbf{0.5454} & \textbf{1,519} & $[0.5268, 0.5634]$ & 96.77\% & $+6.39$\,pp vs.\ 4B-nt, $p=1.57{\times}10^{-10}$; $-0.57$\,pp vs.\ Pro \\
Vectaix C1 Lite Solo, 0.75B & 0.0144 & 40 & $[0.0101, 0.0187]$ & 3.55\% & 92.1\% \texttt{\textbackslash boxed\{\}} lock-in; see Section~\ref{subsec:qtype_sub1b} \\
\midrule
\multicolumn{6}{@{}l}{\textit{Panel B: Matched public $\le 10$B baselines}} \\
\midrule
\texttt{Qwen3.5-4B nothink}~\cite{qwen2026qwen35} & 0.4815 & 1,341 & $[0.4628, 0.4998]$ & 71.60\% & Unmodified 4B base control \\
\texttt{Qwen3.5-9B nothink}~\cite{qwen2026qwen35} & 0.4779 & 1,331 & $[0.4596, 0.4966]$ & 68.11\% & Unmodified 9B base control \\
\texttt{Qwen3.5-4B think}, 1,536 tok & 0.1907 & 531 & $[0.1763, 0.2054]$ & 24.20\% & $-35.48$\,pp vs.\ C1 Solo, $p=1.39{\times}10^{-239}$; truncation \\
\texttt{Qwen3.5-9B think}, 1,536 tok & 0.1817 & 506 & $[0.1677, 0.1964]$ & 29.05\% & $-36.95$\,pp vs.\ Pro Solo, $p=5.46{\times}10^{-259}$; truncation \\
\texttt{ChemDFM-v1.5-8B}~\cite{zhao2024chemdfm} & 0.0987 & 275 & $[0.0880, 0.1102]$ & 97.77\% & Bare-letter guesses; 2,288 items lack CoT derivation \\
\midrule
\multicolumn{6}{@{}l}{\textit{Panel C: Compact Oracle upper bounds}} \\
\midrule
\textit{Oracle, Pro $\cup$ C1 Solo} & \textit{0.6765} & \textit{1,884} & --- & --- & \textit{365 Pro-unique and 349 C1-unique solved items} \\
\textit{Oracle, all 7 compact recipes} & \textit{0.7350} & \textit{2,047} & --- & --- & \textit{Exceeds public \texttt{Claude Opus 4.7} at 0.709} \\
\bottomrule
\end{tabular}
\end{adjustbox}
\end{table}

\subsection{Compact External OOD \texttt{MMLU-Pro Chemistry} and Frozen Bilingual Suite}
\label{subsec:exp_mmlupro}

Table~\ref{tab:mmlupro_1132} and Figure~\ref{fig:baselines_main}B test compact out-of-distribution generalization across all 1,132 ten-option problems of \path{TIGER-Lab/MMLU-Pro Chemistry}. Compact \textbf{Vectaix C1 Fusion Vote} reaches \textbf{0.7420} across 840 solved items, beating Pro Solo at $0.6714$ by $+7.07$\,pp at $p = 1.66 \times 10^{-13}$, \texttt{Qwen3.5-9B nothink} at $0.6590$ by $+8.30$\,pp at $p = 6.00 \times 10^{-10}$, \path{ChemDFM-v1.5-8B} by $+54.95$\,pp at $p = 6.13 \times 10^{-147}$, and \texttt{Qwen3.5-9B think} by $+55.21$\,pp at $p = 8.28 \times 10^{-156}$, with a five-member Panel Oracle of $0.8772$. Transparently, single-pass OOD accuracy for compact solo models stays statistically tied with verbose base \texttt{nothink} controls---$0.6502$ vs.\ $0.6714$ at 4B with $p=0.169$, and $0.6714$ vs.\ $0.6590$ at 9B with $p=0.431$---yet Vectaix C1 achieves those single-pass scores in $3.3\times$ to $3.5\times$ fewer tokens, enabling the entire five-member committee to fit inside $1.47\times$ a single base 9B call while delivering $+8.30$\,pp OOD gain.

\begin{table}[t]
\centering
\caption{Compact external out-of-distribution \texttt{TIGER-Lab/MMLU-Pro Chemistry} evaluation across $N=1{,}132$ ten-option problems under a matched 1,536-token budget in BF16 inference. Mean token counts for Fusion recipes sum all 5 panel trajectories to $1{,}687.7 \approx 1{,}688$ tokens, or $1.47\times$ a single \texttt{Qwen3.5-9B nothink} call; ``+V'' denotes an additional single-forward verifier pass.}
\label{tab:mmlupro_1132}
\footnotesize
\setlength{\tabcolsep}{3.2pt}
\begin{adjustbox}{max width=\linewidth}
\begin{tabular}{@{}lrrrrrl@{}}
\toprule
\textbf{Model / Recipe} & \textbf{Acc $\uparrow$} & \textbf{Solved} & \textbf{95\% CI} & \textbf{Tok} & \textbf{Trunc.} & \textbf{Exact Two-Sided McNemar / Notes} \\
\midrule
\multicolumn{7}{@{}l}{\textit{Panel A: Vectaix C1 compact local models and heterogeneous Fusion recipes}} \\
\midrule
\textbf{Vectaix C1 Decision-Pro WVote} & \textbf{0.7898} & \textbf{894} & $[0.7659, 0.8127]$ & 1,688+VP & 0.11\% & $+5.66$\,pp vs.\ 4B-WVote, $p=6.04{\times}10^{-10}$; $+11.84$\,pp vs.\ Pro \\
\textbf{Vectaix C1 Decision-Pro BoN} & \textbf{0.7765} & \textbf{879} & $[0.7518, 0.8004]$ & 1,688+VP & 0.11\% & $+7.69$\,pp vs.\ 4B-BoN, $p=8.28{\times}10^{-13}$ \\
\textbf{Vectaix C1 Fusion Vote} & \textbf{0.7420} & \textbf{840} & $[0.7155, 0.7668]$ & 1,688 & 0.11\% & $+7.07$\,pp vs.\ Pro, $p=1.66{\times}10^{-13}$; $+8.30$\,pp vs.\ 9B-nt \\
\textbf{Vectaix C1 Decision-WVote} & \textbf{0.7332} & \textbf{830} & $[0.7076, 0.7588]$ & 1,688+V & 0.11\% & $+6.18$\,pp vs.\ Pro Solo, $p=4.81{\times}10^{-7}$ \\
Vectaix C1 Decision-BoN & 0.6996 & 792 & $[0.6731, 0.7261]$ & 1,688+V & 0.11\% & $+2.83$\,pp vs.\ Pro Solo \\
\textbf{Vectaix C1 Pro Solo}, 8.95B & 0.6714 & 760 & $[0.6449, 0.6979]$ & \textbf{352.1} & \textbf{0.35\%} & $+1.24$\,pp vs.\ 9B-nt, $p=0.431$; $3.3\times$ fewer tok \\
\textbf{Vectaix C1 Solo}, 4.21B & 0.6502 & 736 & $[0.6219, 0.6767]$ & \textbf{324.1} & \textbf{0.09\%} & $-2.12$\,pp vs.\ 4B-nt, $p=0.169$; $3.5\times$ fewer tok \\
\midrule
\multicolumn{7}{@{}l}{\textit{Panel B: Matched public $\le 10$B baselines}} \\
\midrule
\texttt{Qwen3.5-4B nothink} & 0.6714 & 760 & $[0.6440, 0.6988]$ & 1,124.9 & 34.19\% & Base 4B: 95.0\% untruncated, 13.4\% truncated \\
\texttt{Qwen3.5-9B nothink} & 0.6590 & 746 & $[0.6316, 0.6864]$ & 1,151.2 & 36.40\% & Base 9B: 96.1\% untruncated, 13.1\% truncated \\
\texttt{Qwen3.5-4B think} & 0.2058 & 233 & $[0.1829, 0.2297]$ & 1,526.4 & 96.82\% & $-44.43$\,pp vs.\ C1 Solo, $p=2.18{\times}10^{-110}$ \\
\texttt{ChemDFM-v1.5-8B} & 0.1926 & 218 & $[0.1696, 0.2155]$ & 15.7 & 0.09\% & $-54.95$\,pp vs.\ Vote, $p=6.13{\times}10^{-147}$ \\
\texttt{Qwen3.5-9B think} & 0.1899 & 215 & $[0.1670, 0.2138]$ & 1,530.6 & 98.41\% & $-55.21$\,pp vs.\ Vote, $p=8.28{\times}10^{-156}$ \\
\midrule
\multicolumn{7}{@{}l}{\textit{Panel C: Compact panel oracle upper bound}} \\
\midrule
\textit{5-Member Panel Oracle} & \textit{0.8772} & \textit{993} & $[0.8578, 0.8958]$ & --- & --- & \textit{High-density OOD chemical reasoning capacity} \\
\bottomrule
\end{tabular}
\end{adjustbox}
\end{table}

\paragraph{Frozen $\le 10$B Bilingual Chemistry, Anti-Forgetting, and From-Scratch Control}
\label{subsec:exp_frozen}
Complete head-to-head results against \path{ChemDFM-v1.5-8B}, \path{DeepSeek-R1-Distill-Qwen-7B}, \path{Qwen3-8B}~\cite{qwen2025qwen3}, and \path{Qwen3.5-9B}---alongside the 0.75B--8.95B specialization ladder and our 1.01B from-scratch \textsc{C1 Exp} control---are archived in Tables~\ref{tab:frozen_rivals} and~\ref{tab:scaling_control} in Appendix~\ref{app:extended_eval}. Three takeaways summarize this frozen suite. First, \textsc{Vectaix C1 Pro} lowers held-out chemistry language-modeling loss to \textbf{0.6233}\,\texttt{bits/byte}---reaching $0.5597$ after Stage-1 CPT versus $0.7763$--$1.1818$ for peers---while retaining \textbf{94.45\%} on ARC-Challenge, within $0.69$\,pp of the unmodified 9B backbone. Second, on analytical and bilingual generative reasoning, \textsc{Pro} solves \textbf{30.8\%} or 24 of 78 items on ChemBench Analytical Generation---$3\times$ to $8\times$ all public $\le 10$B peers, driven by $9/11$ on XRD crystallography and $11/17$ on molecular structure elucidation---alongside \textbf{98.5\%} strict accuracy on \texttt{quant\_130} rising to \textbf{100.0\%} with \textsc{C1 Decision}, $66.0\%$--$69.0\%$ on MMLU College Chemistry CoT, and $87.3\%$--$90.5\%$ on C-Eval Chemistry CoT. Third, under identical chemistry data, the smaller 0.75B \textsc{C1 Lite} outperforms 1.01B 5.244B-token from-scratch \textsc{C1 Exp} by $+28.97$\,pp on ChemBench-SC, $+31.0$\,pp on MMLU College CoT, and $+90.0$\,pp on \texttt{quant\_130}, quantifying the steep compute-efficiency advantage of specializing modern open backbones over sub-10B from-scratch pretraining.

\section{Mechanistic Discoveries, Token-Budget Law, and Gurobi Cascade}
\label{sec:ablations}

Section~\ref{sec:experiments} reported headline accuracy across official \texttt{ChemBench 2.0.9}, ChemVision-120, and MMLU-Pro Chemistry; here we isolate the five underlying mechanisms driving Vectaix C1: native reasoning-field encoding and Modality-Decoupled WiSE-FT for multimodal MoE specialization in Section~\ref{subsec:ultra_mechanistic}; token-budget compression as a test-time compute multiplier in Section~\ref{subsec:token_budget}; the Cross-Benchmark Agreement Law and exact Gurobi~14.0.0 MILP Pareto frontiers in Section~\ref{subsec:agreement_milp}; full-scale selective abstention in Section~\ref{subsec:selective}; and open-numeric verifier specialization alongside the sub-1B format-migration boundary in Section~\ref{subsec:qtype_sub1b}.

\subsection{Native Reasoning Encoding and Modality-Decoupled WiSE-FT}
\label{subsec:ultra_mechanistic}

Controlled end-to-end ablations of \textsc{Vectaix C1 Ultra} under identical Blackwell \texttt{vLLM-Qwen4} serving isolate two structural mechanisms governing frontier multimodal MoE specialization, summarized in Table~\ref{tab:ultra_benchmarks} and Figure~\ref{fig:ultra_multimodal}A:
\begin{enumerate}
    \item \textbf{Native \texttt{reasoning\_content} Supervision Prevents Chain Collapse.} In our initial \textsc{Ultra v1} ablation, serializing chains of thought as raw string tags inside the assistant \texttt{content} field caused Qwen4's native chat template to emit an empty trainable thinking block on every sample, collapsing mean reasoning length on MMLU-Pro Chemistry to $293.3$ tokens and degrading accuracy to $0.7367$. Switching to native \texttt{reasoning\_content} fields paired with Gurobi-packed long derivations and heterogeneous rank allocation in \textsc{Ultra v2} restored $667.4$-token structured derivations and recovered \textbf{+11.05 percentage points} on MMLU-Pro Chemistry to $0.8472$, while lifting ChemVision-120 from $0.8250$ to $0.8417$.
    \item \textbf{Modality-Decoupled WiSE-FT Preserves Sub-Pixel Stereochemical Geometry.} Even after restoring native reasoning encoding, full-strength adapter merging at $\lambda=1.0$ still slightly degraded fine-grained wedge--dash pixel perception on 2D stereocenters relative to the pretrained vision encoder, capping \textsc{Ultra v2} at $0.8417$ on ChemVision-120 and $0.8472$ on MMLU-Pro Chemistry. Motivated by robust weight-space interpolation~\cite{wortsman2022wiseft} and Gurobi's autonomous assignment of minimal rank $r=8$ to \texttt{vision\_top} in Figure~\ref{fig:ultra_multimodal}B, \textbf{Modality-Decoupled WiSE-FT} merges language-backbone adapters at $\lambda_{\text{lang}} = 0.35$ while strictly keeping pretrained vision weights at $\lambda_{\text{vis}} = 0.0$ across all 22 lossless BF16 shards. This decoupling yields simultaneous wins on both benchmarks: ChemVision-120 jumps by \textbf{+11.66\,pp} from $0.8417$ to \textbf{0.9583}, and MMLU-Pro Chemistry rises by \textbf{+1.85\,pp} from $0.8472$ to \textbf{0.8657}---surpassing stock \texttt{Qwen4-35B-A3B} solo on both suites with lower token count and latency.
\end{enumerate}

\subsection{Token-Budget Truncation Collapse and Test-Time Compute Multiplication}
\label{subsec:token_budget}

\begin{figure}[t]
    \centering
    \includegraphics[width=\linewidth]{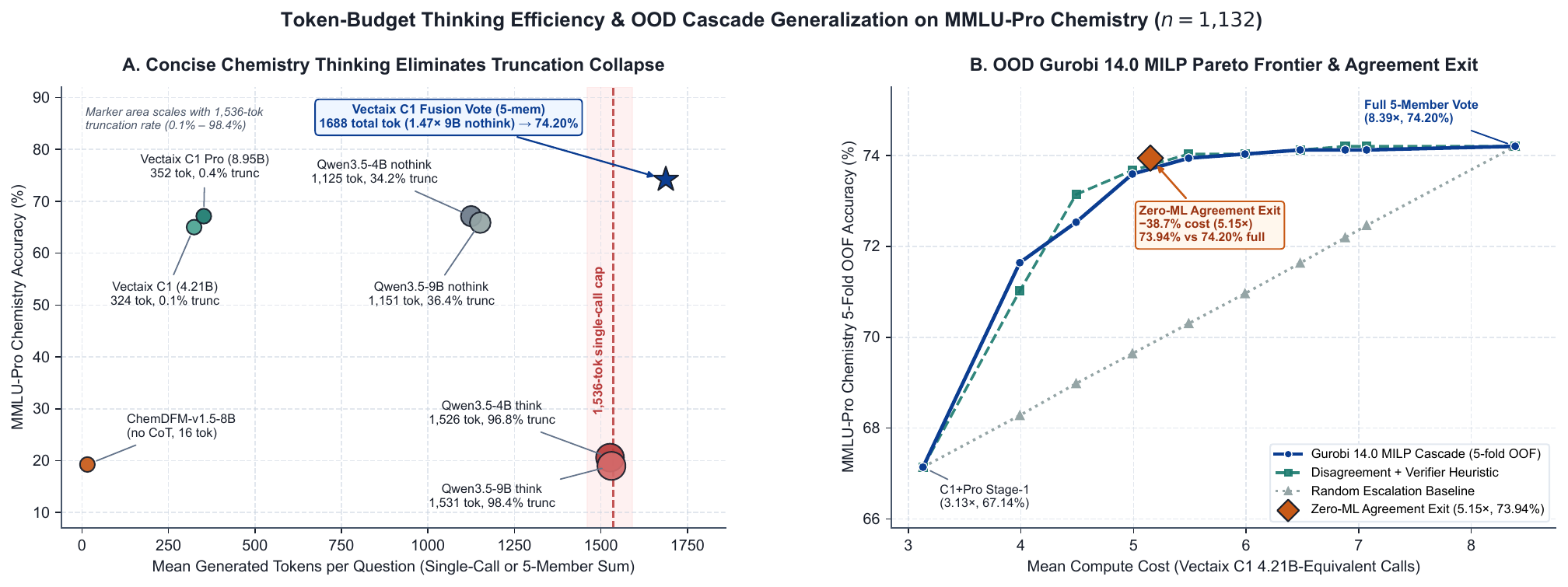}
    \caption{Mechanistic evidence of token-budget truncation collapse and OOD cascade generalization on \texttt{MMLU-Pro Chemistry} across $N=1{,}132$ items. Panel~A plots mean generated tokens against accuracy and the 1,536-token truncation rate: base thinking models truncate 96.8\%--98.4\% of items and collapse to roughly 0.19--0.21, whereas Vectaix C1 averages 324--352 tokens with under 0.4\% truncation, allowing a 5-member Fusion panel at 1,688 combined tokens to fit within $1.47\times$ a single \texttt{Qwen3.5-9B nothink} call. Panel~B plots the 5-fold OOF Gurobi 14.0.0 MILP Pareto frontier alongside the zero-training Agreement Exit at $5.15\times$ cost, achieving a $-38.7\%$ compute reduction at 0.7394 accuracy.}
    \label{fig:token_budget}
\end{figure}

Per-item token diagnostics across all 1,132 items of \texttt{MMLU-Pro Chemistry}, plotted in Figure~\ref{fig:token_budget}A, explain why unmodified compact thinking models collapse to 0.18--0.21 under a 1,536-token cap while Vectaix C1 reaches 0.55--0.67 solo and 0.59--0.74 under compact Fusion:
\begin{enumerate}
    \item \textbf{Verbosity-induced truncation in base thinking models.} Unmodified \texttt{Qwen3.5-4B think} and \texttt{Qwen3.5-9B think} average 1,526.4 and 1,530.6 tokens with medians of 1,536.0, hitting the ceiling on 96.82\% and 98.41\% of items before closing \closethinktag{}. On the tiny untruncated subsets of 36 and 18 items, accuracy is 97.22\% and 100.0\%, collapsing to 18.07\% and 17.68\% once truncated. Even base \texttt{nothink} models average 1,124.9--1,151.2 tokens and truncate 34.19\%--36.40\% of items, where accuracy plunges from 95.0\%--96.1\% untruncated to 13.1\%--13.4\% truncated.
    \item \textbf{Under-thinking collapse in bare-guess specialists.} At the opposite extreme, \path{ChemDFM-v1.5-8B}~\cite{zhao2024chemdfm} averages 15.7 tokens on MMLU-Pro Chemistry with 99.56\% tag compliance, emitting bare option guesses without intermediate algebra for 0.1926 accuracy; on \path{inspect-chembench}, 2,288 of 2,785 outputs lack derivation, yielding 0.0987.
    \item \textbf{Concise chemistry reasoning as a test-time compute multiplier.} Four-stage specialization teaches 4.21B \textsc{C1} and 8.95B \textsc{Pro} to complete multi-step derivations in 324.1 and 352.1 mean tokens, achieving $4.3\times$--$4.7\times$ compression over base thinking models and $3.3\times$--$3.5\times$ over base \texttt{nothink} with only 0.09\%--0.35\% truncation. Consequently, the entire five-member compact committee sums to 1,687.7 tokens---only $1.47\times$ a single verbose base 9B call---yet outperforms it by $+8.30$\,pp at $p = 6.00 \times 10^{-10}$ on OOD MMLU-Pro Chemistry and by $+10.66$\,pp at $p = 6.80 \times 10^{-29}$ on \texttt{inspect-chembench}. Under fixed latency ceilings, domain reasoning compression converts wasted single-pass verbosity into parallel multi-model exploration~\cite{snell2024testtime,wang2023selfconsistency}.
\end{enumerate}

\subsection{Cross-Benchmark Agreement Law and Gurobi 14.0.0 MILP Pareto Frontier}
\label{subsec:agreement_milp}

Stratifying every query by whether greedy 4.21B \textsc{C1} and 8.95B \textsc{Pro} produce the same normalized answer reveals a reproducible \emph{Cross-Benchmark Agreement Law}, tabulated across all operating points in Table~\ref{tab:gurobi_pareto} in Appendix~\ref{app:extended_eval}:
\begin{itemize}
    \item On 2,785-item \texttt{inspect-chembench}, \textsc{C1} and \textsc{Pro} agree on 55.76\% or 1,553 items at 70.64\% accuracy, where escalating to full Adjudicator yields 69.99\% with zero benefit. On the 44.24\% disagreement items, Pro Solo drops to 35.55\% whereas Fusion Adjudicator jumps by $+8.85$\,pp to 44.40\%.
    \item On 1,132-item OOD \texttt{MMLU-Pro Chemistry}, they agree on 61.66\% or 698 items at 88.40\% accuracy, whereas on the 38.34\% disagreement items, Pro Solo falls to 32.95\% and five-member Fusion Vote surges by $+17.74$\,pp to 50.69\% at exact McNemar $p = 7.41 \times 10^{-13}$. The parameter-free disagreement exit rule in Eq.~\eqref{eq:agreement_exit} therefore slashes OOD compact Fusion compute by $-38.7\%$, from $8.39\times$ down to $5.15\times$, while retaining $0.7394$ accuracy within $0.27$\,pp of unconstrained Fusion.
\end{itemize}

\begin{figure}[t]
    \centering
    \includegraphics[width=\linewidth]{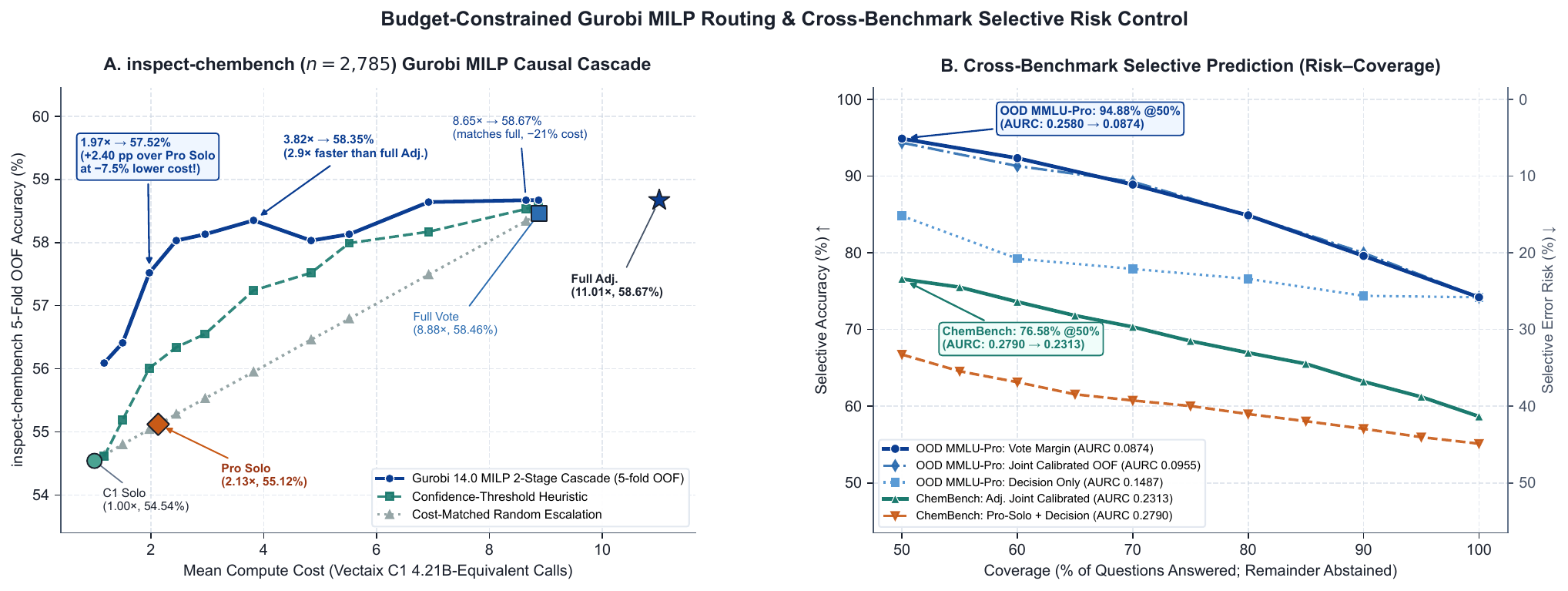}
    \caption{Exact Gurobi 14.0.0 MILP causal Pareto frontier and cross-benchmark selective prediction. Panel~A plots the strict 5-fold OOF accuracy--compute frontier on \texttt{inspect-chembench} across $N=2{,}785$ items: the Gurobi 2-stage causal MILP outperforms confidence-threshold heuristics and matched-cost random escalation at every budget, reaching 0.5752 at $1.97\times$ C1, cheaper than standalone Pro-9B, and 0.5835 at $3.82\times$, which is $2.9\times$ cheaper than full Adjudicator. Panel~B shows full-scale selective prediction risk--coverage curves across \texttt{inspect-chembench}, lowering AURC from 0.2790 to 0.2313 with 76.58\% accuracy at 50\% coverage, and external OOD \texttt{MMLU-Pro Chemistry}, lowering AURC from 0.2580 to 0.0874 with 94.88\% accuracy at 50\% coverage.}
    \label{fig:pareto_selective}
\end{figure}

Figure~\ref{fig:pareto_selective}A plots the strict five-fold out-of-fold accuracy--compute Pareto frontier of the linearized causal MILP in Eqs.~\eqref{eq:milp_obj}--\eqref{eq:milp_binary}. On \texttt{inspect-chembench}, at realized cost $1.97\times$ C1---7.5\% cheaper than standalone Pro-9B at $2.13\times$---Gurobi attains \textbf{0.5752}, outperforming Pro Solo by $+2.40$\,pp, single-threshold confidence routing at $0.5601$ by $+1.51$\,pp, and random escalation at $0.5504$ by $+2.48$\,pp. At $3.82\times$, Gurobi reaches \textbf{0.5835}, delivering a $2.9\times$ speedup over full Adjudicator at $11.01\times$, and at $8.65\times$ it matches full Adjudicator at $0.5867$ while saving $21.4\%$ compute. On OOD MMLU-Pro Chemistry in Figure~\ref{fig:token_budget}B, Gurobi reaches $0.7164$ at $3.99\times$ for a $52.4\%$ compute reduction and $0.7403$ at $5.99\times$ within $0.17$\,pp of full Vote. Transparently, an unconstrained full-budget Gurobi meta-selector trained after all five members already finish reaches $0.5889$ vs.\ $0.5867$ for static Adjudicator, an unremarkable $+0.22$\,pp difference at exact McNemar $p = 0.634$; Gurobi's rigorous contribution thus lies in budget-constrained causal routing and selective abstention rather than unconstrained post-hoc reranking.

\subsection{Full-Scale Cross-Benchmark Selective Prediction}
\label{subsec:selective}

High-stakes chemistry workflows favor calibrated abstention over silent hallucination~\cite{geifman2017selective}. Panel~B of Figure~\ref{fig:pareto_selective} evaluates Area Under the Risk--Coverage Curve, denoted AURC where lower is better:
\begin{itemize}
    \item \textbf{\texttt{inspect-chembench} across $N=2{,}785$ items.} Scoring Pro Solo with single-forward 4.21B C1 Decision yields $\text{AURC} = 0.2790$ and $66.74\%$ accuracy at 50\% coverage, improving to $\text{AURC} = 0.2313$ and $76.58\%$ at 50\% coverage when paired with Fusion Adjudicator consensus. Upgrading the verifier to 35B-A3B (3.0B-active) \textsc{Vectaix C1 Decision Pro} cuts Pro Solo risk directly by $-15.0\%$ to $\text{AURC} = 0.2371$ with $73.28\%$ at 50\% coverage, lowers compact weighted-vote risk to $\text{AURC} = \mathbf{0.2057}$ with $77.66\%$ at 50\% coverage, and drives frontier \textsc{Ultra Cross-Scale} selective risk down to $\text{AURC} = \mathbf{0.1550}$ in Figure~\ref{fig:decision_pro}D---delivering $72.39\%$ at 90\%, $76.08\%$ at 80\%, $78.76\%$ at 70\%, $81.27\%$ at 60\%, and \textbf{83.48\%} at 50\% coverage.
    \item \textbf{External OOD \texttt{MMLU-Pro Chemistry} across $N=1{,}132$ items.} Relative to full-coverage risk $0.2580$, 4.21B Decision-only gating lowers AURC to $0.1487$ and panel vote-margin gating reaches $0.0874$ with $94.88\%$ at 50\% coverage. With \textsc{Vectaix C1 Decision Pro}, single-model Pro Solo gating improves to $\text{AURC}=0.1265$, $\text{AUROC}=0.8541$, and $89.75\%$ accuracy at 50\% coverage, while joint weighted-vote gating reaches $\text{AURC} = \mathbf{0.0682}$---delivering $88.74\%$ at 80\%, $92.80\%$ at 70\%, $94.70\%$ at 60\%, and \textbf{95.58\%} accuracy at 50\% coverage. On our 163-item bilingual MMLU and C-Eval MCQ suite, single-forward Decision gating similarly lifts Pro from $77.3\%$ to \textbf{90.8\%} at 60\% coverage.
\end{itemize}

\subsection{Question-Type Stratification and the Sub-1B Format-Migration Boundary}
\label{subsec:qtype_sub1b}

Stratifying \texttt{inspect-chembench} into its 2,542 multiple-choice items versus 243 open-ended numeric items---plotted alongside the cross-scale progression in Figure~\ref{fig:scaling_qtype} in Appendix~\ref{app:extended_eval}---resolves why 4.21B Decision-BoN trailed unweighted Vote on the aggregate yet excelled on calculation-heavy tasks, and why scaling to \textsc{Decision Pro} overcomes that gap. On discrete MCQs, 4.21B \textsc{Decision-WVote} scored $56.25\%$ behind unweighted Vote at $58.06\%$, whereas multi-format \textsc{Vectaix C1 Decision Pro} lifts discrete MCQ accuracy to \textbf{59.64\%} and overall compact accuracy to \textbf{60.18\%} at $p=2.64\times 10^{-4}$ vs.\ Vote-5. On the 243 open-ended numeric items, where rounding and unit conversions fragment string voting, Pro Solo stands at $55.14\%$ and Fusion Vote at $62.55\%$, whereas 4.21B \textsc{Decision-BoN} reaches $65.84\%$, \textsc{Decision Pro BoN} reaches \textbf{66.67\%}, and \textbf{\textsc{Fusion Adjudicator}} peaks at \textbf{69.14\%}---a $+13.99$\,pp leap over Pro Solo at exact McNemar $p = 2.04 \times 10^{-6}$ against a $78.19\%$ Oracle.

Finally, Table~\ref{tab:chembench_2785} exposes a sharp sub-billion format-migration boundary: 0.75B \textsc{C1 Lite} scores $0.0144$ on \texttt{inspect-chembench} despite reaching $90.0\%$ on \texttt{quant\_130} and $54.42\%$ on ChemBench-SC because $92.1\%$ of its raw outputs retain Stage-3 \verb|\boxed{}| formatting instead of switching to the unseen 2-shot \answertag{} wrapper, whereas 4.21B \textsc{C1} and 8.95B \textsc{Pro} migrate cleanly on $96.77\%$ and $99.82\%$ of items. Sub-1B RLVR deployments therefore require randomized output-wrapper training when arbitrary downstream schemas are expected.

\section{Real-World Chemistry Workflows and Practical Deployment}
\label{sec:applications}

Specialized models earn lasting adoption in chemical R\&D only when they resolve concrete laboratory bottlenecks---intellectual-property protection, single-GPU hardware budgets, spectral characterization throughput, and pre-bench error prevention---rather than serving as isolated benchmark artifacts. Below we ground four deployment workflows directly in Vectaix C1's measured memory footprints, ScreamingFace virtual-alias serving, and Gurobi MILP routing profiles.

\subsection{Privacy-Preserving On-Premise Pharma and Materials R\&D Deployment}
\label{subsec:onprem_deployment}

Pharmaceutical discovery teams, battery electrolyte laboratories, and heterogeneous-catalysis groups routinely prohibit transmitting proprietary SMILES strings, pre-patent scaffolds, formulation ratios, or synthetic route notes to external cloud APIs. Vectaix C1 eliminates external data egress and per-token billing inside a single air-gapped workstation or departmental GPU node:
\begin{itemize}
    \item \textbf{Single-GPU compact and multimodal footprints.} All four compact BF16 models---\textsc{Pro} at 18.2\,GB, \textsc{C1} at 8.6\,GB, \textsc{Decision} at 8.6\,GB, and \textsc{Lite} at 1.6\,GB---total 37.0\,GB and stay simultaneously GPU-resident on a single 48--96\,GB workstation GPU, while 24\,GB GPUs swap over PCIe via our LRU \texttt{ModelResidencyManager} and virtual \texttt{ROUTE\_ALIASES} serve five-member Fusion committees with zero extra VRAM. On a single 96\,GB Blackwell or 141\,GB H200 GPU, \textsc{Vectaix C1 Ultra} serves full BF16 weights with NVFP4 KV cache, CPU-pinned 20.5B N-gram embeddings, and \texttt{TORCH\_SDPA} vision attention via \texttt{vllm-openai:qwen4}, occupying 72.7\,GB VRAM with 23.9\,GB KV headroom and sustaining $\sim 992$\,tok/s at 24-way concurrency.
    \item \textbf{SLA-configurable Gurobi MILP budget tiers.} Laboratory IT teams can expose seven verified SLA tiers mapped directly from our Gurobi~14.0.0 frontiers in Table~\ref{tab:deployment_tiers}, handling routine literature and ELN queries on $1.97\times$--$3.82\times$ compact tiers while escalating visual stereochemistry or high-disagreement problems to \textsc{Vectaix C1 Ultra} and Cross-Scale SF Fusion.
\end{itemize}

\begin{table}[t]
\centering
\caption{Operational on-premise deployment SLA profiles for Vectaix C1, mapping hardware requirements and Gurobi or ScreamingFace routing tiers directly to verified empirical reliability.}
\label{tab:deployment_tiers}
\footnotesize
\setlength{\tabcolsep}{3.5pt}
\begin{adjustbox}{max width=\linewidth}
\begin{tabular}{@{}llllll@{}}
\toprule
\textbf{Deployment Tier} & \textbf{Routing Policy} & \textbf{Min.\ GPU} & \textbf{Rel.\ Cost} & \textbf{Verified Empirical Performance} & \textbf{Primary R\&D Workload} \\
\midrule
Fast Triage & Gurobi MILP, $B=2.0\times$ & 24--48\,GB & $1.97\times$ & \texttt{ChemBench} 0.5752, $+2.40$\,pp vs.\ Pro & High-throughput literature \& ELN triage \\
Balanced Lab & Gurobi MILP, $B=4.0\times$ & 48\,GB & $3.82\times$ & \texttt{ChemBench} 0.5835, $2.9\times$ vs.\ Adj & Daily synthesis \& property Q\&A \\
Zero-ML Cascade & Agree Exit, $\hat{a}_{\text{C1}}=\hat{a}_{\text{Pro}}$ & 48\,GB & $5.15\times$ & \texttt{MMLU-Pro} 0.7394, $-38.7\%$ cost & Out-of-domain multi-hypothesis screening \\
High-Assurance & Fusion-Adjudicator & 48--95\,GB & $11.01\times$ & Open-Num.\ \textbf{69.14\%}; \texttt{ChemBench} \textbf{0.5867} & Pre-bench quantitative \& protocol sign-off \\
Risk-Gated Audit & Fusion + Decision Pro & 48--96\,GB & $1.72\times$+ & \textbf{95.58\%} at 50\% OOD; \textbf{83.48\%} Frontier CB & Safety-critical ELN \& multimodal audits \\
Multimodal Lab & Ultra Solo / SF Adj. & 96\,GB & 2.65 act.-FLOP & \texttt{ChemVision} \textbf{0.9583}; \texttt{mol2d} \textbf{0.9595} & 2D structures, $R$/$S$ chirality, spectra \& plots \\
Cross-Scale Apex & Gurobi 4-Tier / Cross-SF & 96\,GB+ & 81.6--100\% & \texttt{ChemBench} \textbf{0.6948}; \texttt{MMLU-Pro} \textbf{0.8825} & Frontier hypothesis review \& synthesis audit \\
\bottomrule
\end{tabular}
\end{adjustbox}
\end{table}

\subsection{Analytical Chemistry, Spectral Characterization, and Visual Stereochemistry Copilot}
\label{subsec:analytical_copilot}

Characterizing synthesized compounds and solid-state materials is routinely bottlenecked by manual cross-checking of crystallographic, stereochemical, and spectroscopic outputs. Grounded directly in bench characterization workflows such as UV-driven $[2+2]$ photocycloaddition cyclobutane confirmation by $^1$H-NMR and single-crystal diffraction~\cite{manjahi2026photocycloaddition} and carboxyl-engineered aqueous iron-ion cathode redox diagnostics~\cite{li2026acsnano}, Vectaix C1 provides tiered local analytical support. Compact \textsc{Vectaix C1 Pro} solves 30.8\% or 24 of 78 items on ChemBench Analytical Generation---$3\times$ to $8\times$ matched $\le 10$B peers, driven by $9/11$ on powder XRD crystallography and $11/17$ on molecular structure elucidation---while \textsc{Vectaix C1 Ultra Cross-Scale Fusion} elevates official ChemBench Analytical Chemistry to \textbf{72.37\%} and Materials Science to \textbf{78.31\%}, and \textsc{Ultra Multimodal Adjudicator} reaches \textbf{95.95\%} on 2D stereochemical \texttt{mol2d} chirality and formula assignment. Deployed beside departmental diffractometers or NMR workstations, Vectaix C1 serves as a rapid local first-pass copilot for indexing peaks, auditing $R$/$S$ stereocenters, checking degrees of unsaturation, and flagging conflicting fragmentation hypotheses, while complementing dedicated numerical NMR simulation software.

\subsection{Safety-Gated Wet-Lab Quantitative and ELN Calculation Audits}
\label{subsec:wetlab_audit}

Routine arithmetic, sign, or unit-order errors in electronic lab notebooks---such as confusing $\text{J}\cdot\text{mol}^{-1}$ with $\text{kJ}\cdot\text{mol}^{-1}$, dropping a minus sign in $\Delta G^\circ = \Delta H^\circ - T\Delta S^\circ$, or miscalculating Henderson--Hasselbalch ratios---waste reagents and risk unsafe exotherms. Across 21 quantitative chemistry classes, \textsc{Vectaix C1 Pro} achieves 98.5\% strict accuracy on \texttt{quant\_130}, rising to 100.0\% when paired with \textsc{Vectaix C1 Decision}. Crucially, \textsc{C1 Decision} and \textsc{C1 Decision Pro} operate as active pre-bench safety gates: both attain \textbf{1.0000 \texttt{ABSTAIN} F1} on ill-posed queries missing required physical parameters, while \textsc{Decision Pro} passes \textbf{6/6} English and Chinese Critique-Then-Decide diagnostics covering the Henderson--Hasselbalch sign inversion and $1000\times$ unit slips, calibrates to $\text{ECE} = 0.0087$, audits six-panel visual structures and spectra at $0.9503$ AUROC, and delivers \textbf{95.58\%} selective accuracy at 50\% OOD coverage and \textbf{83.48\%} at 50\% frontier \texttt{ChemBench} coverage so ELNs can auto-approve routine stoichiometric checks while escalating uncertain or \texttt{ABSTAIN}-flagged derivations to a supervising chemist before reagent weighing.

\subsection{Bilingual Chemistry Research and Graduate Pedagogy}
\label{subsec:pedagogy}

Modern chemical research and graduate training span both English and Chinese literature. Whereas unmodified reasoning models emit meandering traces exceeding 1,500 tokens that frequently truncate mid-derivation, Vectaix C1's compact 324--352 token \thinktag{}\texttt{...}\closethinktag{} derivations expose balanced half-reactions, rate-law algebra, and unit cancellations explicitly in a form students and researchers can inspect in seconds. Coupled with $87.3\%$--$90.5\%$ C-Eval Chemistry CoT accuracy, $66.0\%$--$69.0\%$ MMLU College Chemistry CoT accuracy, and bilingual Critique-Then-Decide error explanations from \textsc{Vectaix C1 Decision}, universities can host zero-API-cost local tutoring systems that grade derivations step by step in either language.

\section{Open-Source Release, Limitations, and Future Outlook}
\label{sec:opensource_conclusion}

\subsection{Open-Source Release and Verification Artifacts}
\label{subsec:opensource}

To make every training stage, statistical claim, and deployment recipe independently reproducible and directly usable by the chemistry and machine learning communities, we release the complete Vectaix C1 software stack, evaluation artifacts, and all seven SHA-256-verified BF16 model checkpoints under open repositories:
\begin{itemize}
    \item \textbf{Code, training pipelines, ScreamingFace server, Gurobi optimizers, and evaluation suite:} hosted under the chemistry domain directory \path{CHM/} at \url{https://github.com/Asher-S-Wu/Vectaix-LLM}. The directory contains the compact four-stage scripts \path{CHM/c1/train_cpt.py}, \path{CHM/c1/train_thinking_sft.py}, \path{CHM/c1/train_grpo.py}, and \path{CHM/c1/train_decision.py}; the complete \textsc{Vectaix C1 Ultra} and \textsc{Vectaix C1 Decision Pro} multimodal pipelines including \path{CHM/c1/ultra_gurobi_opt.py}, \path{CHM/c1/train_ultra_mm.py}, \path{CHM/c1/train_ultra_grpo.py}, \path{CHM/c1/merge_ultra_wiseft.py}, \path{CHM/c1/eval_ultra_sf_fusion.py}, \path{CHM/c1/optimize_gurobi_4tier.py}, \path{CHM/c1/build_decision_pro_corpus.py}, \path{CHM/c1/train_decision_pro.py}, \path{CHM/c1/eval_decision_pro_suite.py}, and \path{CHM/c1/optimize_gurobi_decision_pro.py}; 21 deterministic bilingual quantitative chemistry generators in \path{CHM/c1/hard_generators.py}; the bilingual Aho--Corasick contamination auditor~\cite{aho1975efficient}; the local OpenMined ScreamingFace server; and frozen statistical JSON summaries \path{CHM/evaluation_sci_suite.json}, \path{CHM/evaluation_gurobi_routing.json}, \path{CHM/evaluation_ultra_summary.json}, \path{CHM/evaluation_ultra_4tier.json}, and \path{CHM/evaluation_decision_pro_summary.json}.
    \item \textbf{SHA-256-verified BF16 model checkpoints:} hosted at \url{https://huggingface.co/Asher-Wu}. All seven final sharded BF16 \texttt{safetensors} releases specified in Table~\ref{tab:model_family} have been verified end-to-end via \texttt{SHA-256} checksum auditing, with 246 of 246 shards verified, 0 missing, and 0 mismatches, and our benchmark entries are archived on the official \texttt{ChemBench-Leaderboard} at \texttt{jablonkagroup/ChemBench-Results} split \texttt{2.0.9}.
\end{itemize}

\subsection{Limitations and Responsible Scientific Use}
\label{subsec:limitations}

An honest assessment of current boundaries clarifies where Vectaix C1 should and should not be deployed:
\begin{enumerate}
    \item \textbf{Remaining Frontier Oracle headroom and high-accuracy visual ceilings.} Although \textsc{Vectaix C1 Decision Pro} eliminates the compact \answertag{} domain shift seen under 4.21B \textsc{Decision}---lifting compact \texttt{ChemBench} weighted voting from $0.5698$ to $0.6018$ and OOD MMLU-Pro from $0.7332$ to $0.7898$---a $+13.11$\,pp gap still separates \textsc{Ultra Cross-Scale Fusion} at $0.6948$ from the $0.8259$ Full-Family Panel Oracle on \texttt{ChemBench}, alongside a $+5.83$\,pp gap on OOD MMLU-Pro Chemistry between $0.8825$ and $0.9408$. Moreover, because \textsc{Ultra Solo} already reaches $95.83\%$ across $115$ of $120$ items on ChemVision-120, verifying rare residual visual errors requires larger, harder visual-failure benchmarks beyond balanced synthetic panels.
    \item \textbf{Modality boundaries beyond 2D chemistry.} While \textsc{Vectaix C1 Ultra} extends the family to 2D skeletal stereochemistry, reaction schemes, spectral plots, and physical-chemistry figures, none of the current C1 checkpoints natively ingest 3D atomic coordinates, density functional theory wavefunctions, molecular dynamics trajectories, or raw binary FID instrument files. Exact numerical $^1$H-NMR shift prediction and post-SFT bare-likelihood calibration on transition-metal complex rankings in \texttt{tmQMg} remain open problems.
    \item \textbf{Fixed-budget scope and sub-1B format lock-in.} Compact controlled comparisons evaluate all $\le 10$B models under a practical 1,536-token ceiling; unmodified thinking models achieve 97\%--100\% accuracy on the small fraction of items finishing within budget and recover when granted 4K--8K+ tokens at proportionally higher latency. Separately, 0.75B \textsc{C1 Lite} exhibits 92.1\% \verb|\boxed{}| lock-in under unseen 2-shot \answertag{} prompts, confirming that sub-1B RLVR deployments require randomized output-wrapper training.
    \item \textbf{Responsible scientific and wet-lab use.} Even at 95.58\% selective accuracy or 100\% benchmarked \texttt{quant\_130} performance, language models can still produce subtle physical or stoichiometric errors on unseen reaction systems. Vectaix C1 is released strictly as a decision-support and calculation-audit assistant---never an autonomous authority for hazardous synthesis, toxicity assessment, regulatory compliance, or wet-lab execution without independent experimental verification and safety data sheet review.
\end{enumerate}

\subsection{Conclusion and Vectaix C2 Roadmap}
\label{subsec:conclusion}

The empirical evidence across all seven open-weight Vectaix C1 checkpoints points to three durable engineering lessons for local scientific AI. First, domain-specific specialization paired with concise derivation targets converts single-pass verbosity into parallel test-time compute: compact $\le 9$B weights running inside a 1,536-token budget sustain multi-model committees that match or outpace far larger general models, and upgrading the verifier to 35B-A3B (3.0B-active) \textsc{Vectaix C1 Decision Pro} pushes those same compact candidates past 60\% on full official \texttt{ChemBench} and to $78.98\%$ on OOD MMLU-Pro Chemistry in a single forward pass. Second, mathematical optimization belongs inside both training and inference: CPU-pinned N-gram loading, Gurobi~14.0.0 sequence packing, heterogeneous LoRA knapsack allocation, and Modality-Decoupled WiSE-FT make 35B-A3B multimodal Hybrid-MoE specialization practical on a single 96\,GB workstation GPU, while five-fold OOF causal MILP routing turns cross-scale panels into budget-controllable laboratory pipelines with sub-1\% verifier calibration error and $83.48\%$--$95.58\%$ selective accuracy at 50\% coverage. Third, pairing open-weight reasoning models with domain-calibrated abstention gates bridges the gap between benchmark accuracy and day-to-day wet-lab reliability without external API egress.

Our ongoing Vectaix C2 roadmap builds directly on these findings along three lines: training step-level process verifiers over multi-step organic synthesis, spectroscopy, and visual stereochemistry to close the remaining Family Oracle gap toward $94\%$ on MMLU-Pro Chemistry and $82\%$ on \texttt{ChemBench}; coupling language-model derivations tightly with neuro-symbolic cheminformatics and mathematical optimization solvers including RDKit valence audits, reaction-network MILP, and DFT surrogates; and adding native encoders for 3D atomic coordinates and raw spectroscopic instrument files.

\section*{Acknowledgments}

We thank Zheming Zhang and StepFun for research, data curation, and developer ecosystem support. We also thank Irina Bejan, Osam Kyemenu-Sarsah, and OpenMined for developing the ScreamingFace multi-model Fusion runtime and supporting reproducible local evaluation on \texttt{inspect-chembench}. Compute resources for matched baseline evaluations, out-of-distribution benchmarking, and model training were provided by University of Colorado Boulder Research Computing on the CURC Alpine HPC cluster and by Google Colab. Exact mixed-integer linear programming experiments were supported by Gurobi Optimization, LLC under an Academic License.

\section*{Declarations}

\noindent\textbf{Funding.} This research received no external grant funding. Compute resources were supported by University of Colorado Boulder Research Computing on the CURC Alpine HPC cluster, Google Colab Pro+, and an academic license from Gurobi Optimization, LLC.

\medskip
\noindent\textbf{Competing interests.} The authors have no relevant financial or non-financial interests to disclose.

\medskip
\noindent\textbf{Author contributions.} Shuai Wu: conceptualization, methodology, model training, software, ScreamingFace Fusion and Gurobi routing optimization, formal statistical analysis, and writing--original draft. Zhijun Wang: chemistry domain leadership, experimental organic synthesis, spectroscopic, and electrochemical problem framing informed by peer-reviewed chemistry scholarship~\cite{manjahi2026photocycloaddition,li2026acsnano,nissen2025maleic}, stereochemical and verifier rubric curation, benchmark audit, and writing--review and editing. Both authors reviewed and approved the final manuscript.

\medskip
\noindent\textbf{Data availability.} All seven SHA-256-verified BF16 model checkpoints are publicly hosted at \url{https://huggingface.co/Asher-Wu}. Frozen evaluation summaries, per-item JSONL scoring records, and Gurobi 5-fold out-of-fold routing tables are archived at \url{https://github.com/Asher-S-Wu/Vectaix-LLM}.

\medskip
\noindent\textbf{Code availability.} The complete training pipelines, 21 bilingual quantitative chemistry generators, Aho--Corasick contamination auditor, local OpenMined ScreamingFace server, Gurobi 14.0.0 MILP optimizers, and benchmark evaluation scripts are openly released at \url{https://github.com/Asher-S-Wu/Vectaix-LLM}.

\vspace{12pt}
\bibliographystyle{plainnat}
\bibliography{references}

\clearpage
\appendix
\section{Corpus Composition, CPT Convergence, and From-Scratch Paradigm Control}
\label{app:corpus_cpt}

This appendix provides the full nine-pool token composition of \texttt{c1-chem-cpt-v1} in Table~\ref{tab:cpt_corpora}, Stage~1 held-out validation cross-entropy convergence across all nine panels in Table~\ref{tab:cpt_panels}, and the complete training protocol for our 1.01B from-scratch Dense Llama paradigm control \textsc{Vectaix C1 Exp}.

\begin{table}[h]
\centering
\caption{Composition of the zero-leakage \texttt{c1-chem-cpt-v1} corpus packed under the 248K Qwen3.5 vocabulary as \texttt{uint32} memory-mapped shards, totaling 337.98M training tokens and 5.42M validation tokens. Pure chemistry pools account for 88\% of sampling weight, anchored by 12\% bilingual STEM replay to prevent catastrophic forgetting. The textbook pool retains 7,863 chapters after removing 18 English n-gram overlaps.}
\label{tab:cpt_corpora}
\footnotesize
\setlength{\tabcolsep}{5pt}
\resizebox{\textwidth}{!}{%
\begin{tabular}{@{}llrr@{}}
\toprule
\textbf{Corpus Pool} & \textbf{Domain \& Provenance} & \textbf{Train Tokens} & \textbf{Sample Weight} \\
\midrule
\texttt{bilingual\_textbooks} & Curated bilingual chemistry textbooks, 7,863 audited chapters & 23.76M & 22\% \\
\texttt{chemistry-extension-v2} & Extended chemistry education, reaction guides \& exercises & 80.41M & 20\% \\
\texttt{arxiv-computational-chemistry-v1} & Computational, quantum \& physical chemistry arXiv preprints & 36.02M & 12\% \\
\texttt{specialist} & Advanced inorganic, organic, analytical \& materials treatises & 9.45M & 10\% \\
\texttt{domain} & Curated chemistry encyclopedic \& laboratory literature & 58.88M & 8\% \\
\texttt{papers} & Peer-reviewed chemistry abstracts \& methods prose & 5.62M & 8\% \\
\texttt{curriculum} & Structured undergraduate and graduate chemistry problem sets & 2.81M & 5\% \\
\texttt{tmqmg-property-reading-v1} & Transition-metal complex HOMO--LUMO \& structure texts~\cite{kneiding2023tmqmg} & 2.72M & 3\% \\
\midrule
\textit{Pure chemistry subtotal, 8 pools} & \textit{Aho--Corasick English and Chinese guarded chemistry mixture} & \textit{219.67M} & \textit{88\%} \\
\texttt{bilingual\_replay} & Decontaminated English and Chinese STEM replay from \texttt{h100-scale-v2} & 118.31M & 12\% \\
\midrule
\textbf{Total,} \texttt{c1-chem-cpt-v1} & \textbf{Nine-panel training corpus with 5.42M validation tokens} & \textbf{337.98M} & \textbf{100\%} \\
\bottomrule
\end{tabular}%
}
\end{table}

\begin{table}[h]
\centering
\caption{Stage~1 full-parameter chemistry continued pretraining validation cross-entropy across all nine held-out panels, comparing Step~0 unmodified Qwen3.5-Base weights against final continued pretraining checkpoints. Lower values indicate stronger compression for panel losses and 531-passage chemistry \texttt{bits/byte}, whereas higher values indicate stronger zero-shot ARC-Challenge accuracy, confirming zero catastrophic forgetting.}
\label{tab:cpt_panels}
\footnotesize
\setlength{\tabcolsep}{3.5pt}
\resizebox{\textwidth}{!}{%
\begin{tabular}{@{}llrrrrrrrrrrr@{}}
\toprule
\textbf{Model} & \textbf{CPT Tokens} & \texttt{textbooks} & \texttt{chem\_ext} & \texttt{arxiv} & \texttt{spec.} & \texttt{domain} & \texttt{papers} & \texttt{curric.} & \texttt{tmqmg} & \texttt{replay} & \textbf{Chem bpb} & \textbf{ARC} \\
\midrule
\textbf{Lite 0.75B} & Step 0 & 1.380 & 1.854 & 1.792 & 1.798 & 1.758 & 2.106 & 1.694 & 1.384 & 1.865 & 0.947 & 71.25\% \\
\textbf{Lite 0.75B} & 420.2M & \best{0.884} & \best{1.520} & \best{1.723} & \best{1.636} & \best{1.430} & \best{2.022} & \best{1.516} & \best{0.449} & \best{1.607} & \best{0.604} & 69.37\% \\
\midrule
\textbf{C1 4.21B} & Step 0 & 1.056 & 1.399 & 1.478 & 1.487 & 1.301 & 1.804 & 1.439 & 1.134 & 1.386 & 0.883 & 92.75\% \\
\textbf{C1 4.21B} & 262.1M & \best{0.691} & \best{1.196} & \best{1.444} & \best{1.374} & \best{1.106} & \best{1.760} & \best{1.297} & \best{0.441} & \best{1.217} & \best{0.539} & 91.98\% \\
\midrule
\textbf{Pro 8.95B} & Step 0 & 0.974 & 1.294 & 1.391 & 1.415 & 1.200 & 1.738 & 1.387 & 1.075 & 1.277 & 0.867 & 93.94\% \\
\textbf{Pro 8.95B} & 157.3M & \best{0.717} & \best{1.164} & \best{1.370} & \best{1.331} & \best{1.076} & \best{1.702} & \best{1.259} & \best{0.491} & \best{1.163} & \best{0.560} & \best{94.11\%} \\
\bottomrule
\end{tabular}%
}
\end{table}

\subsection{Controlled From-Scratch Paradigm Baseline: \textsc{Vectaix C1 Exp}}
\label{app:from_scratch}
\label{subsec:from_scratch_exp}

To test objectively whether domain-specific pretraining from scratch can match modern foundation specialization under an academic compute budget, we trained \textsc{Vectaix C1 Exp}---a 1,007,514,368-parameter Dense Llama initialized purely from random weights---across three pretraining phases totaling \textbf{5,244,379,136 tokens}, corresponding to roughly $5.21$ tokens per parameter or about one-quarter of the Chinchilla compute-optimal ratio. Phase~1 covered 2.244B tokens of staged chemistry and STEM pretraining with annealing, Phase~2 added $2.621$B tokens of decontaminated bilingual STEM pretraining from \texttt{h100-scale-v2} at $60\text{k tok/s}$ on NVIDIA H100, and Phase~3 added $379$M tokens of high-concentration chemistry annealing composed of 45\% chemistry prose and curated bilingual chemistry textbooks. We then applied identical Hybrid-Thinking SFT across 11,645 training and 361 validation examples, reducing validation loss from $2.9354$ to $1.8956$, followed by 400-step verifiable chemistry GRPO.

While \textsc{C1 Exp} achieves strong raw chemical language modeling at \texttt{1.0710 bits/byte} for its base checkpoint versus \texttt{1.6396} for \texttt{Pythia-1B}, peaks at $60.64\%$ on QM9 isomer gap ranking~\cite{ramakrishnan2014qm9} before settling at $53.71\%$ post-GRPO, and lifts MMLU College CoT from $7.0\%$ to $15.0\%$ via GRPO, it remains below the emergence threshold for multi-step quantitative arithmetic, scoring $0.0\%$ greedy on held-out \texttt{quant\_104} and \texttt{quant\_130} and $25.45\%$ on ChemBench-SC. At comparable $\sim 1$B scale, 0.75B \textsc{Vectaix C1 Lite} reaches $54.42\%$ on ChemBench-SC, $46.0\%$ on MMLU College CoT, and $90.0\%$ on \texttt{quant\_130}, establishing a sharp efficiency boundary between 5B-token from-scratch pretraining and full-parameter specialization of modern pre-trained backbones.

\section{Calibrated Verifier Validation and ScreamingFace Compute Cost Model}
\label{app:verifier_sf}

Table~\ref{tab:verifier_val} reports the complete unseen-stem verifier scaling ladder from zero-shot \texttt{Qwen4-35B-A3B} and 0.75B v1 through 4.21B \textsc{Vectaix C1 Decision} to 35B-A3B (3.0B-active) \textsc{Vectaix C1 Decision Pro}, and Table~\ref{tab:fusion_recipes} summarizes the parameter-proportional compute cost model used in our ScreamingFace cascades and Gurobi~14.0.0 MILP formulations.

\begin{table}[h]
\centering
\caption{Unseen-stem validation scaling ladder across 1,169 untouched held-out bilingual chemistry trajectories after post-hoc temperature scaling, comparing zero-shot \texttt{Qwen4-35B-A3B}, the early 0.75B v1 ablation, 4.21B \textsc{Vectaix C1 Decision}, and 35B-A3B (3.0B-active) \textsc{Vectaix C1 Decision Pro}. Expected calibration error is computed over ten equal-width probability bins.}
\label{tab:verifier_val}
\footnotesize
\setlength{\tabcolsep}{4pt}
\resizebox{\textwidth}{!}{%
\begin{tabular}{@{}llrrrrrrrrrr@{}}
\toprule
\textbf{Model} & \textbf{Scale} & \textbf{$T^*$} & \textbf{3-Way Acc} & \textbf{Macro-F1} & \textbf{ACCEPT F1} & \textbf{REJECT F1} & \textbf{ABSTAIN F1} & \textbf{AUROC} & \textbf{ECE} & \textbf{NLL} & \textbf{Brier} \\
\midrule
\textbf{C1 Decision Pro} & \textbf{35B-A3B} & \textbf{1.1850} & \best{92.13\%} & \best{0.9341} & \best{0.9263} & \best{0.8760} & \best{1.0000} & \best{0.9598} & \best{0.0087} & \best{0.1984} & \best{0.1181} \\
\textbf{C1 Decision} & 4.21B & 3.4327 & 90.76\% & 0.9242 & 0.9104 & 0.8622 & \best{1.0000} & 0.9531 & 0.0251 & 0.2442 & 0.1433 \\
\textit{Early v1 ablation} & \textit{0.75B} & \textit{2.903} & \textit{89.63\%} & \textit{0.9160} & \textit{0.9064} & \textit{0.8417} & \textit{1.0000} & \textit{0.9493} & \textit{0.0313} & \textit{0.2670} & \textit{0.1600} \\
\textit{Qwen4-35B 0-Shot} & \textit{35B-A3B} & \textit{2.2463} & \textit{69.46\%} & \textit{0.5162} & \textit{0.8441} & \textit{0.6165} & \textit{0.0879} & \textit{0.8641} & \textit{0.0568} & \textit{0.6021} & \textit{0.3801} \\
\bottomrule
\end{tabular}%
}
\end{table}

\begin{table}[h]
\centering
\caption{Controlled ScreamingFace inference tiers and parameter-proportional compute costs normalized to one greedy 4.21B \textsc{Vectaix C1} generation pass at $1.00\times$. Each 8.95B \textsc{Pro} generation pass costs $8.95/4.21 = 2.13\times$, and each single-forward \textsc{C1 Decision} prefill score costs $0.10\times$.}
\label{tab:fusion_recipes}
\footnotesize
\setlength{\tabcolsep}{4.5pt}
\resizebox{\textwidth}{!}{%
\begin{tabular}{@{}llllr@{}}
\toprule
\textbf{Cascade Tier} & \textbf{Recipe / Pipeline Algebra} & \textbf{Active Models} & \textbf{Observable Signals} & \textbf{Rel.\ Cost $c_k$} \\
\midrule
Tier 0 & \texttt{C1-Solo} + \texttt{Decision} & $1\times$ C1 + $1\times$ Ver & $q\text{-type},\; \text{tag}_{\text{C1}},\; s_{\text{C1}}$ & $1.10\times$ \\
Standalone Ref & \texttt{Pro-Solo} greedy & $1\times$ Pro & --- & $2.13\times$ \\
Tier 1 & Stage~1 + \texttt{Pro-Solo} + \texttt{Decision} & $1\times$ C1 + $1\times$ Pro + $2\times$ Ver & $+\,\mathbb{I}[\hat{a}_{\text{C1}}=\hat{a}_{\text{Pro}}],\; s_{\text{Pro}}$ & $3.33\times$ \\
Tier 2 & \texttt{Fanout(5) >> Vote([ANSWER])} & $3\times$ Pro + $2\times$ C1 + $5\times$ Ver & Full 5-member panel + margin & $8.88\times$ \\
Tier 3 & \texttt{Fanout(5) >> Judge >> Rank(3) >> Synthesize(Pro)} & Tier~2 + $1\times$ Pro Adj & Adjudicator synthesis & $11.01\times$ \\
\bottomrule
\end{tabular}%
}
\end{table}

\section{Extended Frozen \texorpdfstring{$\le 10$B}{<=10B} Suite, MILP Pareto Table, and Stratification}
\label{app:extended_eval}

\begin{figure}[h]
    \centering
    \includegraphics[width=\linewidth]{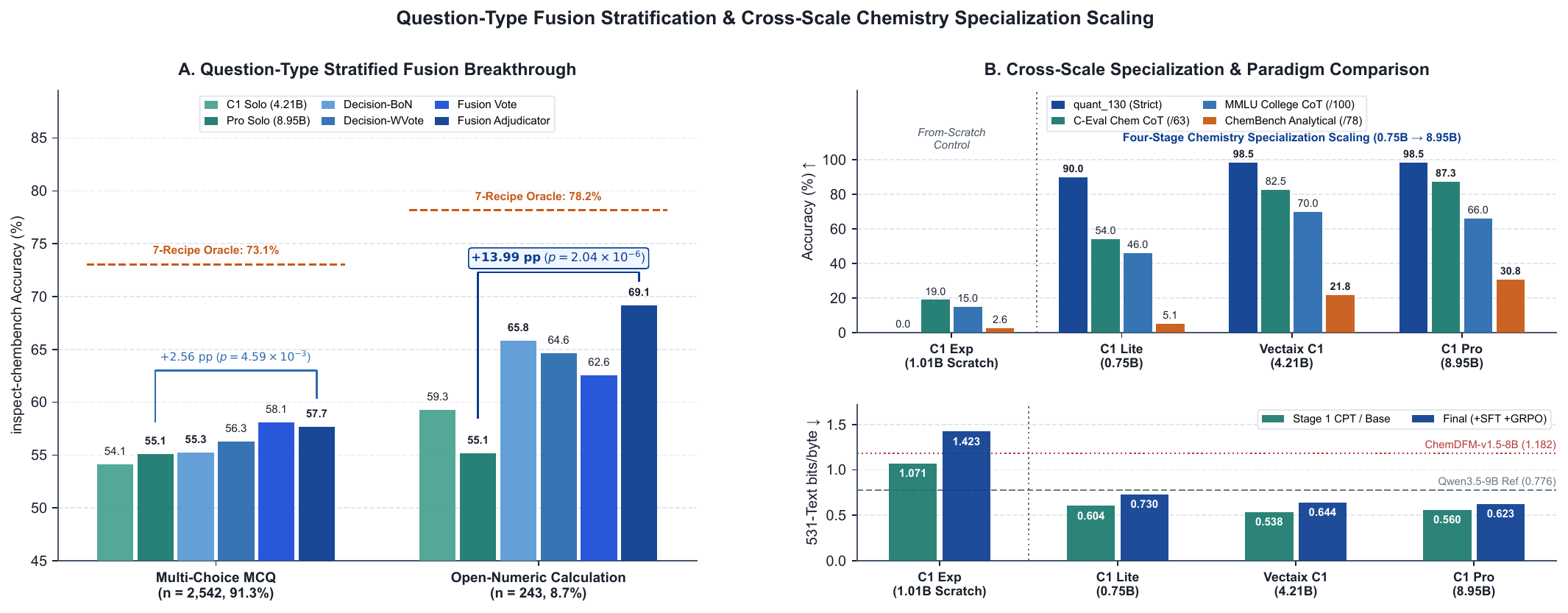}
    \caption{Question-type mechanistic stratification and cross-scale specialization. Panel~A breaks down \texttt{inspect-chembench} accuracy by prompt type: Fusion Vote leads on 2,542 discrete MCQs at 58.06\%, whereas on 243 open-ended numeric problems Decision-BoN at 65.84\% surpasses Vote at 62.55\% and Fusion Adjudicator reaches 69.14\%, gaining $+13.99$\,pp over Pro Solo at $p = 2.04 \times 10^{-6}$. Panel~B traces cross-scale progression from 0.75B C1 Lite to 4.21B C1 and 8.95B C1 Pro against the 1.01B from-scratch C1 Exp control across \texttt{quant\_130}, C-Eval and MMLU CoT, ChemBench Analytical out of 78 items, and 531-passage chemistry \texttt{bits/byte}.}
    \label{fig:scaling_qtype}
\end{figure}

This appendix archives the complete frozen $\le 10$B head-to-head comparison in Table~\ref{tab:frozen_rivals}, the cross-scale specialization ladder versus our 1.01B from-scratch control in Table~\ref{tab:scaling_control}, the full numerical Cross-Benchmark Agreement Law and five-fold OOF Gurobi~14.0.0 MILP Pareto table in Table~\ref{tab:gurobi_pareto}, and the question-type stratification and cross-scale diagnostic figure in Figure~\ref{fig:scaling_qtype}.

\begin{table}[h]
\centering
\caption{Frozen $\le 10$B bilingual chemistry and anti-forgetting head-to-head suite on identical RTX PRO 6000 Blackwell hardware and frozen evaluation code. For thinking benchmarks in Panel~B, public peers report strict \texttt{\textbackslash boxed\{\}} / relaxed extraction accuracy using the higher score across 640- and 2,048-token budgets, whereas Pro + Decision reports 8-sample weighted voting. Superscripts denote additional audited checkpoints and breakdowns: $^*$Stage-1 CPT achieves 0.5597 \texttt{bits/byte}, 76.49\% ChemBench-SC, and 66.8\% tmQMg gap ranking; $^\dagger$ChemBench Analytical includes 9/11 on XRD crystallography and 11/17 on molecular structure, representing $3\times$--$8\times$ all public $\le 10$B peers; $^\ddagger$Stage-2 SFT and \texttt{evaluate\_decision} greedy batching reach 69.0\% on MMLU College CoT and 90.5\% on C-Eval CoT; $^\mathsection$with Vectaix C1 Decision selective gating, Pro reaches 83.3\% at 60\% coverage on MMLU College CoT, 100\% at 70\% and 80\% coverage on C-Eval High-School and College Chemistry, and 90.8\% at 60\% coverage across all 163 MCQs, a $+13.5$\,pp gain over 77.3\% full coverage.}
\label{tab:frozen_rivals}
\footnotesize
\setlength{\tabcolsep}{3.2pt}
\begin{adjustbox}{max width=\linewidth}
\begin{tabular}{@{}lrrrrrr@{}}
\toprule
\textbf{Benchmark / Metric} & \makecell[r]{\texttt{ChemDFM}\\\texttt{v1.5-8B}} & \makecell[r]{\texttt{DeepSeek-R1}\\\texttt{Distill-7B}} & \makecell[r]{\texttt{Qwen3}\\\texttt{8B}} & \makecell[r]{\texttt{Qwen3.5}\\\texttt{9B}} & \makecell[r]{\textbf{Vectaix C1}\\\textbf{Pro}, 8.95B} & \makecell[r]{\textbf{Pro +}\\\textbf{Decision}} \\
\midrule
\multicolumn{7}{@{}l}{\textit{Panel A: Chemistry language modeling, zero-shot benchmarks, and anti-forgetting}} \\
\midrule
531-Passage Chem \texttt{bits/byte} $\downarrow$ & 1.1818 & 1.0905 & 0.9128 & 0.7763 & \textbf{0.6233}\,$^*$ & --- \\
ChemBench-SC 0-shot, 770 items $\uparrow$ & 60.91\% & 48.96\% & 66.62\% & \textbf{76.62\%} & 75.06\%\,$^*$ & --- \\
\textbf{ChemBench Analytical}, 78 items $\uparrow$ & 10.3\% & 0.0\% & 7.7\% & 3.8\% & \textbf{30.8\%}\,$^\dagger$ & --- \\
MMLU College / HS Chem 0-shot $\uparrow$ & 44.0 / 56.7\% & 45.0 / 54.7\% & 55.0 / 73.9\% & 59.0 / 76.4\% & \textbf{60.0 / 78.3\%} & --- \\
CMMLU HS Chem 0-shot, 132 items $\uparrow$ & 65.91\% & 45.45\% & 75.00\% & \textbf{86.36\%} & 84.85\% & --- \\
ARC-Challenge 0-shot, anti-forget $\uparrow$ & 85.15\% & 69.03\% & 91.30\% & \textbf{95.14\%} & 94.45\% & --- \\
QM9 / tmQMg Gap Ranking $\uparrow$ & 53.8 / 50.0\% & 39.6 / 42.2\% & 44.9 / 56.3\% & 49.2 / 54.1\% & 52.4 / 48.8\%\,$^*$ & --- \\
\midrule
\multicolumn{7}{@{}l}{\textit{Panel B: Thinking-mode quantitative and bilingual CoT reasoning}} \\
\midrule
\textbf{Thinking \texttt{quant\_130}}, str / rel $\uparrow$ & 8.5 / 17.7\% & 46.2 / 55.4\% & 15.4 / 30.0\% & 14.6 / 46.9\% & \textbf{98.5\%} & \textbf{100.0\%} \\
\textbf{Thinking MMLU Col.\ CoT}, 100 items $\uparrow$ & 19 / 37\% & 41 / 48\% & 42 / 49\% & 32 / 46\% & \textbf{66.0\%}\,$^\ddagger$ & \textbf{69.0\%}\,$^\mathsection$ \\
\textbf{Thinking C-Eval Chem CoT}, 63 items $\uparrow$ & 17.5 / 44.4\% & 44.4 / 47.6\% & 44.4 / 46.0\% & 63.5 / 68.3\% & \textbf{87.3\%} & \textbf{90.5\%}\,$^\mathsection$ \\
\bottomrule
\end{tabular}
\end{adjustbox}
\end{table}

\begin{table}[h]
\centering
\caption{Cross-scale specialization ladder from 0.75B to 4.21B and 8.95B versus the 100\% from-scratch 1.01B Vectaix C1 Exp control on identical frozen benchmarks. All four checkpoints are BF16 final releases. On ChemBench Analytical, solved counts are 2, 4, 17, and 24 out of 78; on \texttt{quant\_130}, strict counts are 0, 117, 128, and 128 out of 130; on C-Eval Chem CoT, solved counts are 12, 34, 52, and 55 out of 63; and Vectaix C1 Pro reaches 69.0\% on MMLU College CoT at Stage-2 SFT.}
\label{tab:scaling_control}
\footnotesize
\setlength{\tabcolsep}{4pt}
\begin{adjustbox}{max width=\linewidth}
\begin{tabular}{@{}lrrrr@{}}
\toprule
\textbf{Frozen Benchmark} & \makecell[r]{\textbf{C1 Exp}, 1.01B\\\textit{From-Scratch}} & \makecell[r]{\textbf{C1 Lite}, 0.75B\\\textit{Base-Spec.}} & \makecell[r]{\textbf{C1}, 4.21B\\\textit{Base-Spec.}} & \makecell[r]{\textbf{C1 Pro}, 8.95B\\\textit{Base-Spec.}} \\
\midrule
\multicolumn{5}{@{}l}{\textit{Panel A: Language modeling, zero-shot MCQ, and molecular gap ranking}} \\
\midrule
531-Passage Chem \texttt{bits/byte}, CPT / Final $\downarrow$ & 1.0710 / 1.4232 & 0.6041 / 0.7304 & \textbf{0.5385} / 0.6437 & 0.5597 / \textbf{0.6233} \\
ChemBench-SC 0-shot, 770 items $\uparrow$ & 25.45\% & 54.42\% & 71.82\% & \textbf{75.06\%} \\
MMLU College / HS Chem 0-shot $\uparrow$ & 20.0 / 27.6\% & 45.0 / 54.7\% & 60.0 / 76.4\% & \textbf{60.0 / 78.3\%} \\
ARC-Challenge 0-shot, anti-forget $\uparrow$ & 24.15\% & 70.48\% & 92.15\% & \textbf{94.45\%} \\
QM9 / tmQMg Peak Ranking $\uparrow$ & 60.64 / 51.76\% & 43.75 / 48.44\% & \textbf{65.92} / 52.93\% & 59.38 / \textbf{66.80\%} \\
\midrule
\multicolumn{5}{@{}l}{\textit{Panel B: Analytical generation and thinking-mode reasoning}} \\
\midrule
ChemBench Analytical Gen., 78 items $\uparrow$ & 2.6\% & 5.1\% & 21.8\% & \textbf{30.8\%} \\
Thinking \texttt{quant\_130}, strict $\uparrow$ & 0.0\% & 90.0\% & \textbf{98.5\%} & \textbf{98.5\%} \\
Thinking MMLU College CoT, 100 items $\uparrow$ & 15.0\% & 46.0\% & \textbf{70.0\%} & 66.0\% \\
Thinking C-Eval Chem CoT, 63 items $\uparrow$ & 19.0\% & 54.0\% & 82.5\% & \textbf{87.3\%} \\
\bottomrule
\end{tabular}
\end{adjustbox}
\end{table}

\begin{table}[h]
\centering
\caption{Cross-Benchmark Agreement Law and strict 5-fold OOF Gurobi 14.0.0 MILP causal cascade Pareto frontier across \texttt{inspect-chembench} with $N=2{,}785$ items and external OOD \texttt{MMLU-Pro Chemistry} with $N=1{,}132$ items. Relative cost is normalized to one greedy 4.21B Vectaix C1 pass at $1.00\times$; standalone Pro-9B costs $2.13\times$, full Adjudicator costs $11.01\times$, and full OOD 5-member Vote costs $8.39\times$.}
\label{tab:gurobi_pareto}
\footnotesize
\setlength{\tabcolsep}{3.8pt}
\begin{adjustbox}{max width=\linewidth}
\begin{tabular}{@{}llrrrrl@{}}
\toprule
\multicolumn{7}{@{}l}{\textit{Panel A: Cross-Benchmark Agreement Law partitioning C1-4B and Pro-9B greedy outputs}} \\
\midrule
\textbf{Benchmark} & \textbf{Partition} & \textbf{Share / $n$} & \textbf{C1-4B} & \textbf{Pro-9B} & \textbf{Best Fusion} & \textbf{Disagreement Gain / Effect} \\
\midrule
\texttt{inspect-chembench} & Agree, $\hat{a}_{\text{C1}}=\hat{a}_{\text{Pro}}$ & 55.76\% / 1,553 & 70.64\% & 70.64\% & 69.99\%, Adj & Early exit: zero loss \\
$N=2{,}785$ & Disagree, $\hat{a}_{\text{C1}}\neq\hat{a}_{\text{Pro}}$ & 44.24\% / 1,232 & 34.25\% & 35.55\% & \textbf{44.40\%}, Adj & $+8.85$\,pp vs.\ Pro \\
\texttt{MMLU-Pro Chem} & Agree, $\hat{a}_{\text{C1}}=\hat{a}_{\text{Pro}}$ & 61.66\% / 698 & 88.40\% & 88.40\% & 88.83\%, Vote & Early exit: $-38.7\%$ cost \\
$N=1{,}132$, OOD & Disagree, $\hat{a}_{\text{C1}}\neq\hat{a}_{\text{Pro}}$ & 38.34\% / 434 & 27.42\% & 32.95\% & \textbf{50.69\%}, Vote & $+17.74$\,pp, $p=7.41{\times}10^{-13}$ \\
\midrule
\multicolumn{7}{@{}l}{\textit{Panel B: Gurobi 14.0.0 MILP 5-fold OOF causal cascade versus heuristic and matched-cost random routing}} \\
\midrule
\textbf{Benchmark} & \textbf{Operating Point} & \textbf{Real.\ Cost} & \textbf{Gurobi OOF} & \textbf{Heuristic} & \textbf{Random} & \textbf{Compute Saving / Gain} \\
\midrule
\texttt{inspect-chembench} & Budget $B=1.2\times$ & $1.17\times$ & \textbf{0.5609} & 0.5461 & 0.5463 & $+1.48$\,pp vs.\ Heur; $-89\%$ vs.\ Adj \\
2-Stage Causal & \textbf{Budget $B=2.0\times$} & \textbf{$1.97\times$} & \textbf{0.5752} & 0.5601 & 0.5504 & $+2.40$\,pp vs.\ Pro at $2.13\times$, $-7.5\%$ cost \\
$N=2{,}785$ & Budget $B=3.0\times$ & $2.96\times$ & \textbf{0.5813} & 0.5655 & 0.5553 & $+1.58$\,pp vs.\ Heur; $3.7\times$ faster \\
 & \textbf{Budget $B=4.0\times$} & \textbf{$3.82\times$} & \textbf{0.5835} & 0.5724 & 0.5595 & $2.9\times$ cheaper than $11.01\times$ Adj \\
 & Budget $B=7.5\times$ & $6.92\times$ & \textbf{0.5864} & 0.5817 & 0.5749 & $-37.1\%$ cost vs.\ full Adj \\
 & Budget $B=9.0\times$ & $8.65\times$ & \textbf{0.5867} & 0.5853 & 0.5834 & Matches full Adj at $-21.4\%$ cost \\
\midrule
\texttt{MMLU-Pro Chem} & Budget $B=4.0\times$ & $3.99\times$ & \textbf{0.7164} & 0.7102 & 0.6828 & $-52.4\%$ cost; $+3.36$\,pp vs.\ Rand \\
OOD Cascade & Zero-ML Agree Exit & $5.15\times$ & \textbf{0.7394} & --- & --- & $-38.7\%$ cost, $-0.27$\,pp vs.\ full \\
$N=1{,}132$ & Budget $B=6.0\times$ & $5.99\times$ & \textbf{0.7403} & 0.7403 & 0.7096 & $-28.6\%$ cost, $-0.17$\,pp vs.\ full \\
 & Full 5-Member Vote & $8.39\times$ & \textbf{0.7420} & 0.7420 & 0.7420 & Full reference ceiling \\
\bottomrule
\end{tabular}
\end{adjustbox}
\end{table}

\end{document}